\documentclass[ejsv2,preprint,noshowframe]{imsart}
\usepackage{imsart}
\PassOptionsToPackage{dvipsnames}{xcolor}
\RequirePackage[numbers,sort&compress]{natbib}
\RequirePackage{float}
\RequirePackage[colorlinks,citecolor=blue,linkcolor=blue,urlcolor=blue]{hyperref}
\RequirePackage{graphicx}

\usepackage{amsmath,amsthm,amssymb,amsfonts}
\usepackage{mathtools}
\usepackage{upgreek}
\usepackage{booktabs}
\usepackage{multirow}
\usepackage{pifont}
\usepackage[shortlabels]{enumitem}
\usepackage{etoolbox}
\usepackage{algorithm}
\usepackage{algorithmicx}
\usepackage{algpseudocode}
\usepackage{pdflscape}
\usepackage{tikz}
\usetikzlibrary{arrows.meta,positioning,shapes.geometric,fit,decorations.pathreplacing}

\startlocaldefs

\newcommand{\p}{\mathbb{P}}

\newcommand{\R}{\mathbb{R}}
\newcommand{\E}{\mathbb{E}}
\newcommand{\dd}{\mathrm{d}}

\newcommand{\one}{\mathbf 1}

\newcommand{\bfK}{\mathbf{K}}

\newcommand{\indep}{\perp\!\!\!\perp}
\newcommand{\Pp}{\mathbb{P}}
\newcommand{\eps}{\varepsilon}

\newcommand{\norm}[1]{\left\lVert #1 \right\rVert}

\newcommand{\labelword}[2]{\phantomsection #1\def\@currentlabel{\unexpanded{#1}}\label{#2}}

\renewcommand{\cal}{\mathcal}
\newcommand{\calA}{\mathcal A}
\newcommand{\calB}{\mathcal B}

\newcommand{\calD}{\mathcal D}
\newcommand{\calE}{\mathcal E}

\newcommand{\calG}{\mathcal G}
\newcommand{\calH}{\mathcal H}
\newcommand{\calI}{\mathcal I}
\newcommand{\calM}{\mathcal M}
\newcommand{\calQ}{\mathcal Q}
\newcommand{\calR}{\mathcal R}
\newcommand{\calS}{\mathcal S}

\newcommand{\calT}{\mathcal T}
\newcommand{\calU}{\mathcal U}

\newcommand{\calX}{\mathcal X}

\DeclareMathOperator{\argmax}{argmax}
\DeclareMathOperator{\argmin}{argmin}

\DeclareMathOperator{\MMD}{MMD}
\DeclareMathOperator{\RMST}{RMST}

\DeclareMathOperator{\Var}{Var}

\theoremstyle{plain}
\newtheorem{theorem}{Theorem}[section]

\newtheorem{proposition}[theorem]{Proposition}
\newtheorem{corollary}[theorem]{Corollary}

\newtheorem{lemma}[theorem]{Lemma}

\theoremstyle{definition}

\newtheorem{remark}[theorem]{Remark}
\newtheorem{assumption}[theorem]{Assumption}

\AtBeginEnvironment{tabular*}{\small}
\AtBeginEnvironment{longtable}{\small}
\AtBeginEnvironment{algorithmic}{\small}

\endlocaldefs

\hypersetup{pdfauthor={Mehrdad Mohammadi and Douglas G. Simpson},
  pdftitle={DReg: Distributional Registration for Dynamic Risk Prediction with an Unknown Time Origin},
  pdfborder={0 0 0}}
\begin{document}

\begin{frontmatter}
\title{DReg: Distributional Registration for Dynamic Risk Prediction with an Unknown Time Origin}
\runtitle{Distributional Registration for Risk Prediction}
\begin{aug}
\author[A]{\fnms{Mehrdad}~\snm{Mohammadi}\ead[label=e1]{mehrdad3@illinois.edu}\orcid{0000-0001-7057-8850}}
\and
\author[B]{\fnms{Douglas G.}~\snm{Simpson}\ead[label=e2]{dgs@illinois.edu}\orcid{0000-0002-0500-9675}}

\address[A]{Beckman Institute,
University of Illinois Urbana-Champaign\\
\printead[presep={}]{e1}}
\address[B]{Department of Statistics,
University of Illinois Urbana-Champaign\\
\printead[presep={}]{e2}}
\runauthor{Mohammadi and Simpson}
\end{aug}

\begin{abstract}
Dynamic prediction in longitudinal studies often conditions on age or disease duration measured from an estimated rather than observed origin, leading to systematic timing errors. We propose distributional registration (DReg), a modular approach that constructs a calibrated age from pre-landmark biomarker histories before modeling residual event risk. The method aligns individual biomarker histories with age-indexed population templates through a weighted maximum mean discrepancy criterion between kernel mean embeddings, allowing timing information to arise from changes in the biomarker distribution rather than only from mean trajectories. We establish identification and consistency results, characterize the prediction information gap created by an unknown origin, and derive finite-history bounds showing how biomarker timing information, template accuracy, within-subject dependence, and optimization error affect origin recovery and prediction. DReg avoids specifying a parametric longitudinal biomarker model. In simulations, it outperforms mixed-model landmarking, joint-model and machine-learning competitors in most settings, and nearly always when the mixed and joint models use misspecified longitudinal working models. In the Multicenter AIDS Cohort Study, calibrated landmarking substantially improves discrimination relative to landmarking on the recorded clock. The approach is most useful when origin-time error affects prediction and the biomarker history contains information about biological progression.
\end{abstract}



\end{frontmatter}

\emergencystretch=3em
\section{Introduction}

Dynamic prediction uses information available at a time point to estimate the probability that an event-free subject will experience an event over a subsequent prediction window and updates this probability as new longitudinal measurements become available. These predictions are indexed by a recorded clinical time scale, such as age, gestational age, or time since disease onset. In many studies, however, the origin of that time scale is not observed directly. In HIV seroconverter cohorts, time since infection is often calculated from an estimated infection date, for example the midpoint between the last seronegative and first seropositive tests \citep{MunozXu1996,Lodi2011}. Gestational age is similarly based on an estimated conception date or the date of the last menstrual period \citep{Salomon2019,Doss2026}. In Alzheimer's disease, onset is gradual and may be reconstructed retrospectively from informant reports or the first diagnosis \citep{Kusoro2025}. An error in such an origin shifts every recorded time for the same subject by the same amount. It changes the age assigned to the subject at the landmark, but not the elapsed time from the landmark to the event. Nor does it change the spacing between longitudinal visits or their lags relative to the landmark.

In survival analysis with longitudinal biomarkers, two broad approaches are widely used. Landmarking models residual risk among subjects at risk at a prediction time using information available at that time \citep{vanHouwelingen2007,PutterVanHouwelingen2022}. Joint models instead specify the longitudinal biomarker and event-time processes together \citep{Rizopoulos2011,Rizopoulos2012,Andrinopoulou2021}. Both generally assume that the time scale used for prediction is measured from the correct origin. An unknown time origin differs from ordinary measurement error in the event time because the residual follow-up time after the landmark is unaffected by the common shift, while the absolute age used for conditioning is mislocated. Earlier approaches have used longitudinal biomarkers to estimate unknown infection or disease-onset times, often through parametric longitudinal models \citep{TaffeMay2008,Drylewicz2010}, while latent-time models use longitudinal measurements to align subjects on a common disease-time scale \citep{Li2018,Lespinasse2023,Hahnel2025}. More directly, \cite{Wang2023} addresses unknown time origins in time-to-event analysis through longitudinal biomarker registration within a semiparametric joint longitudinal-survival model. Our goal is different: we retain the risk-set structure of landmarking, use the longitudinal biomarkers to construct a calibrated landmark age, and then estimate residual risk with a separate survival learner.

We propose a registration framework for dynamic residual-risk prediction under a common origin shift. At a fixed landmark, the method estimates an age-indexed biomarker-distribution template among subjects still at risk and registers each subject to that template by a single translation of the subject's recorded visit times. The calibrated landmark age is the recorded landmark age minus the estimated registration shift, while the residual event outcome and the within-subject visit spacings are left unchanged. A centering restriction on the origin offsets, which we call the moment anchor, fixes the location of the calibrated age scale. Section~\ref{sec:registration-identification} gives the conditions under which this scale can be interpreted as latent age. Cross-fitting prevents a subject's own biomarker noise from entering the template used for calibration.

We use kernel mean embeddings (KMEs) to represent biomarker distributions in a reproducing kernel Hilbert space (RKHS). A characteristic kernel makes this representation injective \citep{Sriperumbudur2010, Gretton2012, Muandet2017}. At a given age and design value, the latent reference is the KME of the conditional biomarker law. We estimate an RKHS-valued regression function and compare each observed biomarker vector with its fitted reference at the shifted age. Proposition~\ref{prop:mmd-identity} shows that, under a conditional-mean condition, the expected excess loss for the latent reference is a weighted sum of squared maximum mean discrepancies (MMDs) between biomarker laws. Changes in variance, mixture proportions or dependence among markers can therefore carry timing information even when mean trajectories are flat.

The fitted shifts place subjects on a common calibrated age scale. How
accurately a fitted shift recovers an individual's origin offset depends on
the timing information in that subject's own history as well as on the
learned template. Because the calibrated age is a function of the observed
history, we compare prediction given the observed history with an oracle
predictor that also knows the origin, and we quantify the gap between them.

The broader curve-registration literature studies how to separate timing or phase variation from variation in the shape or magnitude of longitudinal trajectories \citep{RamsayLi1998,TangMuller2008,KneipRamsay2008,Marron2015,ChakrabortyPanaretos2021}. Within shifted-curve models, the number of observed curves and the number of measurements within each curve play different roles. In particular, the error in recovering an individual shift need not vanish when the number of measurements for that subject remains fixed \citep{BigotGendre2013}. Estimation of the common template can also depend on the full distribution of the random shifts, including properties of its Fourier transform \citep{BigotGadat2010,BigotGadatMarteau2010}. Our analysis connects these
results to the biomarker-distribution template used here, to selection into
the landmark risk set, and to the downstream residual-risk prediction. The
finite-history bounds in Section~\ref{sec:finite-history} quantify how much
one subject's history reveals about that subject's shift under the
distributional registration profile, and how this precision carries over to
prediction error. The conditional projection identities and the Gaussian
calculation in Section~\ref{sec:theory} are standard tools.

The contributions of this paper are as follows.
\begin{enumerate}
\item First, we propose distributional registration for fixed-time landmark prediction.
The method uses a shared kernel-embedding template and a single subject-level
translation of the recorded history. The registration step is fitted
separately from the survival model, so any residual-survival method can be
used in the second step.

\item Second, we develop the theory of distributional registration.
We give identification conditions for the registration target and residual
risk from the observed data. We establish consistency of the cross-fitted
registration rule under uniform convergence of the fitted template and
show why its population target can differ from the latent reference.
We quantify the gap in predictive information left by an unknown origin.
When the fitted template approximates a correctly located latent reference,
we derive finite-history bounds that separate template estimation error
from the timing information available in one subject's history.
These bounds show how the global separation and local curvature of the
MMD criterion, within-subject dependence and optimization error affect
origin recovery. They also give a sufficient effective number of visits
to achieve a specified prediction tolerance.
\end{enumerate}
We evaluate DReg in fourteen simulation scenarios and at four disease-duration
landmarks in the Multicenter AIDS Cohort Study (MACS).

Section~\ref{sec:problem} formalizes the common-shift model and residual-time invariance, and Section~\ref{sec:target} defines the calibrated prediction target and its relation to latent-age risk. Section~\ref{sec:methodology} gives the registration criterion, the anchor, the cross-fitted estimator, and the residual-survival step. Section~\ref{sec:theory} gives identification conditions, consistency of held-out registration, the information gap left by an unknown origin, and finite-history precision bounds. Sections~\ref{sec:simulation} and~\ref{sec:real_data} report the simulation study and the MACS analysis, and Section~\ref{sec:discussion} discusses scope, diagnostics, and limitations. An R package, simulation code, and analysis scripts are available at \url{https://github.com/mehrdadmhmdi/DReg}.

\section{Problem Setup}
\subsection{The common-shift model and residual-time invariance}
\label{sec:problem}
Consider $n$ independent subjects, indexed by $i=1,\dots,n$.
Subject $i$ has $K_i$ visits, indexed by $k=1,\dots,K_i$. Let
$A^{\ast}_{ik}$ be the latent age at visit $k$ and $B_{ik}\in\R^p$ the
biomarker vector measured at that visit. Let $X_i\in\R^q$ be the vector
of time-invariant covariates, and let $T_i^{\ast}$ and $C_i^{\ast}$ be
the latent event and censoring times. The observed data for subject $i$ are
\begin{equation*}
O_i = \Bigl(X_i,\ \{A_{ik},\,B_{ik}\}_{1\le k\le K_i},\ Y_i,\ \Delta_i \Bigr)
\ ,\quad
Y_i = \min(T_i,\,C_i)
\ ,\quad\text{and}\quad
\Delta_i = \one\{T_i\le C_i\},
\label{eq:observed-data}
\end{equation*}
where $A_{ik}$, $T_i$, and $C_i$ are the recorded counterparts of the latent variables. The recorded and latent time scales are linked by a single per-subject origin offset. We call the recorded time scale the \textit{recorded clock} and the time scale measured from the true origin the \textit{latent clock}. Throughout, $\eps_i$ is the origin offset of subject $i$, and \textit{shift} refers to a candidate or its fitted value.

\begin{assumption}[Common origin shift]
\label{ass:common-shift}
There is a subject-specific offset $\eps_i\in\R$ such that
\begin{equation}
A_{ik} = A^{\ast}_{ik}+\eps_i
\ ,\quad
T_i = T^{\ast}_i+\eps_i
\ ,\quad\text{and}\quad
C_i = C^{\ast}_i+\eps_i.
\label{eq:common-shift}
\end{equation}
Further conditional biomarker-law and noise requirements are stated where
they are used. The common-shift relation alone does not imply independence
after selection into a fixed recorded-landmark risk set.
\end{assumption}
We choose a prespecified follow-up time  $\mathfrak{t}_j$ as a \emph{landmark} on the recorded clock, common to all subjects. In landmarking, we restrict prediction to subjects who remain event-free and uncensored at that time, use their histories through that time, and start the prediction window at the landmark. Thus the event-free time required for eligibility is outside the prediction window. A visit at the landmark is unnecessary. We fix $j$ throughout the analysis of a given landmark. If several landmarks are of interest, we construct the risk set, calibrate ages, and fit the survival model separately at each one. For example, the MACS analysis in Section~\ref{sec:real_data} uses $(\mathfrak{t}_1,\mathfrak{t}_2,\mathfrak{t}_3,\mathfrak{t}_4)=(1,2,3,5)$ years. The latent counterpart of the landmark for subject $i$, $\mathfrak{t}^{\ast}_{ij}=\mathfrak{t}_j-\eps_i$, is unobserved and subject-specific. Eligibility is determined on the recorded clock. Write $\bfK_{ij}=\{k\in\{1,\dots,K_i\}: A_{ik}\le\mathfrak{t}_j\}$ for the indices of visits at or before the landmark. All visit sums and histories below use this set, whose size can differ across subjects. To enter the analysis, a subject must still be at risk and have at least one such visit. We define the observable landmark risk set as
\begin{equation*}
R_{ij} = \one\{\bfK_{ij}\neq\emptyset,\ Y_i>\mathfrak{t}_j\}
\ ,\quad
\calR_j = \{\,i: R_{ij}=1\,\}.
\label{eq:risk-set}
\end{equation*}
Write $P_j=\p(\cdot\mid R_{ij}=1)$ for the distribution in the landmark
risk set and $\E_{P_j}$ for expectation under this distribution. The
biomarker distribution in this risk set can differ from that of the
original cohort. Figure~\ref{fig:timing} shows how subjects at the same
recorded landmark can differ in latent age and in the number of visits
available for calibration.

All age-indexed templates and risk targets below are defined within $\{R_{ij}=1\}$. The latent residual event and censoring times from landmark $j$, and their observed counterparts are
\begin{equation*}
D^{\ast}_{ij} = T^{\ast}_i - \mathfrak{t}^{\ast}_{ij}
\ ,\quad
G^{\ast}_{ij} = C^{\ast}_i - \mathfrak{t}^{\ast}_{ij}
\ ,\quad
U_{ij} = Y_i - \mathfrak{t}_j
\ \text{and}\quad
\Delta_{ij} = \one\{Y_i>\mathfrak{t}_j\}\,\Delta_i\ .
\label{eq:residual-times}
\end{equation*}
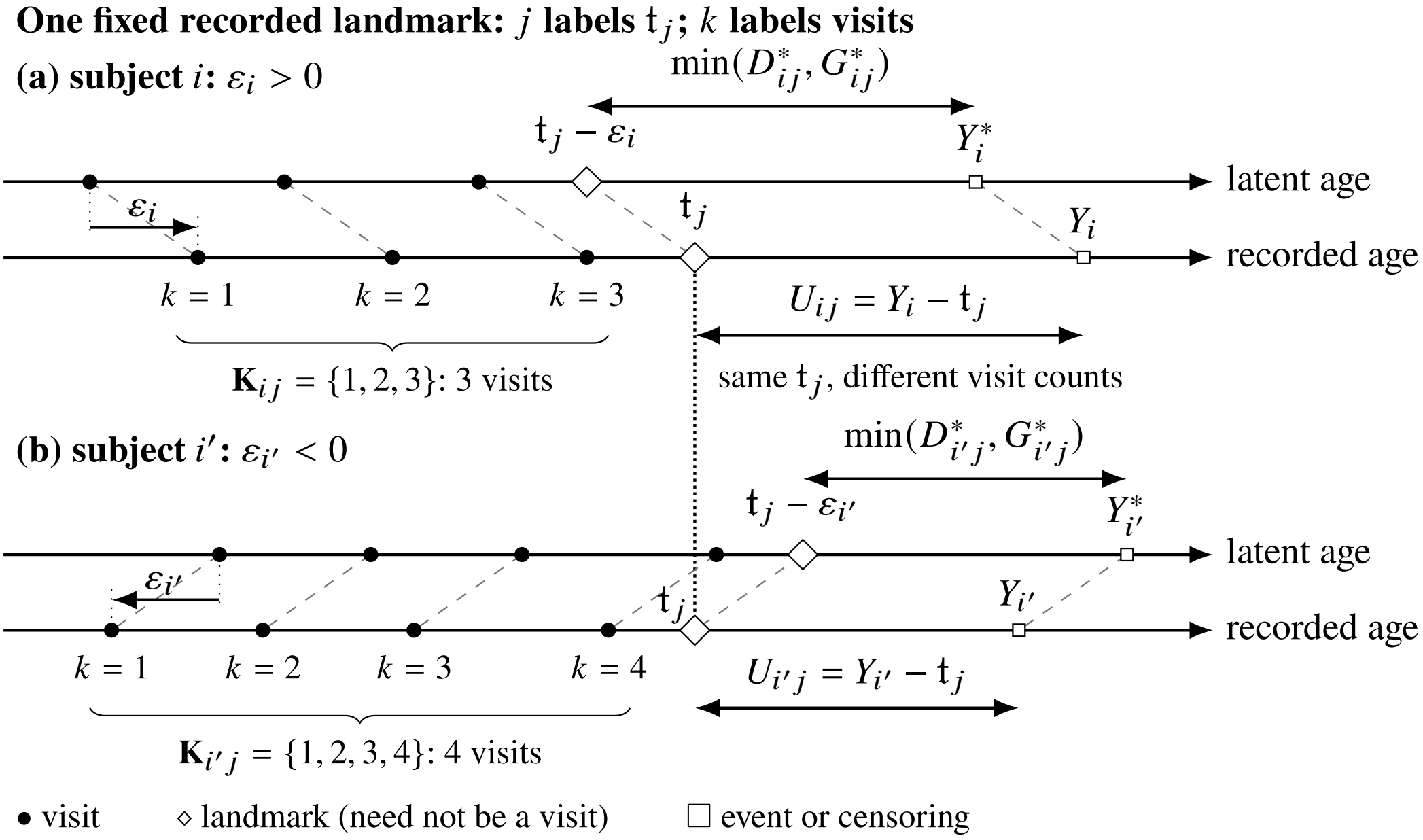
\begin{figure}[!tb]
\centering
\resizebox{0.98\linewidth}{!}{%
\begin{tikzpicture}[
  >=Latex,
  axis/.style={-{Latex[length=2.2mm]}, thick},
  visit/.style={circle, fill=black, inner sep=1.4pt},
  landmark/.style={diamond, draw=black, fill=white, inner sep=2pt},
  endpoint/.style={rectangle, draw=black, fill=white, inner sep=1.6pt},
  match/.style={dashed, thin, black!55},
  every node/.style={font=\small}
]
\node[font=\small\bfseries, anchor=west] at (0,1.45)
  {One fixed recorded landmark: $j$ labels $\mathfrak{t}_j$; $k$ labels visits};
\node[font=\small\bfseries, anchor=west] at (0,0.95)
  {(a) subject $i$: $\eps_i>0$};
\draw[axis] (0,0) -- (11.2,0) node[right]{latent age};
\draw[axis] (0,-0.7) -- (11.2,-0.7) node[right]{recorded age};
\foreach \x/\xr/\visitindex in {0.8/1.8/1,2.6/3.6/2,4.4/5.4/3}{
  \draw[match] (\x,0) -- (\xr,-0.7);
  \node[visit] at (\x,0) {};
  \node[visit] at (\xr,-0.7) {};
  \node[anchor=north, font=\footnotesize] at (\xr,-0.82) {$k=\visitindex$};
}
\draw[match] (5.4,0) -- (6.4,-0.7);
\draw[match] (9,0) -- (10,-0.7);
\node[landmark, label=above:{$\mathfrak{t}_j-\eps_i$}] at (5.4,0) {};
\node[landmark, label=above:{$\mathfrak{t}_j$}] at (6.4,-0.7) {};
\node[endpoint, label=above:{$Y_i^{\ast}$}] at (9,0) {};
\node[endpoint, label=above:{$Y_i$}] at (10,-0.7) {};
\draw[dotted] (0.8,-0.1) -- (0.8,-0.5);
\draw[dotted] (1.8,-0.32) -- (1.8,-0.6);
\draw[->, thick] (0.8,-0.42) -- node[above, inner sep=1pt] {$\eps_i$} (1.8,-0.42);
\draw[<->, thick] (5.4,0.7) -- node[above] {$\min(D^{\ast}_{ij},G^{\ast}_{ij})$} (9,0.7);
\draw[<->, thick] (6.4,-1.42) -- node[above] {$U_{ij}=Y_i-\mathfrak{t}_j$} (10,-1.42);
\draw[decorate, decoration={brace, mirror, amplitude=4pt}] (1.6,-1.42) -- (5.6,-1.42)
  node[midway, below=5pt, font=\footnotesize]
  {$\bfK_{ij}=\{1,2,3\}$: $3$ visits};
\draw[densely dotted, thick] (6.4,-0.85) -- (6.4,-4.0);
\node[fill=white, inner sep=3pt, font=\footnotesize, anchor=west]
  at (6.5,-1.85) {same $\mathfrak{t}_j$, different visit counts};
\begin{scope}[yshift=-3.45cm]
\node[font=\small\bfseries, anchor=west] at (0,0.95)
  {(b) subject $i'$: $\eps_{i'}<0$};
\draw[axis] (0,0) -- (11.2,0) node[right]{latent age};
\draw[axis] (0,-0.7) -- (11.2,-0.7) node[right]{recorded age};
\foreach \x/\xr/\visitindex in {2/1/1,3.4/2.4/2,4.8/3.8/3,6.6/5.6/4}{
  \draw[match] (\x,0) -- (\xr,-0.7);
  \node[visit] at (\x,0) {};
  \node[visit] at (\xr,-0.7) {};
  \node[anchor=north, font=\footnotesize] at (\xr,-0.82) {$k=\visitindex$};
}
\draw[match] (7.4,0) -- (6.4,-0.7);
\draw[match] (10.4,0) -- (9.4,-0.7);
\node[landmark, label=above:{$\mathfrak{t}_j-\eps_{i'}$}] at (7.4,0) {};
\node[landmark, label={[xshift=-2mm, yshift=-2mm]above:{$\mathfrak{t}_j$}}] at (6.4,-0.7) {};
\node[endpoint, label=above:{$Y_{i'}^{\ast}$}] at (10.4,0) {};
\node[endpoint, label=above:{$Y_{i'}$}] at (9.4,-0.7) {};
\draw[dotted] (2,-0.1) -- (2,-0.5);
\draw[dotted] (1,-0.32) -- (1,-0.6);
\draw[->, thick] (2,-0.42) -- node[above, inner sep=1pt] {$\eps_{i'}$} (1,-0.42);
\draw[<->, thick] (7.4,0.7) -- node[above] {$\min(D^{\ast}_{i'j},G^{\ast}_{i'j})$} (10.4,0.7);
\draw[<->, thick] (6.4,-1.42) -- node[above] {$U_{i'j}=Y_{i'}-\mathfrak{t}_j$} (9.4,-1.42);
\draw[decorate, decoration={brace, mirror, amplitude=4pt}] (0.8,-1.42) -- (5.8,-1.42)
  node[midway, below=5pt, font=\footnotesize]
  {$\bfK_{i'j}=\{1,2,3,4\}$: $4$ visits};
\end{scope}
\node[font=\footnotesize, anchor=west] at (0,-5.9)
  {$\bullet$ visit \qquad $\diamond$ landmark (need not be a visit) \qquad $\square$ event or censoring};
\end{tikzpicture}
}
\vspace{0.1cm}
\caption[Common origin-age error, landmarking, and shift-invariant residuals]{%
Fixed-time landmarking and the common origin shift in one construction.
Both subjects are at risk at the same recorded landmark $\mathfrak{t}_j$,
but have different observed visit counts and different unobserved latent
landmark ages. In both panels, $j$ labels the fixed landmark and $k$
labels visits; the landmark need not coincide with a visit.
Dashed segments pair the same visit, landmark, or follow-up endpoint on the
two clocks, translated by the subject's offset. With
$Y_i^{\ast}=\min(T_i^{\ast},C_i^{\ast})$, the two residual arrows in each
panel have equal length:
$U_{ij}=Y_i-\mathfrak{t}_j=Y_i^{\ast}-(\mathfrak{t}_j-\eps_i)=\min(D^{\ast}_{ij},G^{\ast}_{ij})$.
Only the visits in $\bfK_{ij}$ enter $\widebar H_{ij}$.
Registration calibrates the landmark age to
$\widetilde A_{ij}=\mathfrak{t}_j-\eta_j(\widebar H_{ij})$; this need not equal the
latent age $\mathfrak{t}_j-\eps_i$.}
\label{fig:timing}
\end{figure}
The common shift cancels directly from differences. For each
$k\in\bfK_{ij}$,
\begin{equation}
A_{ik}-\mathfrak{t}_j=A^*_{ik}-\mathfrak{t}^{\ast}_{ij}\quad \text{and}
\quad U_{ij}=\min(D^*_{ij},G^*_{ij}).
\label{eq:residual-invariance}
\end{equation}
On the risk set,
$\Delta_{ij}=\one\{D^*_{ij}\le G^*_{ij}\}$.
Figure~\ref{fig:timing} illustrates these identities. Registration calibrates the
conditioning age while retaining the residual outcome and the selected
within-subject lags.
\subsection{The calibrated prediction target}
\label{sec:target}
Let $\widebar H_{ij}$ be the observed history of subject $i$ through
landmark $j$:
\begin{equation*}
\widebar H_{ij} = \Bigl(
  X_i,\ V_{ij},\
  \{(A_{ik}-\mathfrak{t}_j,B_{ik})\}_{k\in\bfK_{ij}}
\Bigr).
\label{eq:history}
\end{equation*}
Here $V_{ij}$ collects any shift-invariant design variables used by the
template, such as assay batch or clinic. Omitting $V_{ij}$ when there
are no such variables gives the history of baseline covariates and
paired visit lags and biomarker measurements. Each component is
invariant to a common shift of the visit and landmark ages by
\eqref{eq:residual-invariance}. At fixed $j$, $\mathfrak{t}_j$ is known,
so the recorded visit age $A_{ik}$ is recoverable by adding that fixed
time to its lag. The registration rule can therefore be written as a
function of $\widebar H_{ij}$ alone.
The latent-age risk conditions on the unobserved latent landmark age,
\begin{equation}
\Theta^{\ast}_j(u\mid a,\widebar h) = \Pp\bigl(D^{\ast}_{ij}\le u \mid \mathfrak{t}^{\ast}_{ij}=a,\ \widebar H_{ij}=\widebar h,\ R_{ij}=1\bigr)
\label{eq:population-risk}
\end{equation}
Let $\eta_j$ denote the population registration rule defined in Section~\ref{sec:registration-criterion}. The calibrated landmark age and the calibrated prediction target are
\begin{align}
\widetilde A_{ij} &= \mathfrak{t}_j-\eta_j(\widebar H_{ij})
\label{eq:calibrated-age}\\[2pt]
\Theta_j(u\mid\widetilde a,\widebar h)
 &= \Pp\bigl(D^{\ast}_{ij}\le u \mid
     \widetilde A_{ij}=\widetilde a,\ \widebar H_{ij}=\widebar h,\ R_{ij}=1\bigr)\label{eq:silk-risk}
\end{align}
Because $\widetilde A_{ij}$ is a function of $\widebar H_{ij}$, $\Theta_j(u\mid\widetilde a,\widebar h)$ is defined on the graph $\{\widetilde a=\mathfrak{t}_j-\eta_j(\widebar h)\}$ and equals $\Pp(D^{\ast}_{ij}\le u\mid\widebar H_{ij}=\widebar h,\ R_{ij}=1)$ there. The corresponding survival function is $\calS_j(u\mid\widetilde a,\widebar h)= 1-\Theta_j(u\mid\widetilde a,\widebar h)$, and we call $\Psi_{ij}=(\widetilde A_{ij},\widebar H_{ij})$ the calibrated state.

The calibration rule is defined relative to a chosen reference template, the conditional kernel mean embedding (CME) defined in Section~\ref{sec:registration-criterion}. At fixed $j$, $\widetilde A_{ij}$ is a function of $\widebar H_{ij}$, so $\sigma(\widetilde A_{ij},\widebar H_{ij})=\sigma(\widebar H_{ij})$. The calibrated age can help a learner that uses only selected features of the history by providing a summary of timing information across visits. The full history and the calibrated state give the same population risk. Section~\ref{sec:information-gap} compares this risk with that of an oracle that also knows the origin. The two risks coincide when the remaining uncertainty about the origin is irrelevant to risk.
\section{Methodology}
\label{sec:methodology}

Measurements collected before a landmark can help establish a
subject's stage of disease if the biomarker distribution changes as
the disease progresses. At each recorded landmark $\mathfrak{t}_j$,
we use the eligible training subjects to estimate how that distribution
varies with age. For each subject we then compare the observed
biomarkers with the template at a series of visit ages obtained by a
common translation. Applying the fitted translation to the landmark
gives a calibrated age. A separate survival learner uses that age
and the observed history to estimate risk over a subsequent window
from the same recorded landmark.

The template itself is learned from histories with uncertain
origins. We estimate it jointly with the training subjects' shifts,
using a centering constraint to choose a reference age scale. With
the template fixed, calibrating a held-out subject reduces to a
one-dimensional search.

\subsection{Biomarker template and registration loss}
\label{sec:registration-criterion}

At landmark $j$, let
\[
Z_{ij}=\bigl(X_i,\ \{A_{ik}-\mathfrak{t}_j\}_{k\in\bfK_{ij}},\ V_{ij}\bigr)
\]
collect the baseline covariates, recorded visit lags, and optional
shift-invariant design information, such as assay batch or clinic.
As discussed in Section~S1 of the Supplementary Material, nonparametric
conditioning requires a suitably low-dimensional design representation,
because including a high-dimensional history in $Z_{ij}$ would make comparable
subjects too sparse without further modeling structure.

We use a single conditional biomarker law across the included visit
positions. Conditional on latent age and design within the landmark risk
set, the law is assumed not to depend further on the visit position.
For a latent visit age $a$ and design value $z$, define
\[
P_j^{\calB}(\cdot\mid a,z)
=\mathcal L\{B_{ik}\mid A^*_{ik}=a,\ Z_{ij}=z,\ R_{ij}=1,\ k\in\bfK_{ij}\}.
\]
The template is the age-indexed map of these distributions, rather than
a mean biomarker trajectory. To represent this map, let $k_\calB$ be a
bounded, continuous, characteristic kernel on $\R^p$, with RKHS $\calH_\calB$ and
feature map $\phi$ \citep{Aronszajn1950,BerlinetThomasAgnan2004}.
The reference template is the map $\mu_j:(a,z)\mapsto\mu_j(a,z)\in\calH_\calB$
whose value at each candidate age and design pair is the kernel mean
embedding of $P_j^{\calB}(\cdot\mid a,z)$. That is, $\mu_j$ is the
conditional kernel mean embedding,
\[
\mu_j(a,z)
=\E\{\phi(B_{ik})\mid A^*_{ik}=a,\ Z_{ij}=z,\ R_{ij}=1,\ k\in\bfK_{ij}\}.
\]
For two supported ages $a$ and $a'$ at the same design value $z$, the
maximum mean discrepancy (MMD) between the corresponding conditional
biomarker laws \citep{Muandet2017} is
\begin{equation}
\begin{aligned}
&\MMD^2_{k_\calB}\!\Bigl(
P_j^{\calB}(\cdot\mid a,z),\,
P_j^{\calB}(\cdot\mid a',z)\Bigr)=\norm{\mu_j(a,z)-\mu_j(a',z)}_{\calH_\calB}^2.
\end{aligned}
\label{eq:mmd}
\end{equation}
This is the MMD applied to two conditional laws at fixed
conditioning values. Because the kernel is characteristic, distinct
conditional biomarker laws have distinct embeddings
\citep{Sriperumbudur2010}. This allows the alignment to use age-related
distributional changes that need not appear in the biomarker mean.
One shared age-indexed template is fitted at each landmark, using the pre-landmark
observations from the training subjects. The visit schedule enters through $Z_{ij}$ rather than through
separate templates for different visit positions.

To estimate and regularize the template, we model it as an element of a
vector-valued RKHS. Let $k_\calX$ be a continuous real-valued kernel on candidate-age--design pairs $x=(a,z)$, and let
$\calH_\calX$ be its RKHS of real-valued functions. The template space is
the tensor-product space $\calG=\calH_\calX\otimes\calH_\calB$, which
consists of maps $x\mapsto\mu(x)\in\calH_\calB$. Its reproducing kernel is the
operator-valued kernel $\mathsf K(x,x')=k_\calX(x,x')\,I_{\calH_\calB}$,
where $I_{\calH_\calB}$ is the identity on $\calH_\calB$. Because the kernel is
a scalar times the identity, it applies the same smoothness in $x$ to every
direction of $\calH_\calB$ and does not link those directions to one another. The regularization penalty $\norm{\mu_j}_{\calG}^2$ is the squared norm of the template map in this RKHS, whereas the discrepancy in \eqref{eq:subject-loss} uses the output-space norm in $\calH_\calB$.

Each visit contributes a discrepancy between its observed biomarker
vector and the reference at its candidate age. To weight those
contributions, fix a bounded nonnegative function $w_j$ of the
recorded time lag and define
\begin{equation}
\omega_{ijk} = w_j\bigl(A_{ik}-\mathfrak{t}_j\bigr)
\ ,\qquad
W_{ij} = \sum_{k\in\bfK_{ij}}\omega_{ijk}>0
\quad \text{and}
\quad 
q_{ijk}=\frac{\omega_{ijk}}{W_{ij}}.
\label{eq:weights}
\end{equation}
The weights are computed from observable, shift-invariant lags
\eqref{eq:residual-invariance}. Eligibility additionally requires $W_{ij}>0$, which is automatic when $w_j>0$ and otherwise removes subjects with no visit in the weighted window from $\calR_j$. Equal weights, $w_j=w\equiv1$, give each
included visit the same contribution for all landmarks. Weights favoring smaller elapsed
lags emphasize measurements nearer the landmark. Their normalization
makes the criterion an average within each subject, even when subjects
have different numbers of visits. Concentrated weights reduce the
effective number of observations used for alignment, as discussed in
Section~\ref{sec:finite-history}. These within-subject weights are not
the between-subject weights of Beran's estimator in
Section~S2 of the Supplementary Material.

Let $\calE\subset\R$ be a compact interval of candidate shifts, in
the same units as age. It specifies the offsets considered in both
template fitting and calibration. The range should cover plausible
origin errors and keep the translated ages in a region where the
reference can be evaluated. For any $e\in\calE$,
apply the same shift to all of subject $i$'s recorded visit ages to
obtain $A_{ik}-e$. The biomarker values and the relative spacing of
the visits are preserved. The registration loss is
\begin{equation}
L_{ij}(e,\mu_j)
 = \sum_{k\in\bfK_{ij}}q_{ijk}\,
   \norm{\phi(B_{ik})-\mu_j(A_{ik}-e,\,Z_{ij})}_{\calH_\calB}^2 .
\label{eq:subject-loss}
\end{equation}
At visit $k$, the discrepancy in \eqref{eq:subject-loss} compares the
embedding of the single observed biomarker vector $B_{ik}$ with the
reference embedding at the candidate age $A_{ik}-e$. Its squared
distance is the squared MMD between a point mass at $B_{ik}$ and the
reference law at that age. For each $e$, we average these distances
using the visit weights
$q_{ijk}$. Changing $e$ changes all the reference ages together.
The resulting function of $e$ is the subject's \emph{registration
profile}. Under the conditional-mean assumption in
Proposition~\ref{prop:mmd-identity}, the expected excess loss relative
to the true shift is a weighted sum of squared MMDs between the
biomarker laws at true and candidate ages.

For a fixed reference template, the registration rule $\eta_j$
maps an observed history to one offset that attains the smallest
weighted loss:
\[
\eta_j(\widebar H_{ij})\in\argmin_{e\in\calE}L_{ij}(e,\mu_j)\quad \text{and}
\quad 
\widetilde A_{ij}=\mathfrak{t}_j-\eta_j(\widebar H_{ij}).
\]
We assume that $\mu_j$ is continuous in age. Every template in $\calG$ has
this property, because the kernel $k_\calX$ is continuous. The profile
$e\mapsto L_{ij}(e,\mu_j)$ is then continuous on the compact interval $\calE$,
and its minimum is therefore attained. When several offsets attain the
minimum, we take $\eta_j(\widebar H_{ij})$ to be the smallest of them. This
choice makes $\eta_j$ a measurable function of the history, by
Lemma~\ref{lem:app-argmin-measurable} in Appendix~\ref{app:proofs}.

The rule $\eta_j$ is a single function that is shared by all subjects at
landmark $j$. Applying this function to the history of subject $i$ gives
one offset, $\eta_j(\widebar H_{ij})$, and the minimization defines this
offset even when it has no closed form. The rule differs across landmarks
because the loss $L_{ij}(e,\mu_j)$ depends on the landmark in three ways.
It depends on the template $\mu_j$, which is fitted separately at each
landmark. It depends on the landmark time $\mathfrak t_j$, which determines
the pre-landmark visits and their lags. It also depends on the visit
weights $\omega_{ijk}$, which are computed from those lags. Because each
history is finite and noisy, the offset $\eta_j(\widebar H_{ij})$ can
differ from the true offset $\eps_i$.

\subsection{Anchoring the reference age scale}
\label{sec:anchoring}

The registration loss alone cannot locate the age axis. If all time origin shifts
are increased by a constant $c$, the template can be translated to
$\mu_j(a+c,z)$ and give the same fitted agreement wherever the
translated shifts and template are admissible. We fix this common
translation by imposing a centering restriction on the latent origin
offsets. Let $r(X_i)\in\R^{d_r}$ be a prespecified baseline basis
containing an intercept.
\begin{assumption}[Moment anchor]
\label{ass:anchor}
The product $r(X_i)\eps_i$ is integrable under $P_j$, and
\begin{equation}
\E\{r(X_i)\eps_i\mid R_{ij}=1\}=0.
\label{eq:landmark-anchor}
\end{equation}
\end{assumption}
Selection into the risk set at $\mathfrak t_j$ can move the mean of the
offsets away from zero, even when the offsets have mean zero in the
original cohort. This happens because eligibility depends on the recorded
follow-up time and on the availability of pre-landmark visits. For
example, in HIV cohorts where follow-up is timed from the first positive
test, individuals diagnosed long after infection reach a given recorded
landmark with a longer true infection duration and so are more likely to
have progressed to AIDS beforehand, which leaves the risk set enriched for
individuals diagnosed soon after infection. For this reason,
Assumption~\ref{ass:anchor} centers the offsets within the risk set. Its
intercept component sets the mean offset in the risk set to zero, and its
remaining components impose the same restriction weighted by the baseline
covariates.

At landmark $j$, let $\calI_j\subseteq\calR_j$ denote the eligible
subjects used for training. In a validation split, $\calI_j$ contains
only the eligible subjects assigned to training. Because the offsets are
unobserved, the joint fit imposes the sample counterpart of
Assumption~\ref{ass:anchor} on the candidate shifts,
\[
\sum_{i\in\calI_j}r(X_i)e_i=0.
\]
We refer to this constraint as the sample moment anchor. It is always
feasible when the candidate interval $\calE$ contains zero, because
setting every shift to zero satisfies it. The constraint applies only to
the joint fit. For a held-out subject, the fitted template is fixed and
the shift minimizes the profile loss without any constraint.

The sample moments of the true offsets need not be exactly zero, even
when Assumption~\ref{ass:anchor} holds. The constraint removes the common
translation of the age axis, but some covariate-dependent translations
can remain admissible. Section~\ref{sec:registration-identification}
characterizes these translations.

\subsection{Joint estimation of shifts and template}
\label{sec:estimator}

Write $n_j=|\calI_j|$ and let
$\mathbf e_j=\{e_i\}_{i\in\calI_j}\in\calE^{n_j}$ collect the candidate
shifts of the training subjects at landmark $j$. The same criterion is
used when a fold complement replaces $\calI_j$ in cross-fitting. The
template belongs to the separable RKHS $\calG$ defined in
Section~\ref{sec:registration-criterion}. We estimate the shifts and the
template together by minimizing the average subject-level registration
loss plus a penalty on the template norm,
\begin{align}
Q_j(\mu_j,\mathbf e_j)
 & = \frac{1}{n_j}\sum_{i\in\calI_j}L_{ij}(e_i,\mu_j)
   + \gamma_j\norm{\mu_j}_{\calG}^2 \nonumber\\
 & = \frac{1}{n_j}\sum_{i\in\calI_j}\sum_{k\in\bfK_{ij}}q_{ijk}\,
   \norm{\phi(B_{ik})-\mu_j(A_{ik}-e_i,\,Z_{ij})}_{\calH_\calB}^2
   + \gamma_j\norm{\mu_j}_{\calG}^2.
\label{eq:empirical-objective}
\end{align}
The anchored estimator is
\begin{equation}
(\widehat{\mu}_j,\widehat{\mathbf e}_j)
 \in \argmin_{\substack{
   \mu_j\in\calG,\
   \mathbf e_j\in\calE^{n_j},\
   \sum_{i\in\calI_j}r(X_i)e_i=0
 }} Q_j(\mu_j,\mathbf e_j).
\label{eq:training-estimator}
\end{equation}
The fitted training shifts align the observations and fix the reference
age scale of the template. They are nuisance parameters for learning the
template. They are not used as calibrated ages in the survival model.
Instead, each training subject is registered to a template fitted
without that subject's fold, as described in
Section~\ref{sec:crossfitted-calibration}.

The idealized alternating procedure first updates the shared template and
then updates the subject shifts. Section~\ref{sec:algorithm} discusses
its numerical limitations. For fixed $\mathbf e_j$, the template update
uses all training subject-visit pairs
$\mathcal J_j=\{(i,k):i\in\calI_j,\ k\in\bfK_{ij}\}$. Write
$x_{ik}(e_i)=(A_{ik}-e_i,Z_{ij})$ for the shifted input of visit $k$ of
subject $i$. With rows and columns indexed by $\mathcal J_j$, define
\[
\begin{aligned}
\mathbf K_{\calX}(\mathbf e_j)
 &=\bigl[k_{\calX}(x_{ik}(e_i),x_{i'k'}(e_{i'}))\bigr]_{(i,k),(i',k')\in\mathcal J_j}\\
\mathbf k_{\calX}(x,\mathbf e_j)
 &=\bigl[k_{\calX}(x_{ik}(e_i),x)\bigr]_{(i,k)\in\mathcal J_j}\\
\mathbf D_j
 &
=\operatorname{diag}\{q_{ijk}\}_{(i,k)\in\mathcal J_j}
\end{aligned}
\]
For $\gamma_j>0$, the vector-valued representer theorem
\citep{Micchelli2005,Grunewalder2012} gives the RKHS ridge-regression
update
\begin{equation}
\widehat\mu_{j}(x)
 =\sum_{(i,k)\in\mathcal J_j}\theta_{ijk}(x,\mathbf e_j)\,\phi(B_{ik})
\label{eq:embedding-estimator}
\end{equation}
with coefficients
\begin{equation}
\boldsymbol\theta_j(x,\mathbf e_j)
 =\mathbf D_j^{1/2}
  \bigl[\mathbf D_j^{1/2}\mathbf K_{\calX}(\mathbf e_j)\mathbf D_j^{1/2}
        +n_j\gamma_j\mathbf I\bigr]^{-1}
  \mathbf D_j^{1/2}\mathbf k_{\calX}(x,\mathbf e_j).
\label{eq:embedding-coefficients}
\end{equation}
The template is therefore a regression of the biomarker embeddings on the
shifted visit ages and on design variables that do not change with the
time origin. A visit with zero weight receives a zero coefficient.
Because $\mathsf K=k_\calX\,I_{\calH_\calB}$, the coefficients
$\theta_{ijk}$ are real numbers, and the same coefficients apply in every
direction of $\calH_\calB$.

With the updated template held fixed, the algorithm then updates the shift
vector subject to the sample moment anchor. The joint problem is
nonconvex, so the implementation runs from multiple starting values and
keeps the solution with the smallest objective.
Algorithm~\ref{alg:silk-registration} gives the complete procedure.
Whether the jointly fitted template recovers the latent-reference
embedding is a separate question, which
Section~\ref{sec:registration-identification} addresses.

\subsection{Held-out calibration and cross-fitting}
\label{sec:crossfitted-calibration}

The survival model needs a calibrated age for every training subject,
and prediction needs one for every new subject. In both cases the
subject is registered to a template that was fitted without that
subject. 

Let $\mu\in\calG$ be a template that was fitted without subject $i$ and
is held fixed. The subject's profile loss is the loss in
\eqref{eq:subject-loss} evaluated at this template,
\begin{equation}
\widehat L_{ij}(e;\mu)=L_{ij}(e,\mu)\quad ,\ \text{for}
\ e\in\calE.
\label{eq:profile-loss}
\end{equation}
The kernel expansion in Section~S3.1 of the Supplementary Material expresses
this loss through observed kernel values. The estimated shift and the
corresponding calibrated age are
\begin{equation}
\widehat\eta_j(\widebar H_{ij};\mu)\in\argmin_{e\in\calE}\widehat L_{ij}(e;\mu)\quad \text{and}
\quad 
\widehat{\widetilde A}_{ij}(\mu)=\mathfrak{t}_j-\widehat\eta_j(\widebar H_{ij};\mu),
\label{eq:estimated-score}
\end{equation}
where ties are broken by the smallest minimizer, as for the population
rule $\eta_j$. Unlike the joint fit, this minimization does not impose
the sample moment anchor, because the template already fixes the age
scale. The shift is computed numerically by a grid search over $\calE$,
followed by one-dimensional refinement where applicable.

We apply this rule in two ways. For training subjects, $\mu$ is a
template fitted without the subject's fold. For a new subject, $\mu$ is
the template $\widehat\mu_j$ fitted on all training subjects.

For the training subjects, partition $\calI_j$ into $F$ disjoint folds
$\calI_j^{(1)},\dots,\calI_j^{(F)}$. For each fold $f$, fit the anchored template $\widehat\mu_j^{(-f)}$ by
\eqref{eq:training-estimator} with $\calI_j\setminus\calI_j^{(f)}$ in
place of $\calI_j$. For each $i\in\calI_j^{(f)}$, the cross-fitted
calibrated age and calibrated state are
\[
\widehat{\widetilde A}{}^{\,\mathrm{cf}}_{ij}
 =\widehat{\widetilde A}_{ij}\bigl(\widehat\mu_j^{(-f)}\bigr)\quad \text{and}
\quad 
\widehat\Psi^{\,\mathrm{cf}}_{ij}
 =\bigl(\widehat{\widetilde A}{}^{\,\mathrm{cf}}_{ij},\widebar H_{ij}\bigr).
\]
Each training subject is therefore registered to a template learned
from the other folds. The survival model is fitted to the cross-fitted
states of all training subjects together with their residual outcomes.

For a $\mathrm{new}$ subject at landmark $j$, the calibrated age and the prediction state are
\[
\widehat{\widetilde A}_{\mathrm{new},j}
 =\widehat{\widetilde A}_{\mathrm{new},j}(\widehat\mu_j)\quad \text{and}
\quad 
\widehat\Psi_{\mathrm{new},j}
 =\bigl(\widehat{\widetilde A}_{\mathrm{new},j},\widebar H_{\mathrm{new},j}\bigr).
\]
The search interval for a held-out subject can be narrowed using
information available at the landmark, but never using outcomes after
the landmark. The bounds in Section~\ref{sec:finite-history} assume that
the narrowed interval still contains the true shift and that their
noise assumptions continue to hold given the chosen interval. If the
interval is chosen from the same biomarker values that are used for
registration, these assumptions can fail, and the interval should then
be chosen from a separate part of the history.
Section~S4.2 of the Supplementary Material describes the interval used in
the simulations.
\subsection{Residual-survival prediction}
\label{sec:survival-layer}
The registration step supplies the covariates for the survival model. It
does not change the observed time from the landmark to an event or to
censoring. By~\eqref{eq:residual-invariance}, the pairs
$(U_{ij},\Delta_{ij})$ already represent the latent residual follow-up.
We therefore fit a right-censored survival learner to
$\{(U_{ij},\Delta_{ij},\widehat\Psi^{\,\mathrm{cf}}_{ij}):i\in\calI_j\}$
and use it to predict $\widehat\calS_j(u\mid\widehat\Psi_{\mathrm{new},j})$
for a new subject. The corresponding event risk is
$\widehat\Theta_j(u\mid\widehat\Psi_{\mathrm{new},j})
=1-\widehat\calS_j(u\mid\widehat\Psi_{\mathrm{new},j})$.

DReg separates registration from survival prediction. It uses the
biomarker history to estimate a calibrated age without specifying a
parametric trajectory for each marker or a joint likelihood for
biomarkers and survival. This lets us choose the survival learner
separately. We use a semiparametric Cox model \citep{Cox1972} with
an unspecified baseline hazard. The proportional hazards assumption
and the chosen form of the covariate effects apply equally to the
recorded and calibrated ages. The MACS analysis uses the
residual-time Cox model described below. The simulation study uses
the same model with the calibrated and the recorded landmark age
(Section~\ref{sec:sim-procedures}).
Section~S2 there describes Beran's conditional Kaplan--Meier
estimator \citep{Beran1981} as a nonparametric alternative for
low-dimensional summaries, together with its cross-fitted prediction
algorithm. Section~\ref{sec:registration-identification} gives the
conditions under which residual risk is identified under censoring.

Let $g$ be a map from a calibrated state to a finite-dimensional feature
vector. In training, we use $v_{ij}=g(\widehat\Psi^{\,\mathrm{cf}}_{ij})$
in the hazard model
\[
\lambda_j(u\mid v_{ij})
 =\lambda_{0j}(u)\exp(\beta_j^\top v_{ij}),\qquad u\ge0.
\]
If proportional hazards holds for the corresponding population state,
then $\beta_j$ describes the conditional residual hazard given these
features. If it does not hold, $\beta_j$ is the partial-likelihood
projection. The estimate $\widehat\beta_j$ maximizes the partial
likelihood, with Breslow's convention for tied event times, and the
baseline cumulative hazard is estimated by the Breslow estimator
\begin{equation}
\widehat\Lambda_{0j}(u)
 =\sum_{i\in\calI_j}
  \frac{\Delta_{ij}\,\one\{U_{ij}\le u\}}
       {\sum_{l\in\calI_j}\one\{U_{lj}\ge U_{ij}\}\exp(\widehat\beta_j^\top v_{lj})}\ . 
\label{eq:breslow}
\end{equation}
For a new subject with features
$v_{\mathrm{new},j}=g(\widehat\Psi_{\mathrm{new},j})$, the predicted
residual survival is
\begin{equation}
\widehat\calS_j(u\mid\widehat\Psi_{\mathrm{new},j})
 =\exp\bigl\{-\widehat\Lambda_{0j}(u)\exp(\widehat\beta_j^\top v_{\mathrm{new},j})\bigr\} \ .
\label{eq:cox-prediction}
\end{equation}
The software standardizes the features and removes constant or collinear
columns before fitting. It returns the marginal Kaplan--Meier prediction
when no feature remains or when the partial-likelihood fit fails.

For a comparison that holds the features fixed, define the recorded-age,
calibrated-age and fitted calibrated-age feature vectors as
\[
V^A_{ij}=g(\mathfrak{t}_j,\widebar H_{ij}),\qquad
\widetilde V_{ij}=g(\widetilde A_{ij},\widebar H_{ij})\quad \text{and}
\quad 
\widehat{\widetilde V}{}^{\,\mathrm{cf}}_{ij}
 =g\bigl(\widehat{\widetilde A}{}^{\,\mathrm{cf}}_{ij},\widebar H_{ij}\bigr).
\]
All other covariates, biomarker summaries, interactions, transformations
and tuning choices in $g$ are the same in both models. The contrast
between the model fitted on $V^A_{ij}$ and the model fitted on
$\widehat{\widetilde V}{}^{\,\mathrm{cf}}_{ij}$ therefore measures the
effect of replacing the recorded age by the fitted calibrated age within
the chosen feature map. Because the calibrated age is computed from the
earlier biomarker history, this contrast does not separate a true
correction of the clock from a compression of the history into one
coordinate. Section~S5.5 of the Supplementary Material reports this
comparison in MACS for both full and reduced covariate sets.

\subsection{Algorithms and diagnostics}\label{sec:algorithm}
Algorithms~\ref{alg:silk-registration} and~\ref{alg:silk-prediction}
describe the proposed distributional registration procedure, which we
call DReg, at a fixed landmark. Algorithm~\ref{alg:silk-prediction}
uses the Cox working model of Section~\ref{sec:survival-layer}, and
Algorithm~S1 in Section~S2 of the Supplementary Material gives
the corresponding steps with Beran's estimator. Eligibility is set by the
observed landmark risk set. Conditional on eligibility, registration uses
only biomarkers and shifted ages. Residual outcomes enter only after the
cross-fitted calibrated states are constructed. The shift update in~\eqref{eq:training-estimator} is coupled across subjects through the moment constraint. Our implementation uses multistart alternating updates and random Fourier features \citep{RahimiRecht2007}. It returns an approximate constrained solution. Section~S3 of the Supplementary Material describes the solver and diagnostics. The simulation study instead uses exact kernel matrices and a single start from zero shifts. Sections~S4.2 and~S5.2 specify the settings and search ranges used in simulation and in MACS.

To assess how precisely the new subject's shift is determined, we define the near-minimizer set and the separated alignment gap of the new-subject profile,
\begin{equation}
\begin{aligned}
\widehat\calM_{\mathrm{new},j}(\tau_L)
 &= \Bigl\{e\in\calE:\ \widehat L_{\mathrm{new},j}(e;\widehat\mu_j)
     \le \inf_{v\in\calE}\widehat L_{\mathrm{new},j}(v;\widehat\mu_j)+\tau_L\Bigr\}\ ,\\
\widehat\Gamma_{\mathrm{new},j}(d)
 &= \inf_{\substack{e\in\calE\\|e-\widehat\eta_{\mathrm{new},j}|\ge d}}
     \bigl\{\widehat L_{\mathrm{new},j}(e;\widehat\mu_j)-\widehat L_{\mathrm{new},j}(\widehat\eta_{\mathrm{new},j};\widehat\mu_j)\bigr\}.
\end{aligned}
\label{eq:diagnostic-set}
\end{equation}
The near-minimizer set $\widehat{\mathcal M}_{\mathrm{new},j}(\tau_L)$ collects all candidate shifts whose fitted registration loss is no more than \(\tau_L\) above the minimum. Thus, it describes the range of shifts that fit the subject's biomarker history nearly as well as the estimated shift \(\widehat{\eta}_{\mathrm{new},j}\). Its width, $\sup \widehat{\mathcal M}_{\mathrm{new},j}(\tau_L)
-
\inf \widehat{\mathcal M}_{\mathrm{new},j}(\tau_L)$, measures how broadly the loss profile remains near its minimum. A narrow set indicates that only shifts close to $\widehat{\eta}_{\mathrm{new},j}$ achieve nearly optimal alignment, whereas a wide set indicates that many different shifts provide similar fits.

The separated alignment gap $\widehat{\Gamma}_{\mathrm{new},j}(d)
$ asks a complementary question. Among all candidate shifts at least \(d\) years away from \(\widehat{\eta}_{\mathrm{new},j}\), it records the smallest increase in fitted registration loss relative to the minimum. A large value therefore means that every sufficiently distant alternative fits appreciably worse, whereas a small value means that at least one substantially different shift fits nearly as well.

Here \(\tau_L\ge0\) is a loss tolerance and \(d>0\) is a separation in years, both chosen by the analyst. Together, the two diagnostics describe how strongly the fitted profile localizes the subject-specific shift. A narrow near-minimizer set together with a large separated alignment gap indicates a well-separated profile, while a wide near-minimizer set or a small gap indicates weak separation under the fitted template, kernel, and search domain. These are diagnostics of the fitted alignment profile. Even a sharply separated minimum does not by itself imply that \(\widehat{\eta}_{\mathrm{new},j}\) equals the subject's true origin offset.

\begin{algorithm}[!tb]
\footnotesize
\caption{DReg: anchored registration on a landmark training set}
\label{alg:silk-registration}
\begin{algorithmic}[1]
\Require Training set $\calI_j\subseteq\calR_j$; candidate set $\calE$; lag-weight function $w_j$ of~\eqref{eq:weights}; kernels $k_\calB$ and $k_{\calX}$;
  penalty $\gamma_j$; anchor basis $r$; starts $B_0$; tolerances $\delta_{\mathbf e}$ and $\delta_Q$
\Ensure Template $\widehat{\mu}_j$; training shifts $\widehat{\mathbf e}_j$; attained objective
\State Draw $B_0$ initial shift vectors $\mathbf e^{(0,b)}\in\calE^{n_j}$ with $\sum_{i\in\calI_j}r(X_i)e_i^{(0,b)}=0$
\For{$b=1$ to $B_0$}
  \State Set $\mathbf e^{(b)}\leftarrow\mathbf e^{(0,b)}$
  \Repeat
    \State Form inputs $x_{ik}(e_i^{(b)})=(A_{ik}-e_i^{(b)},Z_{ij})$
      for all $(i,k)\in\mathcal J_j$
    \State Update the shared template $\widehat\mu_j^{(b)}$
      by~\eqref{eq:embedding-estimator}--\eqref{eq:embedding-coefficients}
    \State Update shifts:
      $\mathbf e^{(b)}\in\argmin_{\mathbf e\in\calE^{n_j},\,
        \sum_{i\in\calI_j}r(X_i)e_i=0}
        Q_j(\widehat{\mu}_j^{(b)},\mathbf e)$
  \Until{the shift change is below $\delta_{\mathbf e}$ and the objective change is below $\delta_Q$}
\EndFor
\State \Return the converged pair with the smallest attained objective
\end{algorithmic}
\end{algorithm}

\begin{algorithm}[!tb]
\footnotesize
\caption{DReg: cross-fitted residual-risk prediction with the Cox working model}
\label{alg:silk-prediction}
\begin{algorithmic}[1]
\Require Eligible training set $\calI_j$; new-subject history
  $\widebar H_{\mathrm{new},j}$; horizons $\calU$; feature map $g$;
  finite set $\calT_j$ of candidate tuning values; number of folds $F$
\Ensure Residual survival and risks at the horizons in $\calU$,
  alignment diagnostic
\State Select tuning values in $\calT_j$ by training-only validation (Section~\ref{sec:kernel-choice})
\State Partition $\calI_j$ into folds $\calI_j^{(1)},\dots,\calI_j^{(F)}$
\For{$f=1$ to $F$}
  \State Fit $\widehat\mu_j^{(-f)}$ on $\calI_j\setminus\calI_j^{(f)}$
    (Algorithm~\ref{alg:silk-registration})
  \For{$i\in\calI_j^{(f)}$}
    \State Compute the shift $\widehat\eta_j(\widebar H_{ij};\widehat\mu_j^{(-f)})$
      by~\eqref{eq:estimated-score}
    \State Set $\widehat\Psi^{\,\mathrm{cf}}_{ij}
      =(\widehat{\widetilde A}{}^{\,\mathrm{cf}}_{ij},\widebar H_{ij})$, where
      $\widehat{\widetilde A}{}^{\,\mathrm{cf}}_{ij}=\mathfrak t_j-\widehat\eta_j(\widebar H_{ij};\widehat\mu_j^{(-f)})$
  \EndFor
\EndFor
\State Fit the Cox working model to
  $\{(U_{ij},\Delta_{ij},g(\widehat\Psi^{\,\mathrm{cf}}_{ij})):i\in\calI_j\}$
  by maximum partial likelihood, giving $\widehat\beta_j$, and compute
  $\widehat\Lambda_{0j}$ by~\eqref{eq:breslow}
\State Fit $\widehat\mu_j$ on all of $\calI_j$
  (Algorithm~\ref{alg:silk-registration})
\State Compute the shift
  $\widehat\eta_{\mathrm{new},j}=\widehat\eta_j(\widebar H_{\mathrm{new},j};\widehat\mu_j)$
  by~\eqref{eq:estimated-score}
\State Set $\widehat\Psi_{\mathrm{new},j}
  =(\mathfrak{t}_j-\widehat\eta_{\mathrm{new},j},\widebar H_{\mathrm{new},j})$
  and $v_{\mathrm{new},j}=g(\widehat\Psi_{\mathrm{new},j})$
\For{$u\in\calU$}
  \State Compute $\widehat\calS_j(u\mid\widehat\Psi_{\mathrm{new},j})$
    by~\eqref{eq:cox-prediction} and $\widehat\Theta_j=1-\widehat\calS_j$
\EndFor
\State Retain $e\mapsto\widehat L_{\mathrm{new},j}(e;\widehat\mu_j)$ as the
  alignment diagnostic
\State \Return $\widehat\calS_j$, $\widehat\Theta_j$, alignment diagnostic
\end{algorithmic}
\end{algorithm}

\subsection{Choice of the biomarker kernel}
\label{sec:kernel-choice}

The kernel $k_\calB$ determines which changes in the biomarker
distribution the registration loss can detect from a finite history.
Every characteristic kernel separates two distinct distributions in the
population. In a sample the bandwidth sets the scale at which
differences carry weight, and a kernel on the whole biomarker vector
gives little weight to a change confined to one marker or to one pair
of markers. The power of MMD comparisons depends strongly on this
choice, and selecting or aggregating over a collection of kernels is
preferred to a single default such as the median-distance bandwidth
\citep{GrettonEtAl2012,Schrab2023}. We therefore allow a finite set of
candidate kernels $k_\calB^{(1)},\dots,k_\calB^{(C)}$, each bounded,
continuous and characteristic, and choose among them from the training
histories. With $C=1$ the kernel is fixed in advance.

A convenient candidate set varies the bandwidth and the coordinates on
which the kernel acts. The bandwidth is a multiple of the median
pairwise distance \citep{Gretton2012}. For the coordinates, let
$\mathcal S$ be a collection of subsets of the $p$ markers that
contains the full set, and let $k_S$ be a kernel on the coordinates
$b_S$ of $b$ in $S$. The averaged kernel
\[
k_\calB^{\mathcal S}(b,b')
=\frac{1}{|\mathcal S|}\sum_{S\in\mathcal S}k_S(b_S,b_S')
\]
is a sum of kernels on subsets of the input variables, the additive
form of Duvenaud, Nickisch and Rasmussen \citep{DuvenaudEtAl2011}. The squared MMD is linear in the
kernel, so under $k_\calB^{\mathcal S}$ it equals the average of the
squared MMDs under the $k_S$. It vanishes only if every term vanishes.
Hence $k_\calB^{\mathcal S}$ is characteristic whenever the kernel on
the full vector is, and a change in one marker or one pair contributes
a term that the remaining coordinates do not dilute.

The choice among candidates cannot use the residual outcomes, because
registration uses only biomarkers and shifted ages. It cannot compare
the attained values of the registration loss either, because each
kernel measures discrepancy in the norm of its own RKHS and the losses
are not on a common scale. We use the repeatability of the fitted shift
instead. The shift of a subject is common to all of the subject's
visits, so two disjoint parts of the history estimate the same
quantity. Let $\bfK_{ij}^{\mathrm o}$ and $\bfK_{ij}^{\mathrm e}$ be
the included visits of odd and of even rank in chronological order.
For candidate $c$ and a training subject $i$ in fold $f$, let
\[
\widehat\eta_{ij}^{(c,h)}\in\argmin_{e\in\calE}
\sum_{k\in\bfK_{ij}^{h}}q_{ijk}\,
\norm{\phi^{(c)}(B_{ik})-\widehat\mu_j^{(c,-f)}(A_{ik}-e,\,Z_{ij})}_{\calH_\calB^{(c)}}^2
\ ,\qquad h\in\{\mathrm o,\mathrm e\},
\]
be the minimizers of the cross-fitted profile
loss~\eqref{eq:profile-loss} restricted to each half, where
$\phi^{(c)}$, $\calH_\calB^{(c)}$ and $\widehat\mu_j^{(c,-f)}$ are the
feature map, the RKHS and the fold template of candidate $c$. Both
minimizers use the same template, which is fitted without the subject's
fold from complete histories. The split-half reliability of candidate
$c$ is the Spearman rank correlation $\widehat\rho_j(c)$ of the pairs
$(\widehat\eta_{ij}^{(c,\mathrm o)},\widehat\eta_{ij}^{(c,\mathrm e)})$
over $i\in\calI_j$, and we select
\[
\widehat c_j\in\argmax_{1\le c\le C}\widehat\rho_j(c).
\]
All later steps use $k_\calB^{(\widehat c_j)}$. This is the tuning step
of Algorithm~\ref{alg:silk-prediction}. It requires the cross-fitted
templates of every candidate and uses neither residual outcomes nor
latent ages. The rank correlation is insensitive to the heavy tails
that minimizers at the ends of $\calE$ can produce.

The rule applies the stability principle used to validate unsupervised
analyses, for which no outcome is available to score a fit
\citep{LangeEtAl2004}. Suppose that, given the latent ages and the
design, the biomarker noise is independent across visits. The two
halves then have independent errors, and their minimizers are
associated only through what the halves share, namely the subject's
shift and design. A candidate that detects the dependence of the
biomarker law on age has high reliability, and a candidate whose
minimizer is driven by noise has low reliability. Reliability measures
repeatability and not accuracy. Dependence between the visits of a
subject that latent age and the design variables do not explain also
makes the halves agree, so a high reliability does not by itself show
that the fitted shift is the origin offset.

The bounds of Section~\ref{sec:finite-history} are stated for a fixed
kernel. They extend to the selected kernel by a union bound. Suppose
that the conditions of Theorem~\ref{thm:finite-clock} hold for each of
the $C$ candidates, with the constants of that candidate. Then the
events of the theorem for the $C$ candidates hold together with
conditional probability at least $1-C(\delta_T+\delta_S)$ given
$\mathcal F_i$, and on their intersection the conclusions hold for
$\widehat c_j$ with the constants of the selected candidate, whatever
rule made the selection. The MACS analysis uses six Gaussian
candidates (Section~S5.2 of the Supplementary Material), and the simulation
study uses six candidates for each kernel type
(Section~\ref{sec:sim-procedures}).

\section{Theoretical Properties}
\label{sec:theory}

\subsection{Identification and interpretation}
\label{sec:registration-identification}

The method first calibrates each subject's age and then fits a survival
model to the calibrated states. Three questions determine what the
calibrated age means. The first is whether the biomarker data contain
enough information about time to locate a subject's offset. The second is
whether the calibrated age scale coincides with true latent age, or only
with a scale fixed by the anchor. The third is whether residual survival
given the calibrated state can be recovered from censored follow-up. This
subsection answers the three questions in turn.

The first question has a simple answer. Registration can recover an offset
only if the biomarkers change with age. If the biomarker distribution were
the same at every age, shifting a subject's visits would not change how
well they fit the template, and every shift would fit equally well. The
following assumption rules this out. It concerns the latent reference
template $\mu_j$ and the registration loss averaged over biomarker noise.
\begin{assumption}[Biomarkers change with age]
\label{ass:age-signal}
The candidate set $\calE$ is compact, and for every relevant $e\in\calE$
the shifted age $A^{\ast}_{ik}+\eps_i-e$ stays within the conditional
support of the reference law. In addition, for $P_j$-almost every selected
latent design and simultaneously for every nonzero shift $d$ permitted by
the support, the biomarker distributions at the true and the shifted ages
differ at visits that receive positive weight,
\begin{equation*}
\sum_{k\in\bfK_{ij}}q_{ijk}\,
  \MMD^2_{k_\calB}\!\Bigl(
    P_j^{\calB}(\cdot\mid A^{\ast}_{ik},Z_{ij}),\,
    P_j^{\calB}(\cdot\mid A^{\ast}_{ik}+d,Z_{ij})
  \Bigr) > 0
\ \ ,\qquad P_j\ \text{-almost surely.}
\end{equation*}
\end{assumption}
The assumption requires that biomarker distributions at different ages can
be told apart, at least at some weighted visits. It does not locate the age
scale, which is the second question. For later use, define
\[
\calD_j(a,d,z) = \MMD^2_{k_\calB}\bigl(P_j^{\calB}(\cdot\mid a,z),\,
P_j^{\calB}(\cdot\mid a+d,z)\bigr),
\]
which measures how much the biomarker distribution at age $a$ differs from
the distribution at age $a+d$, for design value $z$.

The next result shows that a wrong shift is penalized, on average, by
exactly these differences.
\begin{proposition}[Expected registration loss]
\label{prop:mmd-identity}
Within the landmark risk set, let $\mathcal F_i$ be a sigma-field that
contains the offset, the selected latent visit ages, the design $Z_{ij}$,
and the included visits and their weights. Suppose that, for every
included visit,
$\E\{\phi(B_{ik})\mid\mathcal F_i\}=\mu_j(A^*_{ik},Z_{ij})$, and that the
true offset belongs to $\calE$. Then for every admissible candidate shift
$e$,
\begin{equation}
\E\{L_{ij}(e,\mu_j)-L_{ij}(\eps_i,\mu_j)\mid\mathcal F_i\}
=\sum_{k\in\bfK_{ij}}q_{ijk}
\calD_j(A^*_{ik},\eps_i-e,Z_{ij})
\label{eq:mmd-identity}.
\end{equation}
Under Assumption~\ref{ass:age-signal}, this expected loss is uniquely
minimized at $e=\eps_i$.
\end{proposition}
 Because the kernel $k_\calB$ is characteristic, each term
$\calD_j$ is zero only when the two biomarker distributions are equal.
Assumption~\ref{ass:age-signal} ensures that at least one weighted term is
positive for every wrong shift, so the true offset is the unique minimizer.
The conditional-mean condition must hold within the landmark risk set. It
does not follow from the common-shift model alone, because selection into
the risk set can change the conditional distribution of the biomarkers.
Averaging~\eqref{eq:mmd-identity} over the latent visit design gives the
population registration contrast given the offset and the observed design,
and Section~\ref{sec:temporal-information} quantifies its size. The
proposition concerns the expected loss. For one subject with a finite,
noisy history, the observed loss can be minimized at a shift that differs
from $\eps_i$.

The second question is whether the calibrated age scale coincides with
the true latent-age scale. The registration loss cannot distinguish
between a KME template and individual shifts that are translated
together, because these transformations leave the registration
discrepancies unchanged. The sample moment anchor removes a common
translation by centering the fitted shifts. Its population counterpart,
Assumption~\ref{ass:anchor}, imposes corresponding restrictions on
the true origin offsets within the landmark risk set. However, when
the KME template depends on baseline covariates, covariate-dependent
translations may preserve both the registration loss and the anchor.
The following construction illustrates this ambiguity.

Consider any template and shift-rule pair $(\mu,\rho)$ satisfying
the population anchor
$\E_{P_j}\{r(X_i)\rho(\widebar H_{ij})\}=0$.
Suppose that a nonconstant function $c(X_i)$ is admissible and
satisfies $\E_{P_j}\{r(X_i)c(X_i)\}=0$, and define
\[
\rho^c(\widebar H_{ij})
=\rho(\widebar H_{ij})+c(X_i)\quad \text{and}
\quad 
\mu^c(a,z)=\mu\{a+c(z_X),z\}
\]
where $z_X$ is the baseline-covariate component of $z$. Then
\begin{align*}
\mu^c\{A_{ik}-\rho^c(\widebar H_{ij}),Z_{ij}\}
&=\mu\{A_{ik}-\rho(\widebar H_{ij}),Z_{ij}\}\ ,\\
\E_{P_j}\{r(X_i)\rho^c(\widebar H_{ij})\}
&=\E_{P_j}\{r(X_i)\rho(\widebar H_{ij})\}
+\E_{P_j}\{r(X_i)c(X_i)\}=0.
\end{align*}
Thus, the translated pair preserves both the registration loss
and the moment anchor,\footnote{The invariance concerns the
registration loss, not necessarily the penalized objective, since
$\|\mu^c\|_{\mathcal G}^2$ may differ from
$\|\mu\|_{\mathcal G}^2$. Regularization may select one
representation without identifying the true latent-age scale.}
provided that it remains in the specified class and domain.
Since the anchor imposes only finitely many moment restrictions,
it does not generally exclude nonzero covariate-dependent
translations orthogonal to $r(X_i)$. Consequently, interpreting
the calibrated age as latent age requires additional restrictions
on the reference age scale or external information about the
time origin.

The moment anchor alone therefore does not ensure uniqueness
of the registration pair. We consider a specified class of
template and shift-rule pairs and impose uniqueness of the
anchored population minimizer as an additional assumption.
This defines a registration target from the observed law,
which need not coincide with the latent reference. Consider
\begin{equation*}
\calQ_j^{\rm pop}(\mu,\rho)
=\E\{L_{ij}(\rho(\widebar H_{ij}),\mu)\mid R_{ij}=1\}
\label{eq:population-profile-objective}
\end{equation*}
over a specified class of template and shift-rule pairs satisfying
the population anchor
$\E_{P_j}\{r(X_i)\rho(\widebar H_{ij})\}=0$.

\begin{assumption}[Unique anchored minimizer]
\label{ass:template-id}
Within this anchored class, $\calQ_j^{\rm pop}$ has a unique minimizer
$(\mu_j^\circ,\rho_j^\circ)$. The template is unique on the
candidate-input domain used for calibration, and the shift rule
is unique up to $P_j$-null sets. For every history, the profile
$e\mapsto L_{ij}(e,\mu_j^\circ)$ is continuous on $\calE$, and for
every $e\in\calE$ it is a measurable function of the history. The
profile therefore attains its minimum on $\calE$, and ties are broken
by the smallest minimizer.
\end{assumption}

Here $\rho_j^\circ$ is the population counterpart of the
jointly fitted training shifts. The held-out rule is defined
separately by registering each history to the template
$\mu_j^\circ$ without the anchor,
\[
\eta_j^\circ(\widebar H_{ij})\in
\argmin_{e\in\calE}L_{ij}(e,\mu_j^\circ).
\]
The two rules $\rho_j^\circ$ and $\eta_j^\circ$ can differ
because the anchored joint optimum need not minimize each
subject's profile.

\begin{proposition}[Identification of the calibrated state]
\label{prop:id-calibrated-state}
Under Assumption~\ref{ass:template-id}, the pair
$(\mu_j^\circ,\rho_j^\circ)$, the held-out rule
$\eta_j^\circ$, and the calibrated state
$\Psi_{ij}^\circ=
(\mathfrak t_j-\eta_j^\circ(\widebar H_{ij}),
\widebar H_{ij})$
are functionals of the observed law in the landmark risk set.
\end{proposition}

The proposition establishes a well-defined registration target
from the observed law. Uniqueness is imposed on the specified
anchored class rather than established by the moment anchor
itself, and the registration target can differ from the true
latent-age scale. Three template objects must be distinguished. The
latent reference $\mu_j$ is defined using the true latent ages,
with corresponding profile rule $\eta_j$. The population
minimizer $\mu_j^\circ$ and its held-out rule $\eta_j^\circ$
are defined through the observed-data objective. The estimate
$\widehat\mu_j$ is computed from the sample. The next result
shows that $\mu_j^\circ$ and $\mu_j$ can differ even when
the anchored population minimizer is unique.

\begin{proposition}[The observed target can differ from the latent reference]
\label{prop:profile-compatibility-obstruction}
The common-shift model, the moment anchor, the condition that
biomarkers change with age, and uniqueness of the anchored
minimizer do not together imply $\mu_j^\circ=\mu_j$.
This can happen with one visit, a compact interval of candidate
shifts, a Gaussian biomarker kernel, and a template class
consisting of the two maps $\mu_j$ and $\nu$ in a separable
vector-valued RKHS.
\end{proposition}

The construction in
Appendix~\ref{app:profile-compatibility-obstruction}
uses a shift that depends on the history and a jointly fitted
template, which together absorb biomarker noise while satisfying
the anchor. For this reason,
Corollary~\ref{thm:registration-consistency} concerns convergence
to a specified reference rule, and
Theorem~\ref{thm:finite-clock} assumes that the template
approximates a correctly located latent reference.

The third question is whether residual survival given the
calibrated state can be recovered from censored data.
Registration supplies the state, and residual-time
invariance~\eqref{eq:residual-invariance} ensures that the
observed follow-up time from the landmark is the same on
the recorded and latent scales. Identification then requires
a condition on censoring.

\begin{proposition}[Identification of residual survival and risk]
\label{prop:id-risk}
For a specified population calibrated state $\Psi_{ij}$,
suppose that
$D^*_{ij}\indep G^*_{ij}\mid\Psi_{ij},R_{ij}=1$
and that
$\Pp(G^*_{ij}\ge\tau\mid\Psi_{ij},R_{ij}=1)>0$
on the evaluation region. Then
$\calS_j(u\mid\Psi_{ij})$ and
$\Theta_j(u\mid\Psi_{ij})=1-\calS_j(u\mid\Psi_{ij})$
are identified from the observed residual data for
$0\le u\le\tau$.
\end{proposition}

This is the standard identification of conditional survival
under independent censoring \citep{Beran1981,Dabrowska1989}.
If a learner conditions only on a finite summary of
$\Psi_{ij}$, the censoring condition must hold given that
summary. Censoring can be independent of the event given
the full history but not given a summary of it.
\subsection{Temporal distributional information}
\label{sec:temporal-information}

This subsection quantifies how much information a subject's biomarker history contains about the unknown origin offset. We ask two related questions. First, do candidate shifts that are sufficiently far from the true offset necessarily produce a larger expected registration loss? Second, how well does the biomarker history distinguish the true offset from nearby shifts? These properties are quantified by the global separation \(\Lambda_i(d)\) and the local age sensitivity \(\mathcal J_i\), respectively.

We use the visit weights $q_{ijk}$ from~\eqref{eq:weights} and the latent design conditioning $\mathcal F_i$ from Proposition~\ref{prop:mmd-identity}. All visit sums below run over $k\in\bfK_{ij}$. The candidate interval $\calE$, included visits, and weights are assumed to be $\mathcal F_i$-measurable, with the biomarker-noise conditions valid under this conditioning. In particular, these conditions do not automatically hold when $\calE$ is selected using a preliminary predictor fitted to the same noisy biomarker measurements.

The analysis assumes a correctly located latent reference template $\mu_j$. This is an identifying requirement beyond the moment anchor of Section~\ref{sec:anchoring}; uniqueness of the observed-data registration target does not replace it. We retain the conditional-mean condition $\E\{\phi(B_{ik})\mid\mathcal F_i\}
=\mu_j(A^*_{ik},Z_{ij})$ from Proposition~\ref{prop:mmd-identity} and assume that the true offset $\eps_i$ belongs to $\calE$.

For a candidate shift $e$, define the expected registration profile
\[
C_i(e)=\E\{L_{ij}(e,\mu_j)\mid\mathcal F_i\}.
\]
Thus, $C_i(e)$ is the registration loss averaged over biomarker noise for the subject's fixed latent visit design. Expressing the MMD terms in~\eqref{eq:mmd-identity} as squared RKHS distances gives
\begin{equation}
C_i(e)-C_i(\eps_i)
=\sum_{k\in\bfK_{ij}}q_{ijk}
\left\|
\mu_j(A^*_{ik},Z_{ij})
-\mu_j(A^*_{ik}+\eps_i-e,Z_{ij})
\right\|_{\calH_\calB}^2.
\label{eq:expected-clock-contrast}
\end{equation}
Equation~\eqref{eq:expected-clock-contrast} shows how the biomarker history carries information about the origin offset. When $e\neq\eps_i$, the candidate shift assigns a visit observed at latent age $A^*_{ik}$ to the alternative age $A^*_{ik}+\eps_i-e$. The excess expected loss is determined by how different the corresponding conditional biomarker distributions are. Biomarker variability alone therefore provides no timing information unless the biomarker distribution changes with age.

To quantify global separation from incorrect shifts, define, for $d>0$,
\begin{equation}
\Lambda_i(d)=
\inf_{\substack{e\in\calE\\|e-\eps_i|\ge d}}
\{C_i(e)-C_i(\eps_i)\}
\label{eq:temporal-separation}
\end{equation}
with an empty infimum interpreted as $+\infty$. The quantity $\Lambda_i(d)$ is the smallest expected loss increase among all admissible shifts at least $d$ away from the true offset. Hence, $\Lambda_i(d)>0$ means that every such alternative has larger expected loss than the truth by a positive margin. This global separation is needed because strong local age sensitivity alone does not rule out competing alignments farther away. For example, periodic age-dependent biomarker distributions may produce equally good alignments at distant shifts.

When the KME template is twice differentiable in age, define the local age sensitivity
\begin{equation}
\mathcal J_i
=\sum_{k\in\bfK_{ij}}q_{ijk}
\|\partial_a\mu_j(A^*_{ik},Z_{ij})\|_{\calH_\calB}^2,
\qquad
C_i''(\eps_i)=2\mathcal J_i\ .
\label{eq:timing-information}
\end{equation}
The quantity $\mathcal J_i$ measures how rapidly the conditional biomarker distribution changes with age at the subject's visit ages. Equivalently, it determines the curvature of the expected registration profile at the true offset. A larger $\mathcal J_i$ corresponds to a more sharply curved profile and greater sensitivity to small changes in the candidate shift, whereas a smaller $\mathcal J_i$ corresponds to weaker timing information. Because $\mu_j$ is a kernel mean embedding, this sensitivity can reflect changes in the full conditional biomarker distribution, including its shape and dependence structure, rather than only changes in the biomarker mean.

Suppose that the biomarker kernel is bounded by $M_0^2$ and, uniformly over the candidate translated ages and design values, $\|\partial_a\mu_j\|_{\calH_\calB}\le M_1,\
\|\partial_a^2\mu_j\|_{\calH_\calB}\le M_2$.
Then, for every $e\in\calE$ with $|e-\eps_i|\le r$,
\begin{equation}
C_i''(e)\ge 2\mathcal J_i-6M_1M_2r\ .
\label{eq:curvature-from-information}
\end{equation}
The bound $\|\mu_j\|_{\calH_\calB}\le M_0$ is used in Section~\ref{sec:finite-history}, not in \eqref{eq:curvature-from-information}. If the right-hand side is bounded below by $\kappa>0$, the expected registration profile is strongly convex within this neighborhood of the true offset. This gives local control of shift estimation error. The global separation $\Lambda_i(r)$ is additionally needed to rule out competing minima outside the neighborhood.

Thus, $\mathcal J_i$ and $\Lambda_i(\cdot)$ capture complementary aspects of the temporal information in a subject's biomarker history. The local age sensitivity $\mathcal J_i$ describes how sharply the expected registration loss changes near the true offset, while the global separation $\Lambda_i(d)$ describes how strongly the true offset is distinguished from more distant alternatives. Section~\ref{sec:finite-history} uses both quantities, together with template error, biomarker noise, and optimization error, to derive bounds on the subject-specific shift error.

\subsection{Consistency of the calibrated registration rule}
\label{sec:consistency}

Two sources of information affect the accuracy of a subject's calibrated
age. The training size $n_j=|\calI_j|$ determines how accurately the
reference template can be estimated, while the number and
informativeness of the subject's visits determine how precisely the subject's origin offset can be recovered. Increasing the training size may
reduce template estimation error, but it cannot eliminate uncertainty
about the origin from a fixed, noisy biomarker history. This subsection
examines the first source of error, and
Section~\ref{sec:finite-history} addresses the second.

All statements concern a fixed landmark $\mathfrak t_j$ and its
risk-set law $P_j=\p(\cdot\mid R_{ij}=1)$. Conditions on conditional
biomarker laws are imposed within this risk set and do not follow
from properties of the offsets before selection.

Section~\ref{sec:temporal-information} considered registration
against the correctly located latent KME template $\mu_j$.
For the actual estimation procedure, however, the relevant
population target is the observed-data minimizer $\mu_j^\circ$
defined in Assumption~\ref{ass:template-id}. As shown by
Proposition~\ref{prop:profile-compatibility-obstruction},
this template need not coincide with $\mu_j$.
We therefore distinguish the held-out population rule
$\eta_j^\circ$ from the latent-reference rule $\eta_j$.
The corresponding calibrated landmark age is
\[
\widetilde A_{ij}^\circ
=\mathfrak t_j-\eta_j^\circ(\widebar H_{ij}).
\]
For a fixed landmark the held-out result is a direct application of the
argmax continuous mapping theorem \citep[Theorem~3.2.2]{vanderVaartWellner1996}.
The limiting profile is random because it depends on the held-out history.

\begin{corollary}[Conditional consistency of held-out registration]
\label{thm:registration-consistency}
Under Assumption~\ref{ass:template-id}, suppose that $\calE$ is compact,
$\|\phi(B)\|_{\calH_\calB}\le M_0$ and
$\sup_x\|\mu_j^\circ(x)\|_{\calH_\calB}\le M_0$. Let $\widehat\mu$
be fitted without subject $i$. Assume that the fitted profile is bounded almost surely. On a domain $\calX_j$ containing the
candidate inputs for calibration, suppose that
\[
\alpha_{n_j}=\sup_{x\in\calX_j}
\|\widehat\mu(x)-\mu_j^\circ(x)\|_{\calH_\calB}=o_\Pp(1)
\quad\text{as } n_j\to\infty .
\]
Write $L_n(e)=L_{ij}(e,\widehat\mu)$ and
$L_0(e)=L_{ij}(e,\mu_j^\circ)$. Suppose that $L_0$ has a unique minimizer
$\eta^\circ=\eta_j^\circ(\widebar H_{ij})$ for $P_j$-almost every
history, and that the computed shift
$\widehat\eta=\widehat\eta_j(\widebar H_{ij};\widehat\mu)$ satisfies
$L_n(\widehat\eta)-\inf_{e\in\calE}L_n(e)=o_\Pp(1)$. Then
\begin{equation}
 \widehat\eta-\eta^\circ=o_\Pp(1),\qquad
 (\mathfrak t_j-\widehat\eta)-\widetilde A_{ij}^\circ=o_\Pp(1).
 \label{eq:crossfitted-age-consistency-theory}
\end{equation}
This applies to a subject in each held-out fold and to an independent
new subject whenever the corresponding conditions hold.
\end{corollary}

To apply the cited theorem, the squared-norm identity and the visit
weights give $\|L_n-L_0\|_\infty\le(4M_0+\alpha_{n_j})\alpha_{n_j}$.
On the compact set $\calE^2$, the criterion $-L_n(e)-L_0(v)$ therefore
converges uniformly in probability to $-L_0(e)-L_0(v)$. The latter is
continuous with unique maximizer $(\eta^\circ,\eta^\circ)$ almost surely.
The approximate maximizing pair $(\widehat\eta,\eta^\circ)$ converges in
distribution to this diagonal pair, so its coordinate difference
converges in probability to zero.

Uniform convergence of the template is an assumption here. Establishing
it for the joint nonconvex fit in~\eqref{eq:training-estimator} is a
separate problem. Even if it holds, the limit $\eta_j^\circ$ can differ
from $\eps_i$ because the two templates may differ and a finite history
may leave uncertainty about the origin.
\subsection{The information gap left by an unknown origin}
\label{sec:information-gap}

The history $\widebar H_{ij}$ contains
$|\bfK_{ij}|$ pre-landmark biomarker measurements,
their recorded lags, and the observed baseline and design
variables. Histories are compared within a fixed eligible
population. Knowing the origin offset $\eps_i$ in addition
to this history is equivalent to knowing the latent landmark
age $\mathfrak t_{ij}^*=\mathfrak t_j-\eps_i$.
This subsection quantifies the predictive information lost
when the origin is not observed, and asks when a sufficiently
informative biomarker history can eliminate that loss.

Let the calibrated state based on the observed-data population rule be $\Psi_{ij}^\circ=(\widetilde A_{ij}^\circ,\widebar H_{ij}),$
and define its conditional residual-risk target by $\Theta_j^\circ(u\mid\widetilde A_{ij}^\circ,
\widebar H_{ij})
=
\Pp(D_{ij}^*\le u\mid
\widetilde A_{ij}^\circ,\widebar H_{ij},R_{ij}=1)$. Since $\widetilde A_{ij}^\circ$ is a measurable function
of $\widebar H_{ij}$, conditioning on the calibrated state
is equivalent to conditioning on the full observed history.
The tower property gives
\begin{equation}
\Theta_j^\circ(u\mid\widetilde A_{ij}^\circ,
\widebar H_{ij})
=
\E_{P_j}\left\{
\Theta_j^*(u\mid\mathfrak t_{ij}^*,
\widebar H_{ij})
\mid\widebar H_{ij}\ .
\right\}
\label{eq:information-targets}
\end{equation}
Thus, the risk available from the observed history averages
over the latent ages that remain compatible with that
history. The same identity holds for any other
history-measurable calibrated age, including the
latent-reference calibration defined using $\eta_j$.
The information comparison therefore does not depend on
which registration rule is used to represent the age
coordinate.

The amount of oracle risk information that is lost by not
observing the origin is
\[
\mathcal V_j(u)
=
\E_{P_j}\left\{
\operatorname{Var}_j\left[
\Theta_j^*(u\mid\mathfrak t_{ij}^*,
\widebar H_{ij})
\mid\widebar H_{ij}
\right]
\right\}.
\]
For a fixed observed history, this variation in oracle risk
cannot be removed by changing the prediction algorithm:
it arises because different latent ages remain compatible
with the same observed information. More precisely, let
$\widehat\Theta_j(u\mid\widehat\Psi_{ij})$
be a predictor based on the observed history and an
independent training sample. Under the risk-set sampling
law, the usual $L^2$ projection identity gives
\begin{equation}
\begin{aligned}
&\E_{P_j}\left[
\left\{
\widehat\Theta_j(u\mid\widehat\Psi_{ij})
-\Theta_j^*(u\mid\mathfrak t_{ij}^*,
\widebar H_{ij})
\right\}^2
\right]\\
&\quad=
\E_{P_j}\left[
\left\{
\widehat\Theta_j(u\mid\widehat\Psi_{ij})
-\Theta_j^\circ(u\mid\widetilde A_{ij}^\circ,
\widebar H_{ij})
\right\}^2
\right]
+\mathcal V_j(u).
\end{aligned}
\label{eq:prediction-information-decomposition}
\end{equation}
The first term is learning error relative to the best risk
target determined by the observed history. The second,
$\mathcal V_j(u)$, is the information gap caused by not
observing the origin. In the absence of censoring, it is
the increase in the optimal Brier score at horizon $u$
when prediction is restricted to the observed history rather
than the history together with the true origin.

The key question is therefore not the projection
decomposition itself, but what determines
$\mathcal V_j(u)$. To connect this gap to uncertainty about
the unknown origin, assume $\E_{P_j}(\eps_i^2)<\infty$ and
suppose that
\[
a\mapsto
\Theta_j^*(u\mid a,\widebar H_{ij})
\]
has a version that is $L_u$-Lipschitz, uniformly over the
relevant histories and intervening ages. Then
\begin{equation}
\mathcal V_j(u)
\le
L_u^2
\E_{P_j}\{
\operatorname{Var}_j(\eps_i\mid\widebar H_{ij})
\}
\le
L_u^2\operatorname{Var}_j(\eps_i).
\label{eq:risk-clock-bound}
\end{equation}
A detailed proof is given in
Appendix~\ref{app:information-gap}. Equation~\eqref{eq:risk-clock-bound} shows that residual
uncertainty about the origin places an upper bound on the
prediction gap. In particular, if increasingly informative
biomarker histories determine the origin so that $\E_{P_j}\{ \operatorname{Var}_j(\eps_i\mid\widebar H_{ij})\}\to0$ while $L_u$ stays bounded, then $\mathcal V_j(u)\to0$. Section~\ref{sec:temporal-information}
describes how age-dependent changes in the biomarker
distribution can provide information for distinguishing
alternative shifts. Here, the quantity
$\operatorname{Var}_j(\eps_i\mid\widebar H_{ij})$
measures how much uncertainty about the origin remains after
that information has been observed.

Determining the origin exactly is not always necessary for
the prediction gap to vanish. If the residual risk changes
little over the latent ages still compatible with the
history, then $\mathcal V_j(u)$ can be small even when
$\operatorname{Var}_j(\eps_i\mid\widebar H_{ij})$ is not.
Conversely, suppose that the latent age-risk curve is
monotone and has derivative magnitude bounded below by
$c_u>0$ over every intervening conditional age interval.
Then
\[
\mathcal V_j(u)
\ge
c_u^2
\E_{P_j}\{
\operatorname{Var}_j(\eps_i\mid\widebar H_{ij})
\}.
\]
Under this additional condition, the prediction gap
vanishes if and only if the conditional uncertainty about
the origin vanishes.

This information statement is distinct from identification
of the absolute age scale. For any history-measurable
translation $c(\widebar H_{ij})$, replacing $\eps_i$ by
$\eps_i+c(\widebar H_{ij})$ leaves both the information in
$(\widebar H_{ij},\eps_i)$ and
$\operatorname{Var}_j(\eps_i\mid\widebar H_{ij})$
unchanged. Thus, a biomarker history may contain enough
information to remove the predictive effect of an unknown
origin even when the absolute latent-age coordinate is not
uniquely identified.

The same distinction appears when the goal is recovery of
the offset itself rather than prediction. For any fitted
shift based on the observed history and an independent
training sample,
\begin{equation}
\begin{aligned}
&\E_{P_j}\left[
\{\widehat\eta_j(\widebar H_{ij})-\eps_i\}^2
\right]\\
&\quad=
\E_{P_j}\left[
\left\{
\widehat\eta_j(\widebar H_{ij})
-\E_{P_j}(\eps_i\mid\widebar H_{ij})
\right\}^2
\right]
+
\E_{P_j}\{
\operatorname{Var}_j(\eps_i\mid\widebar H_{ij})
\}.
\end{aligned}
\label{eq:clock-projection}
\end{equation}
Here and below, expectations involving the fitted shift
include its independent training-sample randomness. The
second term is the minimum mean squared error that remains
for any estimator based only on the observed history.

The observed-data population registration rule
$\eta_j^\circ(\widebar H_{ij})$ is a profile minimizer,
not generally the conditional-mean estimator
$\E_{P_j}(\eps_i\mid\widebar H_{ij})$. Therefore,
consistency of $\widehat\eta_j$ for
$\eta_j^\circ$ does not by itself imply recovery of the
true offset. If $\widehat\eta_j(\widebar H_{ij})
\longrightarrow
\eta_j^\circ(\widebar H_{ij})$ in $L^2$ under the joint training and risk-set sampling law,
its limiting mean squared error is
\begin{equation}
\begin{aligned}
&\E_{P_j}\left[
\left\{
\eta_j^\circ(\widebar H_{ij})
-\E_{P_j}(\eps_i\mid\widebar H_{ij})
\right\}^2
\right]\\
&\quad+
\E_{P_j}\{
\operatorname{Var}_j(\eps_i\mid\widebar H_{ij})
\}.
\end{aligned}
\label{eq:clock-floor}
\end{equation}
The first term reflects the difference between the
population registration target and the optimal
squared-error estimator of the offset. The second reflects
information about the origin that is absent from the
observed history.

The predictive effect of this remaining offset error depends on more than its mean squared magnitude. For the observed-data
population registration rule, define $\delta_{ij}^\circ
=\eps_i-\eta_j^\circ(\widebar H_{ij})$.
Then $\mathfrak t_{ij}^*
=\widetilde A_{ij}^\circ-\delta_{ij}^\circ$,
where $\widetilde A_{ij}^\circ
=\mathfrak t_j-\eta_j^\circ(\widebar H_{ij})$
is the calibrated landmark age of
Section~\ref{sec:consistency}.

Assume $\E_{P_j}|\delta_{ij}^\circ|^3<\infty$.
Suppose that
$a\mapsto\Theta_j^*(u\mid a,\widebar H_{ij})$
has three bounded age derivatives on the
interval between the calibrated and latent ages,
with
$|\partial_a^3\Theta_j^*|\le M_{3,u}$.
Using~\eqref{eq:information-targets}, a conditional
Taylor expansion gives
\begin{align}
&
\Theta_j^\circ(u\mid\widetilde A_{ij}^\circ,
\widebar H_{ij})
-\Theta_j^*(u\mid\widetilde A_{ij}^\circ,
\widebar H_{ij})\nonumber\\
&\quad=
-\partial_a\Theta_j^*\,
\E_{P_j}(\delta_{ij}^\circ\mid\widebar H_{ij})
+\tfrac12\partial_a^2\Theta_j^*\,
\E_{P_j}\{(\delta_{ij}^\circ)^2\mid\widebar H_{ij}\}
+\mathcal E_{3,ij}
\label{eq:residual-moment-expansion}\\
|\mathcal E_{3,ij}|
&\le
\tfrac16M_{3,u}
\E_{P_j}(|\delta_{ij}^\circ|^3
\mid\widebar H_{ij})
\nonumber
\end{align}
The derivatives are evaluated at the calibrated age
$\widetilde A_{ij}^\circ$.

The conditional first moment vanishes if the shift
rule is the posterior mean
$\E_{P_j}(\eps_i\mid\widebar H_{ij})$.
It need not vanish for the MMD registration rule
$\eta_j^\circ$. In particular, centering the shifts
through a population moment anchor leaves a possibly
nonzero conditional offset error at each history.

Finally, let $\widebar H_{ij}^{(k)}$ denote the increasingly rich nested histories within the same eligible population,
and let $\widebar H_{ij}^{(\infty)}$ be the information
generated by their union. Conditional-expectation
martingale convergence gives
\[
\E_{P_j}\{
\operatorname{Var}_j(\eps_i\mid
\widebar H_{ij}^{(k)})
\}
\downarrow
\E_{P_j}\{
\operatorname{Var}_j(\eps_i\mid
\widebar H_{ij}^{(\infty)})
\}
\]
The limit is zero precisely when the limiting history
determines the offset, up to null sets. Thus, additional
biomarker information can remove the origin-related
prediction gap when it resolves the latent time origin;
errors due to learning the survival risk remain separate
through the first term of
\eqref{eq:prediction-information-decomposition}.
\subsection{Finite-history registration and prediction bounds}
\label{sec:finite-history}

We next quantify the error in recovering a true offset from a finite biomarker history. Corollary~\ref{thm:registration-consistency} concerns the observed-data target $\mu_j^\circ$. The following bounds require the fitted template and its age derivative to approximate the correctly located latent reference $\mu_j$ and its derivative. We separate the contributions of template error, dependent biomarker measurements and optimization error, and examine how they affect prediction.

We work conditionally on the latent design $\mathcal F_i$ of Proposition~\ref{prop:mmd-identity}. The candidate interval, included visits, and weights are assumed to be $\mathcal F_i$-measurable, and the true offset $\eps_i$ belongs to $\calE$.

Let $\widehat\mu$ be fitted without subject $i$. Suppose that, conditionally on $\mathcal F_i$, with probability at least $1-\delta_T$, the following bounds hold uniformly over all candidate inputs $(A_{ik}-e,Z_{ij})$ with $e\in\calE$:
\begin{equation}
\begin{aligned}
\sup_{k,e}
\|\widehat\mu(A_{ik}-e,Z_{ij})
-\mu_j(A_{ik}-e,Z_{ij})\|_{\calH_\calB}
&\le a_{0,j}\ ,\\
\sup_{k,e}
\|\partial_a\widehat\mu(A_{ik}-e,Z_{ij})
-\partial_a\mu_j(A_{ik}-e,Z_{ij})\|_{\calH_\calB}
&\le a_{1,j}\ .
\end{aligned}
\label{eq:finite-template-event}
\end{equation}
The bounds may depend on the training-history design and the subject's visit design, provided that the stated conditional probability guarantees hold. All candidate translated ages must lie in the reference domain. Numerical kernel approximation error must also be included in the template or profile-error guarantees before applying the result.

To account for finite and potentially dependent measurements within a subject, write
$\xi_{ik}
=\phi(B_{ik})-\mu_j(A_{ik}^*,Z_{ij})$ 
and retain the conditional-mean condition
$\E(\xi_{ik}\mid\mathcal F_i)=0$.
Suppose that, for every collection of
$\mathcal F_i$-measurable vectors $v_k\in\calH_\calB$
with $\|v_k\|_{\calH_\calB}\le1$ and every
$\lambda\in\mathbb R$,
\begin{equation}
\E\left[
\exp\left\{
\lambda\sum_{k\in\bfK_{ij}}q_{ijk}
\langle\xi_{ik},v_k\rangle_{\calH_\calB}
\right\}
\middle|\mathcal F_i
\right]
\le
\exp\left\{
\frac{\lambda^2\sigma_B^2}
{2K_{ij}^{\rm eff}}
\right\}\ ,
\label{eq:effective-history}
\end{equation}
where $\sigma_B>0$ and $K_{ij}^{\rm eff}>0$
are valid conditional concentration parameters. The quantity $K_{ij}^{\rm eff}$ summarizes the effective amount of within-subject information available under this concentration condition.

\begin{theorem}[Finite-history clock resolution]
\label{thm:finite-clock}
Assume the conditional-mean condition of
Proposition~\ref{prop:mmd-identity}, the template
bounds~\eqref{eq:finite-template-event}, and the concentration
condition~\eqref{eq:effective-history}, together with the
bounds $M_0,M_1,M_2$ and the global separation
$\Lambda_i(\cdot)$ of Section~\ref{sec:temporal-information}.
Assume that the reference KME is twice, and the fitted KME
once, continuously differentiable in age on the candidate
domain.

Let $\calE$ be a compact interval of length $\ell_\calE>0$.
Choose an $\mathcal F_i$-measurable $h$-net
$\mathcal N_h$ of $\calE$, with covering radius
at most $h>0$ and cardinality
$K_h\le\lceil \ell_\calE/h\rceil+1$.
For $0<\delta_S<1$, define
\begin{align}
\mathsf A_j
&=4M_0a_{1,j}
+2a_{0,j}(M_1+a_{1,j})\ ,\nonumber\\
\mathsf B_{ij}
&=2\sigma_BM_1
\sqrt{\frac{2\log(2K_h/\delta_S)}
{K_{ij}^{\rm eff}}}
+4M_0M_2h\ ,\nonumber\\
\mathsf E_{ij}
&=\mathsf A_j+\mathsf B_{ij}\ .
\label{eq:clock-error-budget}
\end{align}

Write
$\widehat L_{ij}(e)=L_{ij}(e,\widehat\mu)$,
and let
$\widehat\eta=\widehat\eta_j(\widebar H_{ij})$
be the computed held-out shift. Suppose
\[
\widehat L_{ij}(\widehat\eta)
\le
\inf_{e\in\calE}\widehat L_{ij}(e)
+\nu_{\rm opt}\ \qquad\ 
\text{, for}\  \nu_{\rm opt}\ge0\ .
\]
There is an event of conditional probability at least
$1-\delta_T-\delta_S$, given $\mathcal F_i$, on which
the following conclusions hold.

If, for some $r>0$, \(\Lambda_i(r)>\ell_\calE\mathsf E_{ij}+\nu_{\rm opt}\), then \(|\widehat\eta-\eps_i|<r\).

Suppose that the preceding condition holds for this $r$
and that $C_i''(e)\ge\kappa>0$ for $e\in\calE$ with
$|e-\eps_i|\le r$. Then the following hold.

\begin{enumerate}[(i)]
\item If the computed solution satisfies
$|\widehat L_{ij}'(\widehat\eta)|
\le\tau_{\rm opt}$\ for $\tau_{\rm opt}\ge0$,
then
\[
|\widehat\eta-\eps_i|
\le
\frac{\mathsf E_{ij}+\tau_{\rm opt}}{\kappa}\ .
\]
\item Without a gradient-residual guarantee,
the objective error alone gives
\[
|\widehat\eta-\eps_i|
\le
\frac{\mathsf E_{ij}
+\sqrt{\mathsf E_{ij}^2+
2\kappa\nu_{\rm opt}}}{\kappa}\ .
\]
\end{enumerate}
\end{theorem}

The theorem separates two requirements for recovering the true offset. The global separation condition first rules out competing solutions farther than $r$ from $\eps_i$. Once the solution is localized to this neighborhood, the curvature lower bound $\kappa$ converts the remaining score or objective error into a bound on $|\widehat\eta-\eps_i|$. The score-error budget $\mathsf E_{ij}$ consists of template error $\mathsf A_j$ and biomarker-noise error $\mathsf B_{ij}$, while $\tau_{\rm opt}$ or $\nu_{\rm opt}$ accounts for numerical optimization error. The theorem is conditional on the subject's latent design and a correctly located reference template.

The proof is given in Appendix~\ref{app:finite-clock}. No independence between biomarker coordinates is required in the bounded-kernel independent-visit case. Dependent visits are covered when \eqref{eq:effective-history} holds.

The concentration condition has a simple interpretation under common within-subject dependence structures. For conditionally independent visits and a biomarker kernel bounded by $M_0^2$, Hoeffding's lemma gives
$\sigma_B=M_0$ and $K_{ij}^{\rm eff}
=\left(\sum_{k\in\bfK_{ij}}q_{ijk}^2\right)^{-1}$. Equal weights give
$K_{ij}^{\rm eff}=|\bfK_{ij}|$.
Weights concentrated on a few visits can keep the effective history size bounded even as the total number of visits increases.

For dependent histories,
\eqref{eq:effective-history} must be justified by a valid joint concentration bound for the visit noise. If a valid projection-noise proxy $\Gamma$ gives a conditional variance proxy $\sigma_B^2q^\top\Gamma q$, where $q=(q_{ijk})_{k\in\bfK_{ij}}$, and the corresponding sub-Gaussian bound holds, one can take $K_{ij}^{\rm eff}=(q^\top\Gamma q)^{-1}$. For an equicorrelation proxy with correlation
$\rho\in(0,1)$ and equal weights, this becomes
 $K_{ij}^{\rm eff}
=\frac{|\bfK_{ij}|}
{1+(|\bfK_{ij}|-1)\rho}$ which remains bounded as the number of visits grows. Thus, adding visits does not necessarily add proportional information when the measurements are strongly dependent.

For prediction, fix a version of the latent conditional
risk on the age-history pairs being compared. Require
these pairs to lie in its conditional support, or
assume an extension to the candidate region with the
same approximation and Lipschitz bounds. Outside
this support, the extension is not identified by
the observed history alone.

Suppose that, with probability at least $1-\delta_g$,
the fitted survival map satisfies
\[
\sup_{a\in\calA_{ij}}
\left|
\widehat\Theta_j(u\mid a,\widebar H_{ij})
-\Theta_j^*(u\mid a,\widebar H_{ij})
\right|
\le b_j\ ,
\]
where $\calA_{ij}$ contains the candidate calibrated
ages and the true latent landmark age.
This is a condition on the survival learner, and a
misspecified working Cox model need not satisfy
$b_j\to0$.

Let \( \widehat p
=\widehat\Theta_j
(u\mid\mathfrak t_j-\widehat\eta,
\widebar H_{ij}) \). If the latent conditional risk is $L_u$-Lipschitz
in age, then, on the survival-approximation event,
\begin{equation}
\left|
\widehat p-
\Theta_j^*(u\mid\mathfrak t_{ij}^*,
\widebar H_{ij})
\right|
\le
b_j+L_u|\widehat\eta-\eps_i|\ ,
\label{eq:prediction-clock-tolerance}
\end{equation}
Thus, the prediction error is bounded by the survival-model approximation error $b_j$ plus the error induced by estimating the time origin, $L_u|\widehat\eta-\eps_i|$. The latter becomes small when the offset is accurately recovered or when residual risk is relatively insensitive to latent age.

The score and survival-approximation events hold
simultaneously with probability at least
$1-\delta_T-\delta_S-\delta_g$.
On their intersection, the corresponding clock-error bound
applies whenever its localization and curvature
conditions hold.

If these conditions are ensured by the sampling
regime and both predicted and target risks belong
to $[0,1]$, a mean squared prediction-error bound
follows by squaring the bound on the successful
event and adding its failure probability.

A sufficient effective-visit requirement follows
from the gradient-residual bound. Fix an absolute
prediction tolerance $\varsigma>b_j$ and suppose
$L_u>0$. Let \(d=\frac{\varsigma-b_j}{L_u}\),
let $r$ and $\kappa$ be the radius and the curvature
bound of Theorem~\ref{thm:finite-clock}, and define
\begin{align}
z_*=\min\bigg\{&
\kappa d-\mathsf A_j-\tau_{\rm opt}
-4M_0M_2h\ ,\nonumber\\
&
\frac{\Lambda_i(r)-\nu_{\rm opt}}{\ell_\calE}
-\mathsf A_j-4M_0M_2h
\bigg\}\ .
\label{eq:visit-slack}
\end{align}
If $z_*>0$, both the localization and
gradient-error requirements are satisfied when
\begin{equation}
K_{ij}^{\rm eff}>
\frac{
8\sigma_B^2M_1^2\log(2K_h/\delta_S)
}{z_*^2}\ .
\label{eq:required-visits}
\end{equation}
When $L_u=0$, risk is locally insensitive to age,
and no visit requirement is needed for controlling
the clock contribution to prediction error.

Equation~\eqref{eq:required-visits} gives a sufficient effective-history requirement for the specified prediction tolerance; it is not a universal visit count. A small global separation $\Lambda_i(r)$, strong dependence between visits, template error, or numerical optimization error can make $z_*\le0$.

\begin{remark}[Homogeneous age sensitivity]
\label{rem:homogeneous-sensitivity}
Suppose that the upper derivative bound $M_1^2$
is of the same order as the average age sensitivity
$\mathcal J_i$, and the local curvature lower
bound $\kappa$ is of order $\mathcal J_i$.
Ignoring template and numerical errors, the
stochastic contribution to the clock-error bound
is then of order $\sigma_B
\sqrt{
\frac{\log(2K_h/\delta_S)}
{K_{ij}^{\rm eff}\mathcal J_i}
}$. Consequently, a prediction tolerance $\varsigma>b_j$
is ensured when the effective total timing information
$K_{ij}^{\rm eff}\mathcal J_i/\sigma_B^2$
is at least of order $$\frac{
L_u^2\log(2K_h/\delta_S)
}{(\varsigma-b_j)^2}$$ provided the global separation condition holds
and the mesh is fine enough that $4M_0M_2h$ uses at most a fixed
fraction less than one of the available score tolerance.
The general sufficient requirement is
\eqref{eq:required-visits}.
\end{remark}

\begin{corollary}[Individual clock consistency]
\label{cor:clock-consistency}
Consider a sequence of training samples and subject
histories for which the conditions of
Theorem~\ref{thm:finite-clock} hold.

Suppose that $M_0,M_1,M_2,\sigma_B$ and the candidate
interval diameter remain uniformly bounded, and that,
with probability tending to one, the global
separation $\Lambda_i(r)$ and the local curvature lower
bound $\kappa$, for one fixed radius $r$, are bounded away
from zero. The event of Theorem~\ref{thm:finite-clock}
has probability at least $1-\delta_T-\delta_S$, which
tends to one. Assume that
\[
a_{0,j},a_{1,j}\to0,\qquad
\frac{\log(2K_h/\delta_S)}
{K_{ij}^{\rm eff}}\to0,\qquad
h\to0\ ,
\]
and \(\delta_T,\delta_S,\nu_{\rm opt}\to0 \)
along the sequence. Then \(
\widehat\eta-\eps_i\to0\) \ in probability.\\
If, in addition, the survival-approximation
conditions preceding
\eqref{eq:prediction-clock-tolerance} hold with
$b_j,\delta_g\to0$ and uniformly bounded $L_u$, then
\[
\left|
\widehat p-
\Theta_j^*(u\mid\mathfrak t_{ij}^*,
\widebar H_{ij})
\right|
\to0
\qquad\text{in probability}.
\]
\end{corollary}

The corollary requires the global separation and
curvature bounds to remain positive uniformly
along the sequence. Positivity at each sample
size is insufficient if these quantities approach
zero. The original offset distribution need not
concentrate at zero. The result describes the
recovery of the true origin from increasingly
informative histories under the additional
requirement that the fitted template approaches
the correctly located latent reference. Together, the theorem and corollary show how template accuracy, effective history size, temporal information, and optimization accuracy determine recovery of the individual time origin and how the resulting registration error propagates to prediction.
\vspace{-6pt}
\subsection{A Gaussian information example}
\label{sec:clock-moments}
\vspace{-6pt}
The following Gaussian example makes the information bound of Section~\ref{sec:information-gap} explicit, showing how biomarker sensitivity, measurement noise, number of visits, and within-subject dependence determine the uncertainty remaining about the origin. Fix the observed visit schedule and baseline design,
including the number $|\bfK_{ij}|$ of visits.
All probabilities and expectations in the following
calculation are conditional on this fixed design
within the landmark risk set. Suppose that, after subtraction of known design
terms, the clock information in the biomarkers
has the representation
\[
B_{ik}=\vartheta\eps_i+\zeta_{ik},
\qquad
\zeta_{ik}\overset{\mathrm{iid}}{\sim}
N(0,\sigma^2),
\qquad
\eps_i\sim N(m_R,v_R)\ ,
\]
where the noise is independent of $\eps_i$.
The coefficient $\vartheta$ measures sensitivity
of the biomarker to the origin offset.
The prior parameters $m_R$ and $v_R$ are assumed
known for this illustration. The conditional posterior variance is
\vspace{-7pt}
\begin{equation}
\E_{P_j}\{
\operatorname{Var}_j(\eps_i\mid\widebar H_{ij})
\}
=
\left(
v_R^{-1}
+\frac{|\bfK_{ij}|\vartheta^2}{\sigma^2}
\right)^{-1}\ .
\label{eq:gaussian-clock-information}
\end{equation}
Consequently, when $\vartheta\ne0$ and the Lipschitz
condition of~\eqref{eq:risk-clock-bound} holds, a sufficient
condition for $\mathcal V_j(u)\le\varsigma^2$ is
\[
|\bfK_{ij}|
\ge
\frac{\sigma^2}{\vartheta^2}
\left(
\frac{L_u^2}{\varsigma^2}
-v_R^{-1}
\right)_+\ \ .
\]
This requirement concerns only the information
gap. Error in learning the conditional risk enters
separately through the first term of
\eqref{eq:prediction-information-decomposition}.
If the Gaussian errors are equicorrelated with
correlation $\rho\in(0,1)$, the same variance
formula holds after replacing
$|\bfK_{ij}|$ by $\frac{|\bfK_{ij}|}{1+(|\bfK_{ij}|-1)\rho}
$. A positive correlation leaves nonzero limiting
uncertainty about the offset as the number
of visits increases.

The first two moments of the offset distribution
do not determine the offset uncertainty
$\E_{P_j}\{\operatorname{Var}_j(\eps_i\mid\widebar H_{ij})\}$,
which multiplies $L_u^2$ in the upper
bound~\eqref{eq:risk-clock-bound}.
The example in Appendix~\ref{app:information-gap}
compares Gaussian and two-point offset
distributions with equal means and variances
but different Bayes mean squared errors for the offset.

\section{Simulation Study}
\label{sec:simulation}

We compare thirteen procedures in fourteen scenarios. The scenarios
differ in where the timing signal sits in the biomarker distribution, in
the kind and size of the origin error, and in the visit process. Each
replication uses the same subjects for all procedures, with independent
training and test samples of sizes $n=400$ and $n_{\mathrm{test}}=1{,}000$
and $k=8$ visits per subject. Section~S4 of the Supplementary Material
gives the full specification and results for other numbers of visits
and training sizes.

\subsection{Design}
\label{sec:sim-design}

The latent landmark age is $A_i^*\sim\mathrm{Uniform}(24,32)$ and the
recorded landmark age is $A_i=A_i^*+\eps_i$. The offset $\eps_i$ differs
between subjects and is the same at every visit of a subject. Event
times follow a proportional hazards model in attained latent age with
four baseline covariates and one nonlinear term, and censoring is
independent. Four biomarkers are measured at $k$ visits over the six
years before the landmark. Their distribution depends on the latent
visit age and, through their means, on the baseline covariates. They
are conditionally independent of the event time given latent age and
covariates.

Table~\ref{tab:sim-scenarios} defines the scenarios, and
Section~S4.1 gives their specification. The scenarios form three
groups. The first group varies the feature of the biomarker
distribution that changes with latent age. Its mean-and-shape scenario,
in which a weak mean trend is combined with changes in scale,
correlation and skewness, is the reference scenario. The second group
keeps the biomarker distribution of the reference scenario and changes
the distribution of the origin error. The third group keeps it and
changes the visit process or the tails of the markers.

\begin{table}[!tb]
\centering
\footnotesize
\caption{Simulation scenarios. Unless stated otherwise, the origin
error is Gaussian with mean zero and standard deviation three years,
the visits are equally spaced and the marker innovations are Gaussian.
The scenarios of the second and third groups use the biomarker
distribution of the mean-and-shape scenario and change the feature
stated.}
\label{tab:sim-scenarios}
\begin{tabular}{@{}lp{0.70\linewidth}@{}}
\toprule
Scenario & Definition \\
\midrule
\multicolumn{2}{@{}l@{}}{\textit{Feature of the biomarker distribution that carries the timing signal}} \\
\addlinespace[2pt]
Monotone mean & The mean of each marker is a monotone function of latent age. \\
Peaked mean & The mean of each marker peaks or dips at age 28. \\
Scale and correlation & The marker means do not depend on age. The scale of two markers and the correlation between the other two change with age. \\
Skewness & The marker means and variances do not depend on age. The skewness of every marker changes with age. \\
Mean and shape & Every marker has a weak monotone mean trend. In addition one marker changes in scale, one in skewness and two in their correlation. This is the reference scenario. \\
No signal & The marker distribution does not depend on age. \\
\addlinespace[5pt]
\multicolumn{2}{@{}l@{}}{\textit{Origin error}} \\
\addlinespace[2pt]
No error & The recorded age equals the latent age. \\
Moderate error & The origin error has standard deviation two years. \\
Asymmetric error & The origin error is right-skewed. \\
Heavy-tailed error & The origin error follows a $t$ distribution with three degrees of freedom. \\
Biased shift & The origin error has mean four years. \\
\addlinespace[5pt]
\multicolumn{2}{@{}l@{}}{\textit{Visit process and marker tails}} \\
\addlinespace[2pt]
Sparse & Each subject has half the number of visits. \\
Irregular and missing & The visit times are irregular and 40\% of the visits before the landmark are missing. \\
Heavy-tailed markers & The marker innovations follow a $t$ distribution with $2.5$ degrees of freedom. \\
\bottomrule
\end{tabular}
\end{table}

\subsection{Procedures}
\label{sec:sim-procedures}

DReg uses the estimator of Section~\ref{sec:methodology} with one
template pooled over visits, the anchor $r(X)=(1,X_1)$, five-fold
cross-fitting and a search over the full shift grid. DReg.Gaussian,
DReg.Laplace and DReg.Mat\'ern differ only in the kernel type. For
each type the candidate set of Section~\ref{sec:kernel-choice} has six
kernels. Three are the kernel on the vector of the four residualized
markers, with bandwidth one, one half or one quarter of the median
pairwise distance. The other three are the averaged kernel over all
single markers, all pairs and the full vector, with the same three
bandwidth multiples. The kernel is selected by the split-half
reliability of Section~\ref{sec:kernel-choice}. The calibrated and the recorded landmark age then enter a Cox
model on time since the landmark with the five baseline terms, so the
fit determines how far the prediction moves from the recorded age.

Recorded Cox and Oracle Cox are the same Cox model with the recorded or
the latent landmark age as the only age covariate. Full MMLM is mixed-model landmarking
with a linear mixed model for each of the four markers, and full JM is
a joint model with the same four longitudinal submodels. MMLM.mis and
JM.mis are deliberately misspecified versions that use a single
marker. Forest and DeepSurv
are a random survival forest and a neural Cox model on the recorded
age, the baseline terms and summaries of the four marker histories.
Rec.\ Beran and Orc.\ Beran are Beran's estimator with the recorded or
the latent age alone. Section~S4.3 gives the specifications.
Performance is measured on the test sample by the integrated Brier
score (IBS) and the mean time-dependent AUC over horizons of one to
four years (Section~S4.4).

\subsection{Results}
\label{sec:sim-results}

\begin{table}[p]
\centering
\scriptsize
\setlength{\tabcolsep}{2.2pt}
\renewcommand{\arraystretch}{0.94}
\caption{Simulation performance by scenario with $n=400$,
$n_{\mathrm{test}}=1{,}000$ and $k=8$, over 50 replications. Entries
are Monte Carlo means of the integrated Brier score (IBS, lower is
better) and the mean time-dependent AUC (higher is better). Oracle Cox
and Orc.\ Beran use the latent age. The suffix \emph{.mis} denotes a
deliberately misspecified model.}
\label{tab:sim-results}
\begin{tabular}{@{}lrrrrrrrrrr@{}}
\toprule\toprule
\multicolumn{11}{@{}l@{}}{\textit{A. DReg by registration kernel, and Cox regression with recorded or latent age}} \\
\addlinespace[1pt]
Scenario & \multicolumn{2}{c}{DReg.Gaussian} & \multicolumn{2}{c}{DReg.Laplace} & \multicolumn{2}{c}{DReg.Mat\'ern} & \multicolumn{2}{c}{Recorded Cox} & \multicolumn{2}{c}{Oracle Cox} \\
\cmidrule(lr){2-3} \cmidrule(lr){4-5} \cmidrule(lr){6-7} \cmidrule(lr){8-9} \cmidrule(lr){10-11}
 & IBS & AUC & IBS & AUC & IBS & AUC & IBS & AUC & IBS & AUC \\
\midrule
Monotone mean & 0.0759 & 0.855 & 0.0753 & 0.857 & 0.0756 & 0.856 & 0.0882 & 0.774 & 0.0714 & 0.872 \\
Peaked mean & 0.0773 & 0.847 & 0.0760 & 0.851 & 0.0775 & 0.847 & 0.0860 & 0.773 & 0.0700 & 0.873 \\
Scale and correlation & 0.0821 & 0.819 & 0.0813 & 0.822 & 0.0819 & 0.819 & 0.0872 & 0.781 & 0.0707 & 0.873 \\
Skewness & 0.0776 & 0.846 & 0.0773 & 0.848 & 0.0775 & 0.847 & 0.0867 & 0.778 & 0.0705 & 0.874 \\
Mean and shape & 0.0831 & 0.809 & 0.0827 & 0.812 & 0.0827 & 0.810 & 0.0876 & 0.774 & 0.0709 & 0.873 \\
No signal & 0.0883 & 0.774 & 0.0882 & 0.774 & 0.0883 & 0.774 & 0.0882 & 0.775 & 0.0718 & 0.869 \\
\addlinespace[3pt]
No error & 0.0724 & 0.872 & 0.0724 & 0.872 & 0.0724 & 0.872 & 0.0724 & 0.872 & 0.0724 & 0.872 \\
Moderate error & 0.0812 & 0.830 & 0.0810 & 0.831 & 0.0811 & 0.829 & 0.0842 & 0.811 & 0.0716 & 0.874 \\
Asymmetric error & 0.0849 & 0.812 & 0.0853 & 0.811 & 0.0849 & 0.812 & 0.0892 & 0.784 & 0.0704 & 0.877 \\
Heavy-tailed error & 0.0888 & 0.784 & 0.0889 & 0.784 & 0.0890 & 0.782 & 0.0912 & 0.754 & 0.0704 & 0.876 \\
Biased shift & 0.0841 & 0.809 & 0.0836 & 0.810 & 0.0838 & 0.809 & 0.0886 & 0.773 & 0.0712 & 0.877 \\
\addlinespace[3pt]
Sparse & 0.0861 & 0.796 & 0.0859 & 0.796 & 0.0860 & 0.795 & 0.0881 & 0.779 & 0.0706 & 0.877 \\
Irregular and missing & 0.0840 & 0.804 & 0.0838 & 0.804 & 0.0838 & 0.805 & 0.0877 & 0.776 & 0.0712 & 0.873 \\
Heavy-tailed markers & 0.0824 & 0.816 & 0.0824 & 0.816 & 0.0821 & 0.818 & 0.0878 & 0.779 & 0.0711 & 0.872 \\
\midrule
\addlinespace[6pt]
\multicolumn{11}{@{}l@{}}{\textit{B. Mixed-model landmarking and joint models}} \\
\addlinespace[1pt]
Scenario & \multicolumn{2}{c}{MMLM full} & \multicolumn{2}{c}{MMLM.mis} & \multicolumn{2}{c}{JM full} & \multicolumn{2}{c}{JM.mis} & \multicolumn{2}{c}{} \\
\cmidrule(lr){2-3} \cmidrule(lr){4-5} \cmidrule(lr){6-7} \cmidrule(lr){8-9}
 & IBS & AUC & IBS & AUC & IBS & AUC & IBS & AUC & & \\
\midrule
Monotone mean & 0.0745 & 0.861 & 0.0798 & 0.836 & 0.0749 & 0.862 & 0.0800 & 0.835 &  & \\
Peaked mean & 0.0793 & 0.831 & 0.0829 & 0.803 & 0.0854 & 0.789 & 0.0858 & 0.782 &  & \\
Scale and correlation & 0.0879 & 0.773 & 0.0874 & 0.779 & 0.0879 & 0.779 & 0.0881 & 0.780 &  & \\
Skewness & 0.0871 & 0.773 & 0.0868 & 0.777 & 0.0872 & 0.778 & 0.0874 & 0.778 &  & \\
Mean and shape & 0.0874 & 0.773 & 0.0878 & 0.773 & 0.0878 & 0.775 & 0.0883 & 0.774 &  & \\
No signal & 0.0888 & 0.771 & 0.0884 & 0.774 & 0.0890 & 0.773 & 0.0893 & 0.774 &  & \\
\addlinespace[3pt]
No error & 0.0730 & 0.870 & 0.0725 & 0.871 & 0.0729 & 0.872 & 0.0729 & 0.872 &  & \\
Moderate error & 0.0840 & 0.811 & 0.0842 & 0.811 & 0.0847 & 0.812 & 0.0850 & 0.811 &  & \\
Asymmetric error & 0.0883 & 0.782 & 0.0892 & 0.784 & 0.0896 & 0.785 & 0.0901 & 0.783 &  & \\
Heavy-tailed error & 0.0899 & 0.753 & 0.0909 & 0.754 & 0.0916 & 0.754 & 0.0922 & 0.753 &  & \\
Biased shift & 0.0882 & 0.774 & 0.0886 & 0.773 & 0.0891 & 0.775 & 0.0896 & 0.773 &  & \\
\addlinespace[3pt]
Sparse & 0.0884 & 0.773 & 0.0882 & 0.778 & 0.0888 & 0.779 & 0.0889 & 0.779 &  & \\
Irregular and missing & 0.0875 & 0.776 & 0.0878 & 0.776 & 0.0879 & 0.776 & 0.0883 & 0.776 &  & \\
Heavy-tailed markers & 0.0872 & 0.783 & 0.0879 & 0.779 & 0.0877 & 0.782 & 0.0885 & 0.779 &  & \\
\midrule
\addlinespace[6pt]
\multicolumn{11}{@{}l@{}}{\textit{C. Learners, and the age-only Beran benchmarks}} \\
\addlinespace[1pt]
Scenario & \multicolumn{2}{c}{Forest} & \multicolumn{2}{c}{DeepSurv} & \multicolumn{2}{c}{Rec.\ Beran} & \multicolumn{2}{c}{Orc.\ Beran} & \multicolumn{2}{c}{} \\
\cmidrule(lr){2-3} \cmidrule(lr){4-5} \cmidrule(lr){6-7} \cmidrule(lr){8-9}
 & IBS & AUC & IBS & AUC & IBS & AUC & IBS & AUC & & \\
\midrule
Monotone mean & 0.0782 & 0.844 & 0.0778 & 0.851 & 0.0980 & 0.671 & 0.0848 & 0.814 &  & \\
Peaked mean & 0.0814 & 0.815 & 0.0792 & 0.835 & 0.0957 & 0.671 & 0.0831 & 0.811 &  & \\
Scale and correlation & 0.0882 & 0.776 & 0.0894 & 0.777 & 0.0971 & 0.673 & 0.0842 & 0.811 &  & \\
Skewness & 0.0911 & 0.736 & 0.0907 & 0.743 & 0.0965 & 0.669 & 0.0841 & 0.808 &  & \\
Mean and shape & 0.0890 & 0.768 & 0.0897 & 0.763 & 0.0976 & 0.666 & 0.0844 & 0.814 &  & \\
No signal & 0.0929 & 0.731 & 0.0929 & 0.738 & 0.0982 & 0.671 & 0.0856 & 0.811 &  & \\
\addlinespace[3pt]
No error & 0.0792 & 0.840 & 0.0786 & 0.852 & 0.0860 & 0.812 & 0.0860 & 0.812 &  & \\
Moderate error & 0.0867 & 0.795 & 0.0874 & 0.796 & 0.0949 & 0.728 & 0.0854 & 0.817 &  & \\
Asymmetric error & 0.0878 & 0.781 & 0.0903 & 0.771 & 0.0978 & 0.689 & 0.0844 & 0.813 &  & \\
Heavy-tailed error & 0.0892 & 0.767 & 0.0917 & 0.747 & 0.0994 & 0.655 & 0.0844 & 0.811 &  & \\
Biased shift & 0.0894 & 0.770 & 0.0907 & 0.764 & 0.0986 & 0.670 & 0.0851 & 0.815 &  & \\
\addlinespace[3pt]
Sparse & 0.0898 & 0.764 & 0.0910 & 0.766 & 0.0976 & 0.678 & 0.0843 & 0.819 &  & \\
Irregular and missing & 0.0899 & 0.761 & 0.0911 & 0.761 & 0.0977 & 0.670 & 0.0845 & 0.812 &  & \\
Heavy-tailed markers & 0.0897 & 0.764 & 0.0914 & 0.760 & 0.0977 & 0.665 & 0.0850 & 0.806 &  & \\
\bottomrule\bottomrule
\end{tabular}

\vspace{3pt}
\begin{minipage}{\linewidth}\footnotesize\raggedright
\emph{Note.} The largest Monte Carlo standard errors across the
displayed entries are
approximately $0.0010$ for IBS and $0.006$ for mean AUC.
\end{minipage}
\end{table}

Table~\ref{tab:sim-results} reports the results. Among the procedures
that do not use the latent age, the three DReg variants had the highest
mean AUC and the lowest mean IBS in eleven of the fourteen scenarios.
In each of these eleven scenarios DReg.Gaussian had a higher AUC than
the comparator with the highest mean AUC in at least 41 of the 50
replications. The
three kernels gave nearly the same results in every scenario.

When the marker means did not depend on age or depended on it only
weakly (the scale-and-correlation, skewness and mean-and-shape
scenarios), full MMLM and full JM performed at the level
of Cox regression on the recorded age and the two learners at or below
it, and DReg recovered part of the difference between Cox regression on
the recorded and on the latent age. In the peaked-mean scenario the comparators captured part of the
signal and DReg was ahead of all of them. In the monotone-mean scenario
full MMLM and full JM, whose working models suit this trend, were
slightly ahead of DReg. When the markers carried no timing signal, DReg
performed as Cox regression on the recorded age.

Without origin error DReg matched Cox regression on the recorded age,
which is then the latent-age model. Its advantage over the comparators
was smaller under moderate, asymmetric and heavy-tailed error than in
the reference scenario and was unchanged under a biased shift. With
half the visits the advantage was about half that of the reference
scenario. It was somewhat smaller with irregular and missing visits and
was unchanged with heavy-tailed marker innovations.

MMLM.mis and JM.mis performed at the level of Cox regression on the
recorded age except in the two mean scenarios, where that marker
still carried part of the signal. Section~S4.5 reports results with
four and twelve visits and with training samples of 100 and 1{,}000.
It also reports DReg with each candidate kernel held fixed. The
averaged kernel at a fixed bandwidth of one half or one quarter of the
median distance gives the same conclusions as the selected kernel.

\section{Application to the Multicenter AIDS Cohort Study}
\label{sec:real_data}

We illustrate the method using Release P27 of the Multicenter AIDS Cohort Study (MACS) Public Data Set \citep{MACS2019,Kaslow1987,Detels2012}. Infection time is interval censored and disease duration is measured from the midpoint of the seroconversion interval \citep{MunozXu1996,Lodi2011}, a convention compatible with the common-shift representation although the subject-specific offsets are not observed. The analysis is restricted to seroconverters with at least two post-seroconversion CD4 visits over their observed records, so the cohort is retrospectively selected. The primary analysis uses the three complete immunologic markers, CD4 count, CD4 percentage, and CD8 count, and excludes the imputed $\log_{10}$ viral-load series, so that no landmark feature depends on an imputation model \citep{Mellors1997}.

Prediction is evaluated at fixed recorded disease-duration landmarks of one, two, three, and five years. At each landmark the risk set contains subjects who are AIDS-free and uncensored, biomarker histories are truncated at the landmark, and residual AIDS risk is evaluated at horizons $h\in\{1,2,3,5\}$ years by five-fold cross-validation with inverse probability of censoring weighting (IPCW). At least one pre-landmark visit is required. The cohort's two-visit rule can be satisfied using a later visit, without placing future marker values in the predictor. The four risk sets contain $524$, $516$, $500$, and $434$ subjects. After excluding observations censored before a horizon, each landmark-horizon cell contributes $352$ to $510$ usable observations with $8$ to $141$ events. Complete preprocessing, fitting, and weighting specifications are given in  the Supplementary Material. The reported performance refers to this selected cohort.

\subsection{Benchmark design}
\label{sec:macs-design}
All procedures use the residual-time Cox model of Section~\ref{sec:survival-layer}, the same risk sets, the same five outer folds, and the same training-fold standardization. They differ only in their feature maps. Because the recorded disease duration $\mathfrak t_j$ is the same for every subject in a fixed-landmark risk set, it contributes nothing to discrimination in any of them.

DReg uses the pre-landmark history of all three markers to estimate
the calibrated age $\widehat{\widetilde A}{}^{\,\mathrm{cf}}_{ij}$ of
Section~\ref{sec:crossfitted-calibration}. Its Gaussian kernel is chosen by the
split-half rule of Section~\ref{sec:kernel-choice} within each outer training
set (Section~S5.2 of the Supplementary Material). The Cox model includes this
age, the latest value of each marker and the two baseline covariates.
The primary recorded-clock benchmark uses $\mathfrak t_j$ and the two
baseline covariates. To assess how much the calibrated age adds to the
latest marker values, we also include these values in a second
recorded-clock model (Section~S5.5 of the Supplementary Material). Training subjects receive the cross-fitted age, and held-out subjects receive the age calibrated against the full outer training set. MMLM keeps the recorded clock and represents the same three markers by empirical best linear unbiased predictors at the landmark. These come from a linear mixed model fitted separately to each marker, with fixed effects for recorded disease duration, $X_1$, and $X_2$ and a subject-specific random intercept and disease-duration slope. MMLM is the parametric longitudinal-modeling reference. It uses the same markers as DReg through an explicit model rather than through registration. Its predictions for training subjects come from mixed models fitted to those same subjects, whereas the calibrated ages of training subjects
are cross-fitted.

\subsection{Results}
\label{sec:macs-results}

DReg improved discrimination and reduced prediction error relative to
the primary recorded-clock benchmark at all sixteen combinations of
landmark and prediction horizon (Figure~\ref{fig:macs-auc},
Table~\ref{tab:macs-landmark} and Section~S5.3 of the Supplementary Material).
Mean IPCW AUC rose from $0.519$ to $0.746$ and mean Brier score fell
from $0.1097$ to $0.0968$. The largest gain in mean AUC was $0.261$
at the two-year landmark. This comparison captures the joint contribution
of calibrated age and the latest marker values. Including the same
markers in the recorded-clock model gave a mean AUC of $0.746$ and
a mean Brier score of $0.0965$ (Section~S5.5).

\begin{figure}[!tb]
\centering
\includegraphics[width=0.85\linewidth]{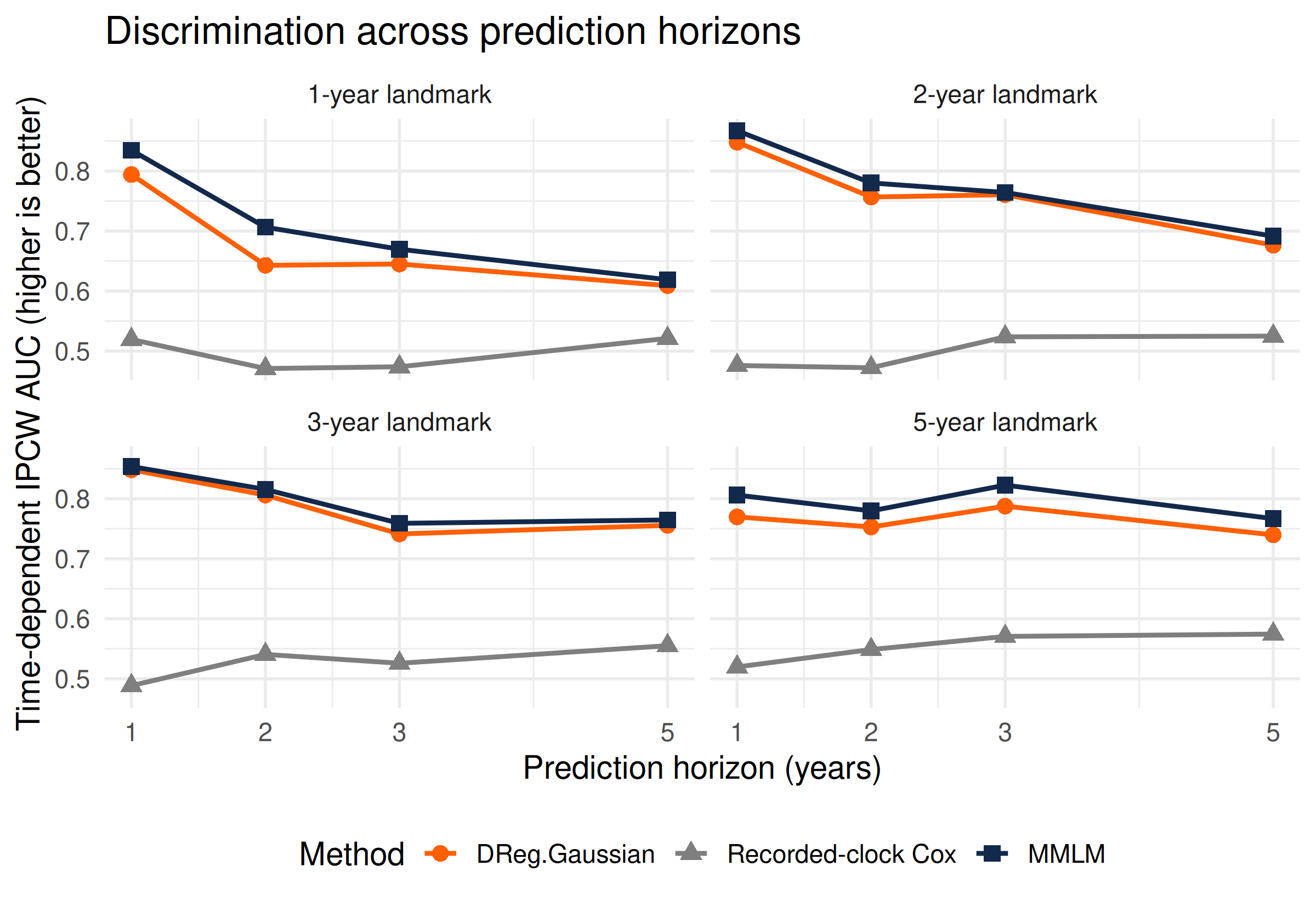}
\vspace{-15pt}
\caption{MACS discrimination. IPCW time-dependent AUC averaged over
cross-validation folds, by prediction horizon within each fixed
disease-duration landmark. All procedures include the two baseline covariates.
Recorded-clock Cox adds the recorded disease duration, DReg the calibrated
landmark age and the most recent marker values, and MMLM the recorded disease
duration and mixed-model marker predictions.}
\label{fig:macs-auc}
\vspace{-13pt}
\end{figure}

Without fitting a parametric trajectory for each marker, DReg achieved
mean AUCs of $0.760$ and $0.788$ at the two- and three-year landmarks,
compared with $0.776$ and $0.798$ for MMLM. MMLM had the highest
mean AUC at each landmark. Its largest advantage over DReg was $0.035$
at one year, when the available histories were shortest.

\begin{table}[!tb]
\caption{MACS discrimination by fixed disease-duration landmark. Entries are
IPCW time-dependent AUCs computed within each of the five cross-validation
folds, averaged over the folds with at least one event, and then averaged over
horizons $h\in\{1,2,3,5\}$ years. MMLM denotes mixed-model landmarking.}
\label{tab:macs-landmark}
\centering\footnotesize
\setlength{\tabcolsep}{3pt}
\begin{tabular*}{\linewidth}{@{\extracolsep{\fill}}lrrr@{}}
\toprule\toprule
Landmark & DReg.Gaussian & Recorded-clock Cox & MMLM\\
\midrule
1 year & 0.673 & 0.496 & 0.707 \\
2 years & 0.760 & 0.499 & 0.776 \\
3 years & 0.788 & 0.528 & 0.798 \\
5 years & 0.763 & 0.553 & 0.794 \\
\midrule
Mean & 0.746 & 0.519 & 0.769 \\
\bottomrule\bottomrule
\end{tabular*}
\end{table}

\begin{figure}[!tb]
\centering
\includegraphics[height=0.44\linewidth]{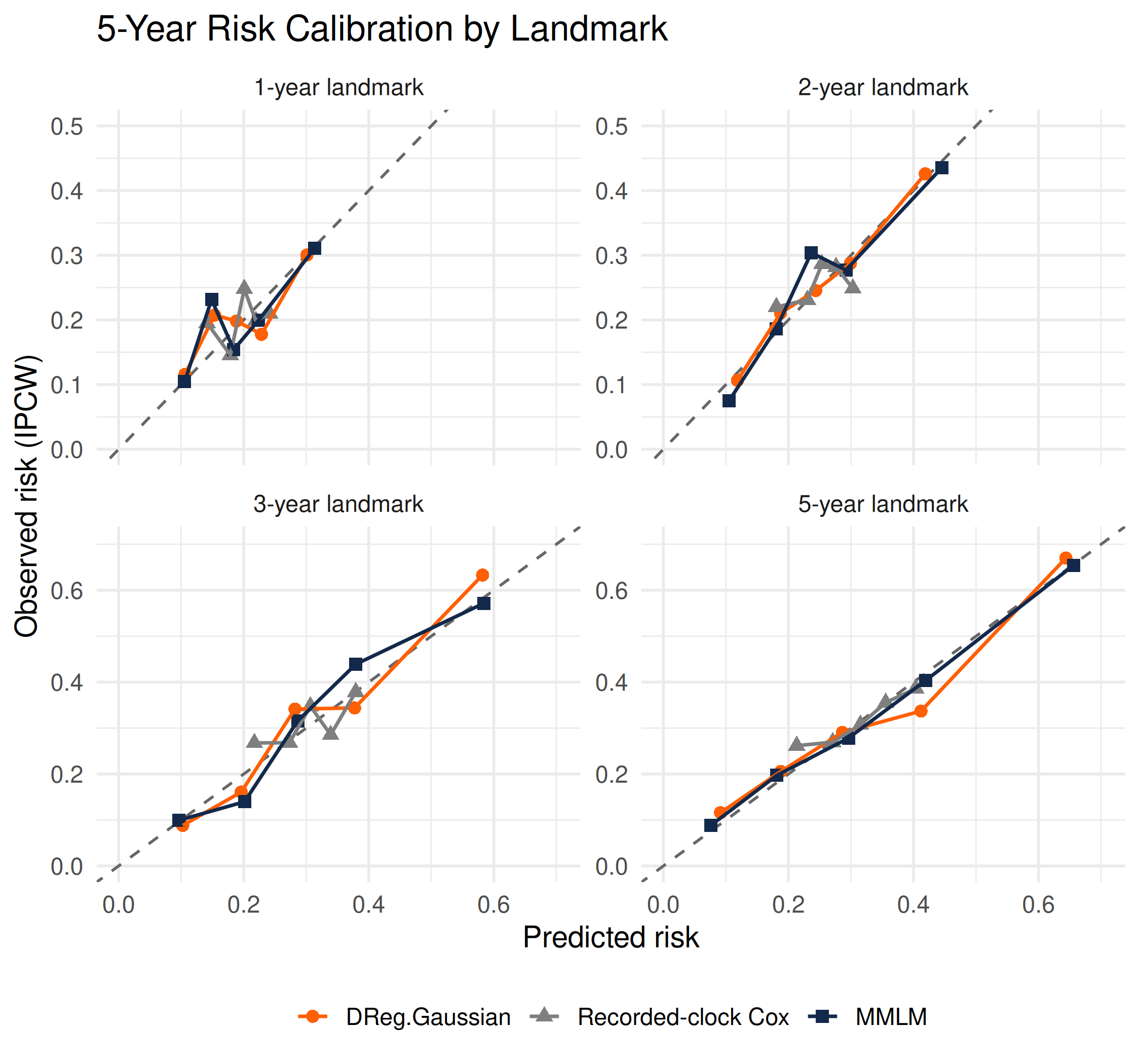}\hfill
\includegraphics[height=0.39\linewidth]{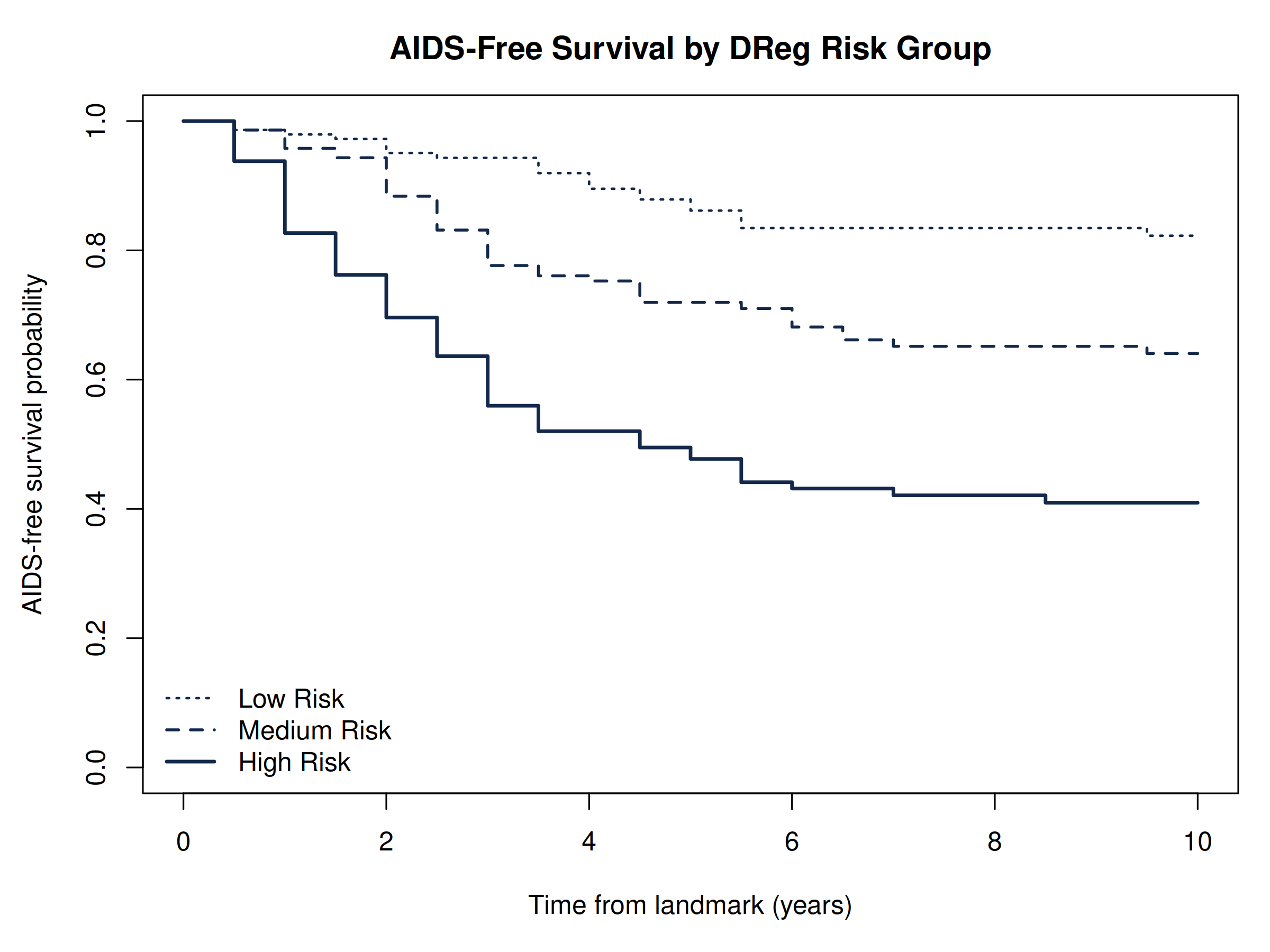}
\caption{MACS calibration and risk stratification. Left: calibration at the
five-year horizon within each fixed disease-duration landmark. Points are
IPCW-weighted observed risks against predicted risks by quintile of predicted
risk, and the dashed line is perfect calibration. Right: AIDS-free survival
from the five-year landmark by tertile of held-out DReg five-year predicted
risk, pooled over cross-validation folds.}
\label{fig:macs-cal-km}
\vspace{-13pt}
\end{figure}

DReg and MMLM are similarly calibrated (Figure~\ref{fig:macs-cal-km}, left).
Both mean calibration slopes are $1.37$, and calibration-in-the-large
is below $0.007$ in absolute value. The recorded-clock benchmark has too little
variation in its predicted risks for a stable slope. Held-out DReg risk tertiles
separate clearly (Figure~\ref{fig:macs-cal-km}, right). At the five-year
landmark, estimated five-year AIDS-free survival falls from $0.86$ in the
lowest tertile to $0.48$ in the highest. Because the groups are defined by
cross-validated predictions, the display is descriptive.

\subsection{Registration diagnostics}
\label{sec:macs-diagnostics}

\begin{figure}[!tb]
\centering
\includegraphics[width=0.85\linewidth]{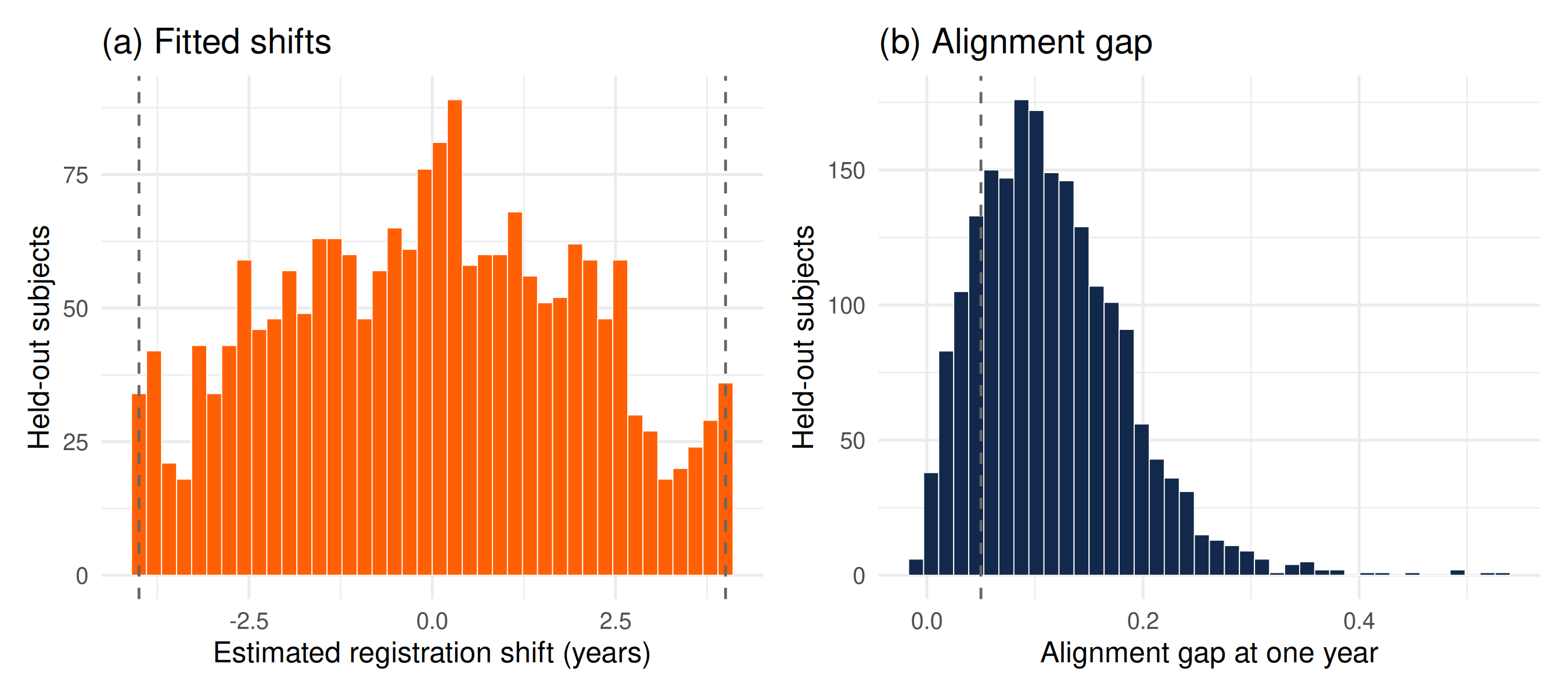}
\vspace{-13pt}
\caption{MACS registration diagnostics on held-out subject-landmark evaluations. (a) Fitted shifts; dashed lines mark the $[-4,4]$  grid. (b) Alignment gap at a separation of one year; the dashed line marks the threshold $0.05$.}
\label{fig:macs-registration}
\vspace{-13pt}
\end{figure}

DReg assigned different calibrated ages to subjects at the same
recorded duration. Across $1{,}974$ held-out subject-landmark
evaluations, the fitted shifts had a standard deviation of $2.04$ years
and $67.5\%$ exceeded one year in absolute value
(Figure~\ref{fig:macs-registration}a). The median one-year grid gap was
$0.11$ (Figure~\ref{fig:macs-registration}b). Section~S5.4 describes the
grid diagnostics. Because the exact infection dates are unknown, we
interpret the shifts as differences in alignment on the anchored scale.

\section{Conclusion and Discussion}
\label{sec:discussion}

This paper addresses dynamic prediction when the recorded time scale is measured from an estimated origin, so that every recorded time of a subject is displaced by the same unknown offset. The offset mislocates the landmark age but leaves the residual follow-up time and the visit lags unchanged. DReg registers each pre-landmark biomarker history to a cross-fitted, age-indexed template of kernel mean embeddings by a single translation and passes the resulting calibrated age to a separate residual-survival learner. 

In the simulation study DReg improved prediction over the recorded
age and over the mixed-model, joint-model and learner comparators
when the biomarker history carried timing information that their
working models did not capture, including information in the scale,
correlation and skewness of the markers. It did not improve on mixed
and joint models whose working models suited a monotone mean trend,
and it did not degrade prediction when the histories carried no timing
signal or the recorded age was exact. Its advantage was smaller with
fewer visits and with smaller origin error.

In MACS, DReg separated subjects into groups with markedly different
AIDS-free survival and outperformed baseline-only Cox regression at
every landmark and horizon. Adding the latest marker values to the
baseline model yielded a similar improvement (Section~S5.5). This
suggests that calibration is most useful when earlier measurements
carry timing information beyond the predictors already in the
survival model. DReg offers a way to use that information without
choosing a parametric form for each marker trajectory.

A limitation follows from the information in the history itself. The information gap $\mathcal V_j(u)$ of Section~\ref{sec:information-gap} is the prediction loss from not observing the origin, and no method based on the observed history can remove it. For the shift of an individual subject, Theorem~\ref{thm:finite-clock} guarantees accurate recovery only when the effective number of pre-landmark measurements $K_{ij}^{\rm eff}$ is large enough, and this number is small when visits are few or strongly dependent. The MACS analysis is consistent with this: DReg had a lower mean AUC than MMLM at every landmark, and the difference was largest, $0.035$, at the one-year landmark, where subjects have the fewest pre-landmark visits.

A further application is the prediction of spontaneous preterm birth, where gestational age is measured from an estimated rather than observed date of conception \citep{Salomon2019,Doss2026}, so that every visit of a pregnancy carries the same dating error. Cervical ultrasound biomarkers, which change as the cervix remodels, could serve as the registration markers \citep{McFarlin2023,McFarlin2024,VillegasDowns2024}.
\section*{Appendices}
\appendix
\renewcommand{\thesection}{A.\arabic{section}}
\renewcommand{\thesubsection}{\thesection.\arabic{subsection}}
\renewcommand{\thesubsubsection}{\thesubsection.\arabic{subsubsection}}

\numberwithin{equation}{section}
\numberwithin{table}{section}
\numberwithin{figure}{section}
Appendix~\ref{app:proofs} gives the proofs of the results in
Sections~\ref{sec:methodology} and~\ref{sec:theory}. Each subsection
is named after the result it establishes. Equations, theorems, tables, and figures in the
appendices are numbered by appendix letter. The Supplementary Material
contains the design variables, weights, and anchor (Section~S1), Beran's
conditional Kaplan--Meier estimator (Section~S2), the computational details
of the registration fit with the kernel expansion of the registration
profile and an optimization certificate (Section~S3), and the full simulation and MACS
protocols with additional results (Sections~S4 and~S5). Its sections,
equations, tables, figures, and algorithms carry the prefix S.
\section{Proofs and Derivations}
\label{app:proofs}
\subsection{Preliminaries}
This appendix proves the results of Sections~\ref{sec:methodology}
and~\ref{sec:theory}. All statements
concern a fixed landmark $\mathfrak t_j$, a held-out subject $i$, and the
landmark risk set. No independence of repeated visits is inferred from
independence between subjects. Inner products and norms without a
subscript are those of $\calH_\calB$. The biomarker kernel is bounded and
continuous, with $k_\calB(b,b)\le M_0^2$, so that
$\|\phi(b)\|=k_\calB(b,b)^{1/2}\le M_0$ for every $b$. Continuity makes
$\calH_\calB$ separable and the feature map $\phi$ continuous, so
$\phi(B_{ik})$ is a strongly measurable random element of $\calH_\calB$.
Every Bochner integral and conditional expectation of $\phi(B_{ik})$ below
therefore exists. The following elementary facts are used repeatedly. For $u$ and $v$ in a
real Hilbert space,
\begin{equation}
\|u\pm v\|^2=\|u\|^2\pm2\langle u,v\rangle+\|v\|^2,
\qquad
\|u\|^2-\|v\|^2=\langle u-v,\,u+v\rangle
\label{eq:app-polarization}
\end{equation}
If $t\mapsto m(t)$ is a differentiable map from an interval into
$\calH_\calB$ and $\|m'(s)\|\le M$, then
\begin{equation}
\|m(t)-m(t')\|\le M|t-t'|
\label{eq:app-mean-value}
\end{equation}
for all $t$ and $t'$ in the interval. To see this, put $w=m(t)-m(t')$ and
assume $w\ne0$. The real function $s\mapsto\langle m(s),w\rangle/\|w\|$ is
differentiable with derivative $\langle m'(s),w\rangle/\|w\|$, which is at
most $M$ in absolute value, and the scalar mean value theorem bounds its
increment $\|w\|$ between $t'$ and $t$ by $M|t-t'|$. For two
differentiable maps the product rule
$\frac{\dd}{\dd t}\langle m_1(t),m_2(t)\rangle
=\langle m_1'(t),m_2(t)\rangle+\langle m_1(t),m_2'(t)\rangle$ holds.
Finally, if $\xi$ is an $\calH_\calB$-valued random element with
$\E\|\xi\|<\infty$ and $v$ is a bounded $\mathcal F$-measurable random
element, then
$\E\{\langle\xi,v\rangle\mid\mathcal F\}=\langle\E(\xi\mid\mathcal F),v\rangle$.

The smallest-minimizer rules of Sections~\ref{sec:methodology}
and~\ref{sec:theory} are measurable by the following lemma. In it,
$\calE=[\underline e,\overline e]$, and $\mathbb H$ is the space of observed
histories with its sigma-field. In the applications, $\ell(e,\bar h)$ is the
registration loss of the history $\bar h$ at shift $e$ for a fixed template.
\begin{lemma}[Measurability of the smallest minimizer]
\label{lem:app-argmin-measurable}
Let $\ell$ be a real function on $\calE\times\mathbb H$ such that
$e\mapsto\ell(e,\bar h)$ is continuous for every $\bar h\in\mathbb H$ and
$\bar h\mapsto\ell(e,\bar h)$ is measurable for every $e\in\calE$. Put
$\ell^*(\bar h)=\min_{e\in\calE}\ell(e,\bar h)$, and let $\eta(\bar h)$ be the
smallest $e\in\calE$ with $\ell(e,\bar h)=\ell^*(\bar h)$. Then $\eta(\bar h)$
exists for every $\bar h$, and $\ell^*$ and $\eta$ are measurable. $\forall\ d>0$, the separation gap
\[
g_d(\bar h)=\inf\bigl\{\ell(e,\bar h)-\ell^*(\bar h):\ e\in\calE,\
|e-\eta(\bar h)|\ge d\bigr\}
\]
with the infimum of the empty set equal to $+\infty$, is also measurable.
\end{lemma}
\begin{proof}
For $t\in\calE$, let $Q_t$ consist of $t$ and the rational points of
$[\underline e,t]$, and put $\ell^*_t(\bar h)=\min_{e\in[\underline e,t]}\ell(e,\bar h)$.
The countable set $Q_t$ is dense in $[\underline e,t]$, so continuity in $e$
gives $\ell^*_t(\bar h)=\inf_{e\in Q_t}\ell(e,\bar h)$. Hence $\ell^*_t$ is measurable
as a countable infimum of measurable functions, and so is
$\ell^*=\ell^*_{\overline e}$. For each $\bar h$, the set of minimizers of the
continuous function $\ell(\cdot,\bar h)$ on the compact interval $\calE$ is
nonempty and closed, so it has a smallest element $\eta(\bar h)$. The
inequality $\eta(\bar h)\le t$ holds exactly when some minimizer lies in
$[\underline e,t]$, that is, when $\ell^*_t(\bar h)=\ell^*(\bar h)$. The sets
$\{\eta\le t\}=\{\ell^*_t=\ell^*\}$ are therefore measurable, and $\eta$ is
measurable.

A function that is continuous in $e$ and measurable in $\bar h$ is jointly
measurable. Hence $\bar h\mapsto\ell\{\eta(\bar h)\pm d,\bar h\}$ is
measurable on the measurable set where $\eta(\bar h)\pm d\in\calE$. The
constraint set in the definition of $g_d$ is the union of the intervals
$[\underline e,\eta(\bar h)-d]$ and $[\eta(\bar h)+d,\overline e]$, either of
which may be empty. Every point of the constraint set is a limit of points
of the constraint set that are rational or equal to $\eta(\bar h)-d$ or
$\eta(\bar h)+d$. By continuity, the infimum of $\ell(\cdot,\bar h)$ over the
constraint set equals its infimum over these countably many points. For
each rational $q\in\calE$, the function equal to $\ell(q,\bar h)$ when
$|q-\eta(\bar h)|\ge d$ and to $+\infty$ otherwise is measurable. So are the
functions equal to $\ell\{\eta(\bar h)\pm d,\bar h\}$ when
$\eta(\bar h)\pm d\in\calE$ and to $+\infty$ otherwise. Their infimum is
therefore measurable, and subtracting $\ell^*(\bar h)$ gives $g_d(\bar h)$, which
equals $+\infty$ when the constraint set is empty.
\end{proof}

\subsection{Proof of Proposition~\ref{prop:mmd-identity}}
\label{app:clock-geometry}
\begin{proof}
Fix an admissible candidate shift $e$ and a visit $k\in\bfK_{ij}$. Write
\[
\mu_k=\mu_j(A^*_{ik},Z_{ij}),\qquad
\mu_{k,e}=\mu_j(A^*_{ik}+\eps_i-e,Z_{ij}),\qquad
\xi_k=\phi(B_{ik})-\mu_k
\]
By the common-shift relation~\eqref{eq:common-shift},
$A_{ik}-e=A^*_{ik}+\eps_i-e$, so $\mu_{k,e}=\mu_j(A_{ik}-e,Z_{ij})$ is the
template value that enters $L_{ij}(e,\mu_j)$, and $\mu_{k,\eps_i}=\mu_k$.
The vectors $\mu_k$ and $\mu_{k,e}$, the weight $q_{ijk}$, and the index set
$\bfK_{ij}$ are $\mathcal F_i$-measurable, and the conditional-mean
assumption states that $\E(\xi_k\mid\mathcal F_i)=0$. Decompose the visit residual as
$\phi(B_{ik})-\mu_{k,e}=\xi_k+(\mu_k-\mu_{k,e})$. The first identity
in~\eqref{eq:app-polarization} gives
\[
\|\phi(B_{ik})-\mu_{k,e}\|^2
=\|\xi_k\|^2+2\langle\xi_k,\mu_k-\mu_{k,e}\rangle+\|\mu_k-\mu_{k,e}\|^2
\]
The vector $\mu_k-\mu_{k,e}$ is bounded and $\mathcal F_i$-measurable, so
the conditional expectation of the cross term is
$2\langle\E(\xi_k\mid\mathcal F_i),\mu_k-\mu_{k,e}\rangle=0$. The last term is
$\mathcal F_i$-measurable. Therefore
\begin{equation}
\E\{\|\phi(B_{ik})-\mu_{k,e}\|^2\mid\mathcal F_i\}
=\E\{\|\xi_k\|^2\mid\mathcal F_i\}+\|\mu_k-\mu_{k,e}\|^2
\label{eq:app-bias-variance}
\end{equation}
At $e=\eps_i$ the last term vanishes because $\mu_{k,\eps_i}=\mu_k$.
Subtracting the two instances of~\eqref{eq:app-bias-variance} removes the
noise term $\E\{\|\xi_k\|^2\mid\mathcal F_i\}$, which does not depend on $e$,
and leaves
\[
\E\bigl\{\|\phi(B_{ik})-\mu_{k,e}\|^2-\|\phi(B_{ik})-\mu_{k,\eps_i}\|^2
\bigm|\mathcal F_i\bigr\}
=\|\mu_k-\mu_{k,e}\|^2
\]
Multiplying by $q_{ijk}$, summing over $k\in\bfK_{ij}$, and taking the
$\mathcal F_i$-measurable weights and index set outside the conditional
expectation gives
\[
\E\{L_{ij}(e,\mu_j)-L_{ij}(\eps_i,\mu_j)\mid\mathcal F_i\}
=\sum_{k\in\bfK_{ij}}q_{ijk}
\bigl\|\mu_j(A^*_{ik},Z_{ij})-\mu_j(A^*_{ik}+\eps_i-e,Z_{ij})\bigr\|^2
\]
which is~\eqref{eq:expected-clock-contrast}. By~\eqref{eq:mmd} with
$a=A^*_{ik}$, $a'=A^*_{ik}+d$, $d=\eps_i-e$, and $z=Z_{ij}$, the summand for
visit $k$ equals $q_{ijk}\calD_j(A^*_{ik},\eps_i-e,Z_{ij})$, which
gives~\eqref{eq:mmd-identity}.

A conditional expectation is determined only up to a null set that may
depend on $e$. The uniqueness statement therefore refers to the version of
the expected loss whose excess over its value at $\eps_i$ is the right side
of~\eqref{eq:mmd-identity}, which is defined for every $e$ simultaneously.
The right side of~\eqref{eq:mmd-identity} is nonnegative and equals zero
at $e=\eps_i$. Let $e\in\calE$ with $e\ne\eps_i$. Then $d=\eps_i-e\ne0$, and
Assumption~\ref{ass:age-signal} keeps the shifted age $A^*_{ik}+d$ in the
support, so the weighted sum is positive. The assumption holds outside
one $P_j$-null set simultaneously for all permitted $d$, so outside this
set the expected loss exceeds its value at $\eps_i$ for every $e\ne\eps_i$.
Hence $\eps_i$ is the unique minimizer. Finally, $\calD_j(a,d,z)=0$ if and
only if $\mu_j(a,z)=\mu_j(a+d,z)$. Because $k_\calB$ is characteristic, the
map from a probability law to its kernel mean embedding is injective, so
this holds if and only if
$P_j^{\calB}(\cdot\mid a,z)=P_j^{\calB}(\cdot\mid a+d,z)$.
\end{proof}
\subsection{Proof of the curvature bound~(\ref{eq:curvature-from-information})}
For the curvature calculations, sum~\eqref{eq:app-bias-variance} over the
visits with weights $q_{ijk}$. With $d=\eps_i-e$ and
$m_k(d)=\mu_j(A^*_{ik}+d,Z_{ij})$, so that $m_k(0)=\mu_k$, this gives
\[
C_i(e)=c_i+\sum_{k\in\bfK_{ij}}q_{ijk}\,g_k(\eps_i-e),\qquad
g_k(d)=\|m_k(d)-m_k(0)\|^2
\]
with $c_i=\sum_{k\in\bfK_{ij}}q_{ijk}\E\{\|\xi_k\|^2\mid\mathcal F_i\}$,
which does not depend on $e$. Throughout the paper, $C_i$ denotes this
version of the expected profile. It is defined for every $e\in\calE$, it is
$\mathcal F_i$-measurable for each $e$, and it is continuous in $e$ because
$\mu_j$ is continuous in age, so it is jointly measurable. The separation~\eqref{eq:temporal-separation},
the derivatives of $C_i$, and the values of $C_i$ at a random shift refer to
this version. The derivatives of $m_k$ are
$m_k'(d)=\partial_a\mu_j(A^*_{ik}+d,Z_{ij})$ and
$m_k''(d)=\partial_a^2\mu_j(A^*_{ik}+d,Z_{ij})$. Two applications of the
product rule give
\[
g_k'(d)=2\langle m_k'(d),\,m_k(d)-m_k(0)\rangle,\qquad
g_k''(d)=2\|m_k'(d)\|^2+2\langle m_k(d)-m_k(0),\,m_k''(d)\rangle
\]
Since $\dd(\eps_i-e)/\dd e=-1$, the chain rule gives
$C_i'(e)=-\sum_kq_{ijk}g_k'(\eps_i-e)$ and
$C_i''(e)=\sum_kq_{ijk}g_k''(\eps_i-e)$. Written out, and using
$A^*_{ik}+\eps_i-e=A_{ik}-e$,
\begin{align}
C_i'(e)&=2\sum_{k\in\bfK_{ij}}q_{ijk}
\bigl\langle\mu_k-\mu_{k,e},\,\partial_a\mu_j(A_{ik}-e,Z_{ij})\bigr\rangle
\label{eq:app-C-derivative}\\
C_i''(e)&=2\sum_{k\in\bfK_{ij}}q_{ijk}
\Bigl\{\|\partial_a\mu_j(A^*_{ik}+d,Z_{ij})\|^2
\nonumber\\
&\qquad\qquad+\bigl\langle\mu_j(A^*_{ik}+d,Z_{ij})-\mu_k,\,
\partial_a^2\mu_j(A^*_{ik}+d,Z_{ij})\bigr\rangle\Bigr\}
\nonumber
\end{align}
At $e=\eps_i$ we have $d=0$ and $m_k(0)-\mu_k=0$, so
\begin{equation}
C_i'(\eps_i)=0,\qquad
C_i''(\eps_i)=2\sum_{k\in\bfK_{ij}}q_{ijk}\|\partial_a\mu_j(A^*_{ik},Z_{ij})\|^2
=2\mathcal J_i
\label{eq:app-first-order}
\end{equation}
which is~\eqref{eq:timing-information}.

To bound $C_i''(e)$ away from $\eps_i$, fix $e\in\calE$ with
$|e-\eps_i|\le r$, so that $|d|\le r$. Every age between $A^*_{ik}$ and
$A^*_{ik}+d=A_{ik}-e$ has the form $A_{ik}-e'$ with $e'$ between $\eps_i$
and $e$. Because $\calE$ is an interval that contains $\eps_i$ and $e$, each
such $e'$ lies in $\calE$. These ages are therefore candidate translated
ages, on which $\|\partial_a\mu_j\|\le M_1$ and $\|\partial_a^2\mu_j\|\le M_2$
by assumption. The second identity
in~\eqref{eq:app-polarization}, the Cauchy--Schwarz inequality,
and~\eqref{eq:app-mean-value} applied to $m_k'$ give
\[
\begin{aligned}
\bigl|\|m_k'(d)\|^2-\|m_k'(0)\|^2\bigr|
&=\bigl|\langle m_k'(d)-m_k'(0),\,m_k'(d)+m_k'(0)\rangle\bigr|\\
&\le\|m_k'(d)-m_k'(0)\|\bigl(\|m_k'(d)\|+\|m_k'(0)\|\bigr)
\le M_2|d|\cdot2M_1
\end{aligned}
\]
The Cauchy--Schwarz inequality and~\eqref{eq:app-mean-value} applied to
$m_k$ give
\[
\bigl|\langle m_k(d)-m_k(0),\,m_k''(d)\rangle\bigr|
\le\|m_k(d)-m_k(0)\|\,\|m_k''(d)\|\le M_1|d|\cdot M_2
\]
Inserting both bounds in the expression for $g_k''$ gives
\[
g_k''(d)\ge2\|m_k'(0)\|^2-2\cdot2M_1M_2|d|-2M_1M_2|d|
=2\|\partial_a\mu_j(A^*_{ik},Z_{ij})\|^2-6M_1M_2|d|
\]
Since $q_{ijk}\ge0$ and $\sum_kq_{ijk}=1$ by~\eqref{eq:weights},
multiplying by $q_{ijk}$ and summing over $k$ gives
$C_i''(e)\ge2\mathcal J_i-6M_1M_2|d|\ge2\mathcal J_i-6M_1M_2r$,
which is~\eqref{eq:curvature-from-information}.

\subsection{Proof of Proposition~\ref{prop:id-calibrated-state}}
\label{app:id-calibrated-state}
\begin{proof}
The registration loss is a fixed measurable function of the candidate
shift, the template, and the observed history. The history
$\widebar H_{ij}$ contains $X_i$, $V_{ij}$, and the pairs
$(A_{ik}-\mathfrak t_j,B_{ik})$ for $k\in\bfK_{ij}$. It therefore determines
the design $Z_{ij}$, the weights $q_{ijk}$, which are fixed functions of
the lags by~\eqref{eq:weights}, and the shifted inputs
$A_{ik}-e=(A_{ik}-\mathfrak t_j)+\mathfrak t_j-e$, because $\mathfrak t_j$ is a
known constant. Hence there is a function $\ell_j$, which does not depend
on the data law, with $L_{ij}(e,\mu)=\ell_j(e,\mu,\widebar H_{ij})$.

Let $P_j^{H}$ denote the law of $\widebar H_{ij}$ under $P_j$. Membership
$R_{ij}=1$ is computed from observed data, so $P_j^{H}$ is a functional of
the observed law in the landmark risk set. For every pair $(\mu,\rho)$,
\[
\begin{gathered}
\calQ_j^{\rm pop}(\mu,\rho)
=\int\ell_j\{\rho(\bar h),\mu,\bar h\}\,P_j^{H}(\dd\bar h)\\
\E_{P_j}\{r(X_i)\rho(\widebar H_{ij})\}
=\int r\{x(\bar h)\}\rho(\bar h)\,P_j^{H}(\dd\bar h)
\end{gathered}
\]
where $x(\bar h)$ is the baseline component of $\bar h$. The specified class
of pairs, the candidate set $\calE$, the anchor basis $r$, and the loss map
$\ell_j$ are fixed by the analyst and do not depend on the data law. The
anchored class and the objective are therefore both determined by
$P_j^{H}$. Two observed
laws with the same $P_j^{H}$ define the same minimization problem, and by
Assumption~\ref{ass:template-id} this problem has a unique solution
$(\mu_j^\circ,\rho_j^\circ)$, with $\rho_j^\circ$ unique up to $P_j^{H}$-null
sets. The pair is thus a functional of the observed law. Given
$\mu_j^\circ$, the held-out rule $\eta_j^\circ(\bar h)$ is the smallest
minimizer of $e\mapsto\ell_j(e,\mu_j^\circ,\bar h)$ on $\calE$. By
Assumption~\ref{ass:template-id}, this profile is continuous in $e$ and
measurable in $\bar h$, so Lemma~\ref{lem:app-argmin-measurable} shows that
the smallest minimizer exists and is a measurable map of $\bar h$, which is
determined by $\mu_j^\circ$. The calibrated state
$\Psi_{ij}^\circ=(\mathfrak t_j-\eta_j^\circ(\widebar H_{ij}),\widebar H_{ij})$ is
therefore also a functional of the observed law.
\end{proof}

\subsection{Proof of Proposition~\ref{prop:profile-compatibility-obstruction}}
\label{app:profile-compatibility-obstruction}
\begin{proof}
We construct a law that satisfies every listed condition and for which
the anchored population minimizer differs from the latent reference.
Suppress the fixed landmark index. Each subject has a single visit with
recorded age $A=2$, and the landmark is $\mathfrak t=2$. Hence the visit
lag is zero, $\bfK=\{1\}$, the visit weight is one, and there are no
varying design variables. The anchor basis is the intercept, $r(X)=1$. Set
$\calE=[-1,1]$, $\eps\sim\mathrm{Uniform}[-1,1]$, and $A^*=A-\eps=2-\eps$, so
that $A^*\sim\mathrm{Uniform}[1,3]$.

The survival part of the construction makes every subject eligible. Take
latent residual event and censoring times $D^*=1$ and $G^*=2$. The recorded
event time is then $T^*+\eps=\mathfrak t^*+D^*+\eps=\mathfrak t+1=3$, and the
recorded censoring time is $\mathfrak t+2=4$. The recorded follow-up time
is $3>\mathfrak t$, so every subject belongs to the risk set, the landmark
law equals the original law, and the common-shift
relations~\eqref{eq:common-shift} hold by construction. The intercept
anchor~\eqref{eq:landmark-anchor} reads $\E(\eps)=0$, which holds for the
uniform offset.

Fix $0<\alpha<1$. Given $A^*=a$, let the biomarker $B\in\{-1,1\}$ be
independent of everything else, with
\[
\Pp(B=1\mid A^*=a)=p(a)=\{1+\alpha(a-2)\}/2,\qquad a\in[1,3]
\]
Since $|\alpha(a-2)|\le\alpha<1$, this is a valid probability in $(0,1)$.
The sigma-field $\mathcal F=\sigma(\eps)$ contains the offset, the latent
visit age, and the weight, and $B$ depends on $\mathcal F$ only through
$A^*$.

Use the normalized Gaussian kernel
$k_\calB(b,b')=\exp\{-(b-b')^2/(2s^2)\}$ with bandwidth $s>0$, so that
$k_\calB(b,b)=1$ and $c=k_\calB(1,-1)=\exp(-2/s^2)\in(0,1)$. Define
\[
C=\{\phi(1)+\phi(-1)\}/2,\qquad
V=\{\phi(1)-\phi(-1)\}/2
\]
Then $\phi(b)=C+bV$ for $b\in\{-1,1\}$, and expanding the inner product
with the reproducing property gives
\[
\|V\|^2=\tfrac14\{k_\calB(1,1)-2k_\calB(1,-1)+k_\calB(-1,-1)\}=\tfrac{1-c}2
\]
The latent-reference embedding is the conditional mean of $\phi(B)$,
\[
\mu(a)=p(a)\phi(1)+\{1-p(a)\}\phi(-1)
=C+\{2p(a)-1\}V=C+\alpha(a-2)V
\]
and the competing map is $\nu(a)=C+(a-2)V$. Because $B$ depends on
$\mathcal F$ only through $A^*$, we have
$\E\{\phi(B)\mid\mathcal F\}=\mu(A^*)$, so the reference conditional-mean
condition holds.

Both maps belong to a separable vector-valued RKHS. The scalar kernel
$k_\calX(a,a')=1+(a-2)(a'-2)$ has feature map $a\mapsto(1,a-2)$, so its RKHS
$\calH_\calX$ is the two-dimensional space of affine functions
$a\mapsto\beta_0+\beta_1(a-2)$. The space
$\calG=\calH_\calX\otimes\calH_\calB$ consists of the maps
$a\mapsto W_0+(a-2)W_1$ with $W_0,W_1\in\calH_\calB$. It is separable
because $\calH_\calX$ is finite-dimensional and $\calH_\calB$, the RKHS of a
continuous kernel on $\R$, is separable. The choices
$(W_0,W_1)=(C,\alpha V)$ and $(W_0,W_1)=(C,V)$ give $\mu$ and $\nu$.

Next we verify Assumption~\ref{ass:age-signal}. For every $e\in\calE$,
the shifted age $A^*+\eps-e=2-e$ lies in $[1,3]$, the support of $A^*$.
For $d\ne0$,
\[
\calD(a,d)=\|\mu(a)-\mu(a+d)\|^2=\|\alpha dV\|^2=\alpha^2d^2\,\frac{1-c}2>0
\]
so the biomarker law changes with age at the single visit.

We now compute the population objective. For a measurable rule $\rho$
with values in $\calE$, the registered age is $2-\rho$. Since
$\mu(2-\rho)=C-\alpha\rho V$, $\nu(2-\rho)=C-\rho V$, and $\phi(B)=C+BV$,
\[
\phi(B)-\mu(2-\rho)=(B+\alpha\rho)V,
\qquad
\phi(B)-\nu(2-\rho)=(B+\rho)V
\]
Hence
\begin{equation}
L(\rho,\mu)=(B+\alpha\rho)^2\,\frac{1-c}2,
\qquad
L(\rho,\nu)=(B+\rho)^2\,\frac{1-c}2
\label{eq:app-obstruction-losses}
\end{equation}
For the reference, $|B|=1$ and $|\rho|\le1$ give
$|B+\alpha\rho|\ge|B|-\alpha|\rho|\ge1-\alpha$, so for every rule $\rho$,
\[
L(\rho,\mu)\ge(1-\alpha)^2\,\frac{1-c}2>0,
\qquad
\calQ^{\rm pop}(\mu,\rho)\ge(1-\alpha)^2\,\frac{1-c}2>0
\]
with equality in the first bound at $\rho=-B$. For the competitor,
$\calQ^{\rm pop}(\nu,\rho)=\{(1-c)/2\}\,\E(B+\rho)^2$, which is zero if and
only if $\rho=-B$ almost surely. The rule $\eta=-B$ is a measurable
function of the history, takes values in $\calE$, and is centered,
because
\[
\E(B)=\E\{2p(A^*)-1\}=\alpha\,\E(A^*-2)=-\alpha\,\E(\eps)=0
\]
It therefore satisfies the population anchor, and
$\calQ^{\rm pop}(\nu,-B)=0$. Its registered age is $2-\eta=2+B$, and
indeed $\nu(2+B)=C+BV=\phi(B)$.

Take the specified class to be the templates $\{\mu,\nu\}$ paired with all
measurable centered rules with values in $\calE$. Every pair with template
$\mu$ has objective at least $(1-\alpha)^2(1-c)/2>0$, and a pair with
template $\nu$ has objective zero only for $\rho=-B$. The unique anchored
minimizer is therefore $(\mu^\circ,\rho^\circ)=(\nu,-B)$, with the rule
unique up to null sets. For every history the profile $e\mapsto L(e,\nu)$,
which is proportional to $(B+e)^2$, is continuous on the compact interval
$\calE$, and for every $e$ it is a measurable function of the history. Hence
Assumption~\ref{ass:template-id} holds. However,
$\nu(a)-\mu(a)=(1-\alpha)(a-2)V\ne0$ for every $a\ne2$, so $\nu\ne\mu$ on
$[1,3]\setminus\{2\}$, a set of full latent-age measure. Thus
$\mu^\circ\ne\mu$, although every candidate registered age lies in the
latent support $[1,3]$.

Finally, the held-out rule registers each history to $\nu$ without the
anchor. By~\eqref{eq:app-obstruction-losses}, the profile $e\mapsto L(e,\nu)$
is proportional to $(B+e)^2$ and has the unique minimizer $e=-B\in\calE$.
Hence $\eta^\circ=\rho^\circ=-B$, and the distinction between the anchored
training rule and the held-out rule does not remove the counterexample.
The rule that registers each history to the latent reference $\mu$ is also
$-B$, because the profile $e\mapsto L(e,\mu)$ is proportional to
$(B+\alpha e)^2$, whose minimum over $\calE$ is attained at $e=-B$ when
$0<\alpha<1$. The example therefore separates the anchored template from
the latent reference, while the two calibrated ages coincide.
\end{proof}

\subsection{Proof of Proposition~\ref{prop:id-risk}}
\label{app:id-risk}
\begin{proof}
Conditional laws given $\Psi_{ij}$ are determined only up to null sets of
states. The conditional independence and positivity conditions therefore
hold for almost every value of the calibrated state in the evaluation
region, and the identification below holds for each such value, that is,
almost surely. Fix such a value $\psi$ and
write $P_\psi=\Pp(\cdot\mid\Psi_{ij}=\psi,R_{ij}=1)$ for a regular version of
the conditional law. On the risk set, \eqref{eq:residual-invariance} gives
$U_{ij}=\min(D^*_{ij},G^*_{ij})$ and
$\Delta_{ij}=\one\{D^*_{ij}\le G^*_{ij}\}$. Both latent residual times are
positive. Indeed, $Y_i>\mathfrak t_j$ implies $T_i>\mathfrak t_j$ and
$C_i>\mathfrak t_j$, and \eqref{eq:common-shift} gives
$D^*_{ij}=T_i-\mathfrak t_j$ and $G^*_{ij}=C_i-\mathfrak t_j$. For
$s\in(0,\tau]$ define the at-risk and event-subdistribution functions
\[
\pi_\psi(s)=P_\psi(U_{ij}\ge s),\qquad
F_{1,\psi}(s)=P_\psi(U_{ij}\le s,\ \Delta_{ij}=1)
\]
They are determined by the joint law of $(U_{ij},\Delta_{ij},\Psi_{ij})$ in
the risk set, that is, by the observed residual data together with the
specified state. When the state is a functional of the observed law, as
$\Psi_{ij}^\circ$ is by Proposition~\ref{prop:id-calibrated-state}, this
joint law is a functional of the observed law.

Conditional independence of $D^*_{ij}$ and $G^*_{ij}$ under $P_\psi$ gives
\[
\pi_\psi(s)=P_\psi(D^*_{ij}\ge s)\,P_\psi(G^*_{ij}\ge s),
\qquad
F_{1,\psi}(t)=\int_{(0,t]}P_\psi(G^*_{ij}\ge s)\,P_\psi(D^*_{ij}\in\dd s)
\]
where the second identity integrates the probability of
$\{D^*_{ij}\in\dd s,\ G^*_{ij}\ge s\}$ over $s\le t$. By the positivity
assumption, $P_\psi(G^*_{ij}\ge s)\ge P_\psi(G^*_{ij}\ge\tau)>0$ for $s\le\tau$.

Suppose first that $\pi_\psi(u)>0$. Since $\pi_\psi$ is nonincreasing,
$\pi_\psi(s)>0$ and hence $P_\psi(D^*_{ij}\ge s)>0$ for all $s\le u$.
Dividing the two displays gives, as measures on $(0,u]$,
\[
\frac{F_{1,\psi}(\dd s)}{\pi_\psi(s)}
=\frac{P_\psi(G^*_{ij}\ge s)\,P_\psi(D^*_{ij}\in\dd s)}
{P_\psi(D^*_{ij}\ge s)\,P_\psi(G^*_{ij}\ge s)}
=\frac{P_\psi(D^*_{ij}\in\dd s)}{P_\psi(D^*_{ij}\ge s)}
=\Lambda^*_\psi(\dd s)
\]
where $\Lambda^*_\psi$ is the cumulative hazard of $D^*_{ij}$ under $P_\psi$.
Thus $\Lambda^*_\psi(t)=\int_{(0,t]}F_{1,\psi}(\dd s)/\pi_\psi(s)$, for
$t\le u$, is a functional of the observed law. A survival function is the
product integral of its cumulative hazard, so
\[
\calS_j(u\mid\psi)=P_\psi(D^*_{ij}>u)
=\prod_{s\in(0,u]}\bigl\{1-\Lambda^*_\psi(\dd s)\bigr\}
\]
is identified. Suppose next that $\pi_\psi(u)=0$. Since
$P_\psi(G^*_{ij}\ge u)>0$, the factorization of $\pi_\psi$ forces
$P_\psi(D^*_{ij}\ge u)=0$, and then
$\calS_j(u\mid\psi)\le P_\psi(D^*_{ij}\ge u)=0$, which is again determined
by the observed law. In both cases $\calS_j(u\mid\psi)$, and hence
$\Theta_j(u\mid\psi)=1-\calS_j(u\mid\psi)$, is identified for
$0\le u\le\tau$.
\end{proof}

\subsection{Proofs for the information gap and the Gaussian example}
\label{app:information-gap}
This subsection proves the identities and bounds of
Sections~\ref{sec:information-gap} and~\ref{sec:clock-moments}. All
expectations are under $P_j$. Write
\[
\Theta^*=\Theta_j^*(u\mid\mathfrak t^*_{ij},\widebar H_{ij}),\qquad
\Theta^\circ=\Theta_j^\circ(u\mid\widetilde A^\circ_{ij},\widebar H_{ij}),\qquad
\widehat\Theta=\widehat\Theta_j(u\mid\widehat\Psi_{ij})
\]
and let $\mathbb D_n$ denote the training sample, which is independent of
the held-out subject's $(\widebar H_{ij},\eps_i,D^*_{ij})$. All three risks
take values in $[0,1]$.

The identity~\eqref{eq:information-targets} follows from the tower
property. Because $\widetilde A^\circ_{ij}$ is a measurable function of
$\widebar H_{ij}$, by Assumption~\ref{ass:template-id} and
Lemma~\ref{lem:app-argmin-measurable}, the sigma-fields generated by
$(\widetilde A^\circ_{ij},\widebar H_{ij})$ and by $\widebar H_{ij}$ coincide,
so $\Theta^\circ=\Pp(D^*_{ij}\le u\mid\widebar H_{ij},R_{ij}=1)$.
Conditioning first on the larger sigma-field generated by
$(\mathfrak t^*_{ij},\widebar H_{ij})$ gives
\[
\Theta^\circ
=\E\bigl\{\Pp(D^*_{ij}\le u\mid\mathfrak t^*_{ij},\widebar H_{ij},R_{ij}=1)
\bigm|\widebar H_{ij}\bigr\}
=\E(\Theta^*\mid\widebar H_{ij})
\]

For~\eqref{eq:prediction-information-decomposition}, expand
\[
(\widehat\Theta-\Theta^*)^2
=(\widehat\Theta-\Theta^\circ)^2
+2(\widehat\Theta-\Theta^\circ)(\Theta^\circ-\Theta^*)
+(\Theta^\circ-\Theta^*)^2
\]
The factor $\widehat\Theta-\Theta^\circ$ is a function of
$(\widebar H_{ij},\mathbb D_n)$. Because $\mathbb D_n$ is independent of
$(\widebar H_{ij},\eps_i)$, we have
$\E(\Theta^*\mid\widebar H_{ij},\mathbb D_n)=\E(\Theta^*\mid\widebar H_{ij})=\Theta^\circ$.
Conditioning the cross term on $(\widebar H_{ij},\mathbb D_n)$ therefore
gives
\[
\E\{(\widehat\Theta-\Theta^\circ)(\Theta^\circ-\Theta^*)\}
=\E\bigl\{(\widehat\Theta-\Theta^\circ)\,
\E(\Theta^\circ-\Theta^*\mid\widebar H_{ij},\mathbb D_n)\bigr\}=0
\]
The last term of the expansion has expectation
$\E[\E\{(\Theta^*-\E(\Theta^*\mid\widebar H_{ij}))^2\mid\widebar H_{ij}\}]
=\E\{\Var_j(\Theta^*\mid\widebar H_{ij})\}=\mathcal V_j(u)$. Taking
expectations of the expansion
gives~\eqref{eq:prediction-information-decomposition}. All terms are
integrable because the risks lie in $[0,1]$.

The Brier interpretation follows from the same calculation. Without
censoring, the indicator $Y_u=\one\{D^*_{ij}\le u\}$ satisfies
$\E(Y_u\mid\mathfrak t^*_{ij},\widebar H_{ij})=\Theta^*$ and
$\E(Y_u\mid\widebar H_{ij})=\Theta^\circ$. For any $\widebar H_{ij}$-measurable
prediction $p$, the argument above gives
$\E(Y_u-p)^2=\E(Y_u-\Theta^\circ)^2+\E(\Theta^\circ-p)^2$. The smallest Brier
score based on the observed history is therefore
$\E(Y_u-\Theta^\circ)^2=\E\{\Theta^\circ(1-\Theta^\circ)\}$, where we used
$Y_u^2=Y_u$. In the same way, the smallest Brier score based on
$(\mathfrak t^*_{ij},\widebar H_{ij})$ is $\E\{\Theta^*(1-\Theta^*)\}$. Since
$\E(\Theta^*)=\E(\Theta^\circ)$, their difference is
\[
\E\{\Theta^\circ(1-\Theta^\circ)\}-\E\{\Theta^*(1-\Theta^*)\}
=\E\{(\Theta^*)^2\}-\E\{(\Theta^\circ)^2\}
=\E\{\Var_j(\Theta^*\mid\widebar H_{ij})\}=\mathcal V_j(u)
\]

The offset identities follow in the same way. Let
$m(\widebar H_{ij})=\E(\eps_i\mid\widebar H_{ij})$, which exists because
$\E(\eps_i^2)<\infty$. The fitted shift takes values in the compact
interval $\calE$ and is a function of $(\widebar H_{ij},\mathbb D_n)$.
Replacing $\Theta^*$, $\Theta^\circ$, and $\widehat\Theta$ above by $\eps_i$,
$m(\widebar H_{ij})$, and $\widehat\eta_j(\widebar H_{ij})$
gives~\eqref{eq:clock-projection}. If
$\widehat\eta_j(\widebar H_{ij})\to\eta_j^\circ(\widebar H_{ij})$ in $L^2$, the
triangle inequality in $L^2$ gives
\[
\Bigl|\bigl\|\widehat\eta_j(\widebar H_{ij})-m(\widebar H_{ij})\bigr\|_{L^2}
-\bigl\|\eta_j^\circ(\widebar H_{ij})-m(\widebar H_{ij})\bigr\|_{L^2}\Bigr|
\le\bigl\|\widehat\eta_j(\widebar H_{ij})-\eta_j^\circ(\widebar H_{ij})\bigr\|_{L^2}
\to0
\]
so the first term of~\eqref{eq:clock-projection} converges to the first
term of~\eqref{eq:clock-floor}, while the second term does not depend on
the fitted shift.

\begin{proof}[Proof of~\eqref{eq:risk-clock-bound} and of the matching lower bound]
Fix a version $f(a,\bar h)=\Theta_j^*(u\mid a,\bar h)$ that is
$L_u$-Lipschitz in $a$. Construct $\eps_i'$ so that
$(\eps_i',\widebar H_{ij})$ has the same joint law as $(\eps_i,\widebar H_{ij})$
and $\eps_i$ and $\eps_i'$ are conditionally independent given
$\widebar H_{ij}$, for example by drawing $\eps_i'$ from the conditional law
of $\eps_i$ given $\widebar H_{ij}$. Write $T=\mathfrak t_j-\eps_i$,
$T'=\mathfrak t_j-\eps_i'$, $\Theta^*=f(T,\widebar H_{ij})$, and
$\Theta'=f(T',\widebar H_{ij})$. Given $\widebar H_{ij}$, the variables
$\Theta^*$ and $\Theta'$ are independent and identically distributed, so
\[
\E\{(\Theta^*-\Theta')^2\mid\widebar H_{ij}\}
=2\E\{(\Theta^*)^2\mid\widebar H_{ij}\}
-2\E(\Theta^*\mid\widebar H_{ij})\,\E(\Theta'\mid\widebar H_{ij})
=2\Var_j(\Theta^*\mid\widebar H_{ij})
\]
A conditional variance is thus half the expected squared difference of
two conditionally independent copies. The same identity holds with
$(\eps_i,\eps_i')$ in place of $(\Theta^*,\Theta')$. The Lipschitz condition
gives $(\Theta^*-\Theta')^2\le L_u^2(T-T')^2=L_u^2(\eps_i-\eps_i')^2$.
Therefore
\[
\Var_j(\Theta^*\mid\widebar H_{ij})
=\tfrac12\E\{(\Theta^*-\Theta')^2\mid\widebar H_{ij}\}
\le\tfrac12L_u^2\,\E\{(\eps_i-\eps_i')^2\mid\widebar H_{ij}\}
=L_u^2\Var_j(\eps_i\mid\widebar H_{ij})
\]
Taking expectations over $\widebar H_{ij}$ gives the first inequality
in~\eqref{eq:risk-clock-bound}. The law of total variance,
$\Var_j(\eps_i)=\E\{\Var_j(\eps_i\mid\widebar H_{ij})\}
+\Var_j\{\E(\eps_i\mid\widebar H_{ij})\}$, gives the second. For the lower
bound, suppose that $a\mapsto f(a,\widebar H_{ij})$ is monotone and
differentiable with $|\partial_af|\ge c_u$ between $T$ and $T'$. The mean
value theorem gives
$|\Theta^*-\Theta'|=|\partial_af(\bar a,\widebar H_{ij})|\,|T-T'|
\ge c_u|\eps_i-\eps_i'|$ for some $\bar a$ between $T$ and $T'$, and the
same steps with the inequality reversed give
$\mathcal V_j(u)\ge c_u^2\E\{\Var_j(\eps_i\mid\widebar H_{ij})\}$.
\end{proof}

The invariance under history-measurable translations is immediate. For a
measurable function $c$, the pairs $(\widebar H_{ij},\eps_i)$ and
$(\widebar H_{ij},\eps_i+c(\widebar H_{ij}))$ are measurable functions of each
other, so they generate the same sigma-field. Adding the
$\widebar H_{ij}$-measurable term $c(\widebar H_{ij})$ shifts the conditional
mean by the same amount, so
$\Var_j\{\eps_i+c(\widebar H_{ij})\mid\widebar H_{ij}\}
=\Var_j(\eps_i\mid\widebar H_{ij})$.

For the moment expansion~\eqref{eq:residual-moment-expansion}, write
$a_0=\widetilde A^\circ_{ij}$, $\delta=\delta^\circ_{ij}$, and
$f(a)=\Theta_j^*(u\mid a,\widebar H_{ij})$. Since
\[
\mathfrak t^*_{ij}=\mathfrak t_j-\eps_i
=\{\mathfrak t_j-\eta_j^\circ(\widebar H_{ij})\}
-\{\eps_i-\eta_j^\circ(\widebar H_{ij})\}
=a_0-\delta
\]
Taylor's theorem with integral remainder gives
\[
f(a_0-\delta)=f(a_0)-f'(a_0)\delta+\tfrac12f''(a_0)\delta^2+R,\qquad
R=-\delta^3\int_0^1\frac{(1-s)^2}{2}f'''(a_0-s\delta)\,\dd s
\]
and $|R|\le M_{3,u}|\delta|^3\int_0^1(1-s)^2/2\,\dd s=M_{3,u}|\delta|^3/6$.
The point $a_0$ and the coefficients $f(a_0)$, $f'(a_0)$, and $f''(a_0)$
are $\widebar H_{ij}$-measurable, and $|\delta|$, $\delta^2$, and
$|\delta|^3$ are integrable because $\E|\delta|^3<\infty$. Taking
conditional expectations given $\widebar H_{ij}$, and
using~\eqref{eq:information-targets}, which states that
$\E\{f(a_0-\delta)\mid\widebar H_{ij}\}=\Theta^\circ$, gives
\[
\Theta^\circ-f(a_0)
=-f'(a_0)\,\E(\delta\mid\widebar H_{ij})
+\tfrac12f''(a_0)\,\E(\delta^2\mid\widebar H_{ij})+\mathcal E_{3,ij},
\qquad
\mathcal E_{3,ij}=\E(R\mid\widebar H_{ij})
\]
with $|\mathcal E_{3,ij}|\le\E(|R|\mid\widebar H_{ij})
\le\tfrac16M_{3,u}\E(|\delta|^3\mid\widebar H_{ij})$. This
is~\eqref{eq:residual-moment-expansion}.

For the nested histories, let $\mathcal H_k=\sigma(\widebar H^{(k)}_{ij})$
and $\mathcal H_\infty=\sigma(\bigcup_k\mathcal H_k)$, and put
$M_k=\E(\eps_i\mid\mathcal H_k)$ for $k\le\infty$. Then
$\E\{\Var_j(\eps_i\mid\mathcal H_k)\}=\E(\eps_i^2)-\E(M_k^2)$. The sequence
$(M_k)$ is a martingale bounded in $L^2$ with orthogonal increments, so
$\E(M_{k+1}^2)=\E(M_k^2)+\E\{(M_{k+1}-M_k)^2\}\ge\E(M_k^2)$. By the $L^2$
martingale convergence theorem, $M_k$ converges in $L^2$, and by L\'evy's
upward theorem its limit is $M_\infty=\E(\eps_i\mid\mathcal H_\infty)$. Hence
$\E(M_k^2)\uparrow\E(M_\infty^2)$, and
$\E\{\Var_j(\eps_i\mid\mathcal H_k)\}\downarrow
\E\{\Var_j(\eps_i\mid\mathcal H_\infty)\}$. The limit is zero if and only if
$\eps_i=M_\infty$ almost surely, that is, if and only if $\eps_i$ is
$\mathcal H_\infty$-measurable up to null sets.

For the Gaussian example of Section~\ref{sec:clock-moments}, write
$K=|\bfK_{ij}|$. Given the fixed design, the information about $\eps_i$
in the history is carried by $\mathbf B=(B_{ik})_{k\in\bfK_{ij}}$, after
subtraction of the known design terms. Bayes' theorem gives
\[
p(\eps\mid\mathbf B)\propto
\exp\Bigl\{-\frac{(\eps-m_R)^2}{2v_R}\Bigr\}
\prod_{k\in\bfK_{ij}}\exp\Bigl\{-\frac{(B_{ik}-\vartheta\eps)^2}{2\sigma^2}\Bigr\}
\]
Collecting the terms in $\eps$, the exponent equals
\[
-\frac12\Bigl(\frac1{v_R}+\frac{K\vartheta^2}{\sigma^2}\Bigr)\eps^2
+\Bigl(\frac{m_R}{v_R}+\frac{\vartheta}{\sigma^2}\sum_{k\in\bfK_{ij}}B_{ik}\Bigr)\eps
+\text{const}
\]
where the constant does not involve $\eps$. A density proportional to the
exponential of such a quadratic is normal, with variance equal to the
reciprocal of the coefficient of $-\eps^2/2$. Hence
$\Var_j(\eps_i\mid\widebar H_{ij})=(v_R^{-1}+K\vartheta^2/\sigma^2)^{-1}$.
This value does not depend on $\mathbf B$, so its expectation is the same
number, which is~\eqref{eq:gaussian-clock-information}.
By~\eqref{eq:risk-clock-bound},
$\mathcal V_j(u)\le L_u^2(v_R^{-1}+K\vartheta^2/\sigma^2)^{-1}$. The right
side is at most $\varsigma^2$ if and only if
$v_R^{-1}+K\vartheta^2/\sigma^2\ge L_u^2/\varsigma^2$, that is, if and only
if $K\ge(\sigma^2/\vartheta^2)(L_u^2/\varsigma^2-v_R^{-1})$. When the bracket
is negative, every $K$ satisfies the inequality, which explains the
positive part in the stated visit condition.

For equicorrelated errors, $\boldsymbol\zeta=(\zeta_{ik})_k\sim
N(\mathbf 0,\sigma^2\Sigma_\rho)$ with
$\Sigma_\rho=(1-\rho)\mathbf I+\rho\mathbf 1\mathbf 1^\top$. This matrix is
positive definite for $\rho\in(0,1)$ because its eigenvalues are $1-\rho$
and $1+(K-1)\rho$. The likelihood exponent is
$-(\mathbf B-\vartheta\eps\mathbf 1)^\top\Sigma_\rho^{-1}
(\mathbf B-\vartheta\eps\mathbf 1)/(2\sigma^2)$, whose coefficient of
$-\eps^2/2$ is $\vartheta^2\mathbf 1^\top\Sigma_\rho^{-1}\mathbf 1/\sigma^2$.
Since $\Sigma_\rho\mathbf 1=\{1+(K-1)\rho\}\mathbf 1$, we have
$\Sigma_\rho^{-1}\mathbf 1=\mathbf 1/\{1+(K-1)\rho\}$ and
$\mathbf 1^\top\Sigma_\rho^{-1}\mathbf 1=K/\{1+(K-1)\rho\}$. The posterior
variance is therefore given by~\eqref{eq:gaussian-clock-information} with
$K$ replaced by $K/\{1+(K-1)\rho\}$. As $K\to\infty$ this ratio increases
to $1/\rho$, so the posterior variance decreases to
$\{v_R^{-1}+\vartheta^2/(\sigma^2\rho)\}^{-1}>0$.

Finally, the two-point example shows that the mean and variance of the
offset do not determine the offset uncertainty
$\E\{\Var_j(\eps_i\mid\widebar H_{ij})\}$, which multiplies $L_u^2$
in~\eqref{eq:risk-clock-bound}. It compares two priors with
mean zero and variance one under the observation $Y=\eps+\zeta$, where
$\zeta\sim N(0,1/4)$ is independent of $\eps$. For $\eps\sim N(0,1)$, the
Gaussian calculation with $K=1$, $\vartheta=1$, $\sigma^2=1/4$, and $v_R=1$
gives the Bayes mean squared error $(1+4)^{-1}=0.2$. For
$\Pp(\eps=1)=\Pp(\eps=-1)=1/2$, Bayes' theorem gives
\[
\Pp(\eps=1\mid Y)
=\frac{\exp\{-2(Y-1)^2\}}{\exp\{-2(Y-1)^2\}+\exp\{-2(Y+1)^2\}}
=\frac1{1+\exp(-8Y)}
\]
because $2(Y+1)^2-2(Y-1)^2=8Y$. The posterior mean is
$2\Pp(\eps=1\mid Y)-1=\{1-\exp(-8Y)\}/\{1+\exp(-8Y)\}=\tanh(4Y)$, and since
$\eps^2=1$ the posterior variance is $1-\tanh^2(4Y)$. The Bayes mean
squared error is $\E\{1-\tanh^2(4Y)\}$, where $Y$ has density
$\{\varphi_{1/2}(y-1)+\varphi_{1/2}(y+1)\}/2$ and $\varphi_{1/2}$ is the
$N(0,1/4)$ density. Numerical integration gives $0.0686$, about one third
of the Gaussian value. If the latent risk is affine in age, with slope
$c_1$, on the support of the latent landmark age, then
$\Var_j(\Theta^*\mid\widebar H_{ij})=c_1^2\Var_j(\eps_i\mid\widebar H_{ij})$, so
the information gap is $c_1^2$ times the offset uncertainty. For the
two-point prior such a risk with values in $[0,1]$ exists whenever
$|c_1|\le1/2$, and its information gap is $0.0686\,c_1^2$.

\subsection{Proof of Theorem~\ref{thm:finite-clock}}
\label{app:finite-clock}
Throughout this subsection we condition on $\mathcal F_i$. We use the
notation $\mu_k$, $\mu_{k,e}$, and $\xi_k$ of
Appendix~\ref{app:clock-geometry}, and write
\[
\mu_{k,e}'=\partial_a\mu_j(A_{ik}-e,Z_{ij}),\qquad
\widehat\mu_{k,e}=\widehat\mu(A_{ik}-e,Z_{ij}),\qquad
\widehat\mu_{k,e}'=\partial_a\widehat\mu(A_{ik}-e,Z_{ij})
\]
We abbreviate $L(e)=L_{ij}(e,\mu_j)$ and
$\widehat L(e)=\widehat L_{ij}(e)=L_{ij}(e,\widehat\mu)$. The bounds
$\|\phi(B_{ik})\|\le M_0$ and $\|\mu_j\|\le M_0$ give $\|\xi_k\|\le2M_0$ and
$\|\phi(B_{ik})-\mu_{k,e}\|\le2M_0$. Since
$\frac{\dd}{\dd e}\mu_j(A_{ik}-e,Z_{ij})=-\mu_{k,e}'$, the product rule gives
the profile derivatives
\begin{equation}
L'(e)=2\sum_{k\in\bfK_{ij}}q_{ijk}
\langle\phi(B_{ik})-\mu_{k,e},\,\mu_{k,e}'\rangle,
\qquad
\widehat L'(e)=2\sum_{k\in\bfK_{ij}}q_{ijk}
\langle\phi(B_{ik})-\widehat\mu_{k,e},\,\widehat\mu_{k,e}'\rangle
\label{eq:app-profile-scores}
\end{equation}

\begin{proof}[Proof of Theorem~\ref{thm:finite-clock}]
The proof has four steps. The first bounds the noise part of the score
uniformly over $\calE$, the second bounds the template part, the third
localizes the computed shift, and the fourth converts curvature into the
two rates.

Subtracting the derivative~\eqref{eq:app-C-derivative} of the expected
profile from $L'(e)$, and using
$\phi(B_{ik})-\mu_{k,e}-(\mu_k-\mu_{k,e})=\xi_k$, gives the score
difference
\[
S_i(e)=L'(e)-C_i'(e)
=2\sum_{k\in\bfK_{ij}}q_{ijk}\langle\xi_k,\,\mu_{k,e}'\rangle
\]
Fix an $\mathcal F_i$-measurable point $e\in\calE$ and put
$v_k=\mu_{k,e}'/M_1$. Then $\|v_k\|\le1$, each $v_k$ is
$\mathcal F_i$-measurable, and $S_i(e)=2M_1W$ with
$W=\sum_kq_{ijk}\langle\xi_k,v_k\rangle$. For $t>0$ and $\lambda>0$, Markov's
inequality and~\eqref{eq:effective-history} give
\[
\Pp(W>t\mid\mathcal F_i)
\le e^{-\lambda t}\,\E(e^{\lambda W}\mid\mathcal F_i)
\le\exp\Bigl(-\lambda t+\frac{\lambda^2\sigma_B^2}{2K_{ij}^{\rm eff}}\Bigr)
\]
The choice $\lambda=tK_{ij}^{\rm eff}/\sigma_B^2$ minimizes the exponent and
gives the bound $\exp\{-K_{ij}^{\rm eff}t^2/(2\sigma_B^2)\}$. The same bound
holds for $-W$, because~\eqref{eq:effective-history} also holds for
negative $\lambda$. With $t=x/(2M_1)$,
\[
\Pp\{|S_i(e)|>x\mid\mathcal F_i\}
\le2\exp\Bigl\{-\frac{K_{ij}^{\rm eff}x^2}{8\sigma_B^2M_1^2}\Bigr\}
\]
A union bound over the $K_h$ points of the net $\mathcal N_h\subset\calE$
gives
$\Pp\{\max_{e\in\mathcal N_h}|S_i(e)|>x\mid\mathcal F_i\}
\le2K_h\exp\{-K_{ij}^{\rm eff}x^2/(8\sigma_B^2M_1^2)\}$. Setting the right
side equal to $\delta_S$ and solving for $x$ shows that, outside an event
of conditional probability at most $\delta_S$,
\[
\max_{e\in\mathcal N_h}|S_i(e)|\le\mathsf B_{ij}^{\rm noise},
\qquad
\mathsf B_{ij}^{\rm noise}
=2\sigma_BM_1\sqrt{\frac{2\log(2K_h/\delta_S)}{K_{ij}^{\rm eff}}}
\]
To pass from the net to all of $\calE$, note that for $e,e'\in\calE$ the
Cauchy--Schwarz inequality, the bound $\|\xi_k\|\le2M_0$,
and~\eqref{eq:app-mean-value} applied to $\partial_a\mu_j$ give
\[
|S_i(e)-S_i(e')|
=2\Bigl|\sum_kq_{ijk}\langle\xi_k,\,\mu_{k,e}'-\mu_{k,e'}'\rangle\Bigr|
\le2\sum_kq_{ijk}\cdot2M_0\cdot M_2|e-e'|=4M_0M_2|e-e'|
\]
Every $e\in\calE$ lies within $h$ of some $e'\in\mathcal N_h$, so on the
same event
\begin{equation}
\sup_{e\in\calE}|S_i(e)|\le\mathsf B_{ij}^{\rm noise}+4M_0M_2h=\mathsf B_{ij}
\label{eq:app-noise-score}
\end{equation}

The second step bounds the template part of the score. For each visit,
adding and subtracting
$\langle\phi(B_{ik})-\mu_{k,e},\widehat\mu_{k,e}'\rangle$ gives
\[
\begin{aligned}
&\langle\phi(B_{ik})-\widehat\mu_{k,e},\,\widehat\mu_{k,e}'\rangle
-\langle\phi(B_{ik})-\mu_{k,e},\,\mu_{k,e}'\rangle\\
&\qquad=\langle\phi(B_{ik})-\mu_{k,e},\,\widehat\mu_{k,e}'-\mu_{k,e}'\rangle
-\langle\widehat\mu_{k,e}-\mu_{k,e},\,\widehat\mu_{k,e}'\rangle
\end{aligned}
\]
On the template event~\eqref{eq:finite-template-event},
$\|\widehat\mu_{k,e}-\mu_{k,e}\|\le a_{0,j}$,
$\|\widehat\mu_{k,e}'-\mu_{k,e}'\|\le a_{1,j}$, and
$\|\widehat\mu_{k,e}'\|\le\|\mu_{k,e}'\|+a_{1,j}\le M_1+a_{1,j}$. With
$\|\phi(B_{ik})-\mu_{k,e}\|\le2M_0$ and the Cauchy--Schwarz inequality,
\eqref{eq:app-profile-scores} gives
\[
\begin{aligned}
\sup_{e\in\calE}|\widehat L'(e)-L'(e)|
&\le2\sum_kq_{ijk}\bigl\{2M_0a_{1,j}+a_{0,j}(M_1+a_{1,j})\bigr\}\\
&=4M_0a_{1,j}+2a_{0,j}(M_1+a_{1,j})=\mathsf A_j
\end{aligned}
\]
The template event has conditional probability at least $1-\delta_T$, and
the noise event in~\eqref{eq:app-noise-score} has conditional probability
at least $1-\delta_S$. By the union bound applied to their complements,
both hold with conditional probability at least $1-\delta_T-\delta_S$. On
their intersection, the triangle inequality gives
\begin{equation}
\sup_{e\in\calE}|\widehat L'(e)-C_i'(e)|
\le\sup_{e\in\calE}|\widehat L'(e)-L'(e)|+\sup_{e\in\calE}|S_i(e)|
\le\mathsf A_j+\mathsf B_{ij}=\mathsf E_{ij}
\label{eq:uniform-score-event}
\end{equation}
No independence between the template event and the noise event is
needed. All remaining statements are deterministic consequences
of~\eqref{eq:uniform-score-event}.

The third step localizes the computed shift. The fitted profile is
continuously differentiable because the fitted KME is, and $C_i$ is twice
continuously differentiable. For $e\in\calE$, the fundamental theorem of
calculus on the interval between $\eps_i$ and $e$,
together with~\eqref{eq:uniform-score-event}, gives
\begin{equation}
\Bigl|\{\widehat L(e)-\widehat L(\eps_i)\}-\{C_i(e)-C_i(\eps_i)\}\Bigr|
=\Bigl|\int_{\eps_i}^{e}\{\widehat L'(s)-C_i'(s)\}\,\dd s\Bigr|
\le\mathsf E_{ij}|e-\eps_i|
\label{eq:app-integrated-score}
\end{equation}
Because $\eps_i\in\calE$, the optimization guarantee gives
$\widehat L(\widehat\eta)\le\inf_{e\in\calE}\widehat L(e)+\nu_{\rm opt}
\le\widehat L(\eps_i)+\nu_{\rm opt}$. We combine this
with~\eqref{eq:app-integrated-score} at $e=\widehat\eta$ and use
$|\widehat\eta-\eps_i|\le\ell_\calE$, which holds because both points lie in
$\calE$. This gives
\begin{equation}
\begin{aligned}
C_i(\widehat\eta)-C_i(\eps_i)
&\le\widehat L(\widehat\eta)-\widehat L(\eps_i)+\mathsf E_{ij}|\widehat\eta-\eps_i|\\
&\le\nu_{\rm opt}+\mathsf E_{ij}|\widehat\eta-\eps_i|
\le\nu_{\rm opt}+\ell_\calE\mathsf E_{ij}
\end{aligned}
\label{eq:app-excess-expected}
\end{equation}
If $|\widehat\eta-\eps_i|\ge r$, the definition~\eqref{eq:temporal-separation}
gives $C_i(\widehat\eta)-C_i(\eps_i)\ge\Lambda_i(r)
>\ell_\calE\mathsf E_{ij}+\nu_{\rm opt}$, which
contradicts~\eqref{eq:app-excess-expected}. Hence $|\widehat\eta-\eps_i|<r$.

The fourth step uses the curvature on the neighborhood
$I_r=\{e\in\calE:|e-\eps_i|\le r\}$, an interval that contains $\eps_i$
and, by the third step, $\widehat\eta$. By~\eqref{eq:app-first-order},
$C_i'(\eps_i)=0$, so
\[
C_i'(\widehat\eta)=\int_{\eps_i}^{\widehat\eta}C_i''(s)\,\dd s
\]
Since $C_i''\ge\kappa$ on $I_r$, this integral has the sign of
$\widehat\eta-\eps_i$ and magnitude at least $\kappa|\widehat\eta-\eps_i|$.
For part~(i), the triangle inequality,~\eqref{eq:uniform-score-event}, and
the gradient-residual guarantee give
\[
\kappa|\widehat\eta-\eps_i|\le|C_i'(\widehat\eta)|
\le|C_i'(\widehat\eta)-\widehat L'(\widehat\eta)|+|\widehat L'(\widehat\eta)|
\le\mathsf E_{ij}+\tau_{\rm opt}
\]
and dividing by $\kappa$ gives the bound in~(i). For part~(ii), Taylor's
theorem with integral remainder and $C_i'(\eps_i)=0$ give
\[
C_i(\widehat\eta)-C_i(\eps_i)
=\int_{\eps_i}^{\widehat\eta}(\widehat\eta-s)\,C_i''(s)\,\dd s
\ge\frac\kappa2(\widehat\eta-\eps_i)^2
\]
Combining this with the middle inequality in~\eqref{eq:app-excess-expected}
and writing $t=|\widehat\eta-\eps_i|$ yields
$\frac\kappa2t^2-\mathsf E_{ij}t-\nu_{\rm opt}\le0$. The quadratic on the left
has the roots
$\{\mathsf E_{ij}\pm(\mathsf E_{ij}^2+2\kappa\nu_{\rm opt})^{1/2}\}/\kappa$, and
it is nonpositive only between them. Since $t\ge0$,
\[
|\widehat\eta-\eps_i|
\le\frac{\mathsf E_{ij}+\sqrt{\mathsf E_{ij}^2+2\kappa\nu_{\rm opt}}}{\kappa}
\]
which is the bound in~(ii).
\end{proof}
\subsection{Proof of Corollary~\ref{cor:clock-consistency}}
\begin{proof}
Fix the radius $r$ and constants $\underline\Lambda>0$ and
$\underline\kappa>0$ such that, with probability tending to one,
$\Lambda_i(r)\ge\underline\Lambda$ and $C_i''\ge\underline\kappa$ on
$\{e\in\calE:|e-\eps_i|\le r\}$. Let $S_n$ denote this event. Because
$M_0$, $M_1$, $M_2$, and $\sigma_B$ are bounded and $a_{0,j},a_{1,j}\to0$,
the template budget satisfies $\mathsf A_j\to0$. Because
$\log(2K_h/\delta_S)/K_{ij}^{\rm eff}\to0$ and $h\to0$, the noise budget
satisfies $\mathsf B_{ij}\to0$. Hence $\mathsf E_{ij}\to0$, and since
$\ell_\calE$ is bounded and $\nu_{\rm opt}\to0$, also
$\ell_\calE\mathsf E_{ij}+\nu_{\rm opt}\to0$. If these limits hold in
probability rather than deterministically, the conclusions below hold in
the same way.

Let $G_n$ be the event of Theorem~\ref{thm:finite-clock}. Averaging its
conditional probability bound over $\mathcal F_i$ gives
$\Pp(G_n^c)\le\delta_T+\delta_S$. On
$G_n\cap S_n\cap\{\ell_\calE\mathsf E_{ij}+\nu_{\rm opt}<\underline\Lambda\}$,
the localization condition of the theorem holds with this $r$, and
part~(ii) applied with $\kappa=\underline\kappa$ gives
\[
|\widehat\eta-\eps_i|\le\beta_n,\qquad
\beta_n=\frac{\mathsf E_{ij}
+\sqrt{\mathsf E_{ij}^2+2\underline\kappa\nu_{\rm opt}}}{\underline\kappa}
\]
For every $t>0$,
\[
\Pp(|\widehat\eta-\eps_i|>t)
\le\delta_T+\delta_S+\Pp(S_n^c)
+\Pp(\ell_\calE\mathsf E_{ij}+\nu_{\rm opt}\ge\underline\Lambda)
+\Pp(\beta_n>t)
\]
Each term tends to zero, the last because $\beta_n\to0$. Hence
$\widehat\eta-\eps_i\to0$ in probability. For the prediction statement,
\eqref{eq:prediction-clock-tolerance} holds on the survival-approximation
event, whose probability is at least $1-\delta_g$. Therefore
$\Pp\{|\widehat p-\Theta_j^*(u\mid\mathfrak t^*_{ij},\widebar H_{ij})|>t\}
\le\delta_g+\Pp(b_j+L_u|\widehat\eta-\eps_i|>t)$. Since $b_j\to0$, $L_u$ is
bounded, and $\widehat\eta-\eps_i\to0$ in probability, the right side tends
to zero.
\end{proof}

The prediction bound~\eqref{eq:prediction-clock-tolerance} follows by
adding and subtracting
$\Theta_j^*(u\mid\mathfrak t_j-\widehat\eta,\widebar H_{ij})$. Since
$\mathfrak t^*_{ij}=\mathfrak t_j-\eps_i$ and both $\mathfrak t_j-\widehat\eta$
and $\mathfrak t^*_{ij}$ lie in $\calA_{ij}$, on the survival-approximation
event
\[
\begin{aligned}
\bigl|\widehat p-\Theta_j^*(u\mid\mathfrak t^*_{ij},\widebar H_{ij})\bigr|
&\le\bigl|\widehat\Theta_j(u\mid\mathfrak t_j-\widehat\eta,\widebar H_{ij})
-\Theta_j^*(u\mid\mathfrak t_j-\widehat\eta,\widebar H_{ij})\bigr|\\
&\quad+\bigl|\Theta_j^*(u\mid\mathfrak t_j-\widehat\eta,\widebar H_{ij})
-\Theta_j^*(u\mid\mathfrak t_j-\eps_i,\widebar H_{ij})\bigr|
\le b_j+L_u|\widehat\eta-\eps_i|
\end{aligned}
\]
Suppose that, for nonrandom constants $b_j$, $L_u$, $\beta$, and $\delta$,
the score, survival, localization, and curvature conditions hold on an
event $\Omega_n$ with $\Pp(\Omega_n^c)\le\delta$, and that the clock-error
bound on $\Omega_n$ is $|\widehat\eta-\eps_i|\le\beta$. Because
predicted and target risks lie in $[0,1]$,
\[
\E\bigl[\{\widehat p-\Theta_j^*(u\mid\mathfrak t^*_{ij},\widebar H_{ij})\}^2\bigr]
\le(b_j+L_u\beta)^2+\delta
\]
which is the mean squared prediction-error bound mentioned in
Section~\ref{sec:finite-history}.

For conditionally independent visits, the concentration
condition~\eqref{eq:effective-history} follows from Hoeffding's lemma. Fix
$\mathcal F_i$-measurable $v_k$ with $\|v_k\|\le1$ and put
$Y_k=\langle\xi_k,v_k\rangle$. Given $\mathcal F_i$, $Y_k$ has mean zero
because $\E(\xi_k\mid\mathcal F_i)=0$, and it equals
$\langle\phi(B_{ik}),v_k\rangle$ minus an $\mathcal F_i$-measurable constant.
Since $|\langle\phi(B_{ik}),v_k\rangle|\le\|\phi(B_{ik})\|\,\|v_k\|\le M_0$,
the variable $Y_k$ takes values in an interval of width at most $2M_0$.
Hoeffding's lemma gives
$\E(e^{sY_k}\mid\mathcal F_i)\le\exp\{s^2(2M_0)^2/8\}=\exp(s^2M_0^2/2)$ for
every real $s$. Conditional independence then gives
\[
\E\Bigl\{\exp\Bigl(\lambda\sum_kq_{ijk}Y_k\Bigr)\Bigm|\mathcal F_i\Bigr\}
=\prod_k\E\{\exp(\lambda q_{ijk}Y_k)\mid\mathcal F_i\}
\le\exp\Bigl(\frac{\lambda^2M_0^2}2\sum_kq_{ijk}^2\Bigr)
\]
which is~\eqref{eq:effective-history} with $\sigma_B=M_0$ and
$K_{ij}^{\rm eff}=(\sum_kq_{ijk}^2)^{-1}$. Equal weights
$q_{ijk}=1/|\bfK_{ij}|$ give $\sum_kq_{ijk}^2=1/|\bfK_{ij}|$ and hence
$K_{ij}^{\rm eff}=|\bfK_{ij}|$. For the equicorrelation proxy
$\Gamma=(1-\rho)\mathbf I+\rho\mathbf 1\mathbf 1^\top$ with equal weights,
$q^\top\Gamma q=|\bfK_{ij}|^{-2}\{(1-\rho)|\bfK_{ij}|+\rho|\bfK_{ij}|^2\}
=\{1+(|\bfK_{ij}|-1)\rho\}/|\bfK_{ij}|$, which gives the stated value of
$K_{ij}^{\rm eff}=(q^\top\Gamma q)^{-1}$.

To obtain~\eqref{eq:required-visits}, recall that
$\mathsf E_{ij}=\mathsf A_j+\mathsf B_{ij}^{\rm noise}+4M_0M_2h$. If $z_*>0$,
the inequality~\eqref{eq:required-visits} is equivalent to
$z_*^2>8\sigma_B^2M_1^2\log(2K_h/\delta_S)/K_{ij}^{\rm eff}
=(\mathsf B_{ij}^{\rm noise})^2$, and hence to $z_*>\mathsf B_{ij}^{\rm noise}$.
Then $\mathsf E_{ij}<\mathsf A_j+z_*+4M_0M_2h$. The first term in the
minimum~\eqref{eq:visit-slack} gives $\mathsf E_{ij}<\kappa d-\tau_{\rm opt}$,
that is, $(\mathsf E_{ij}+\tau_{\rm opt})/\kappa<d$, so part~(i) of
Theorem~\ref{thm:finite-clock} yields $|\widehat\eta-\eps_i|<d$. The second
term gives $\mathsf E_{ij}<\{\Lambda_i(r)-\nu_{\rm opt}\}/\ell_\calE$, that is,
$\Lambda_i(r)>\ell_\calE\mathsf E_{ij}+\nu_{\rm opt}$, which is the
localization condition. Combining $|\widehat\eta-\eps_i|<d$
with~\eqref{eq:prediction-clock-tolerance} gives a prediction error below
$b_j+L_ud=\varsigma$. These probability bounds do not supply template
accuracy or a survival approximation rate.

\begin{acks}[Acknowledgments]
This work used the Delta computing resource at the University of Illinois
Urbana-Champaign through the Advanced Cyberinfrastructure Coordination
Ecosystem: Services \& Support (ACCESS) program, supported by U.S.\
National Science Foundation grants \#2138259, \#2138286, \#2138307,
\#2137603, and \#2138296.
\end{acks}

\begin{supplement}
\makeatletter
\let\stitle@sep\relax
\makeatother
\sdescription{Section~S1 gives the design variables, weights, and anchor.
Section~S2 describes Beran's conditional Kaplan--Meier estimator and its
cross-fitted prediction algorithm. Section~S3 gives the computational
details of the registration fit, including the kernel expansion of the
registration profile and an optimization certificate. Sections~S4 and~S5
give the simulation and MACS protocols with additional results.}
\end{supplement}

\begin{acks}[Statement on AI use]
The authors used Claude \citep{Anthropic2026Claude}, a large language model, for
copyediting, proofreading, and language editing of the manuscript, and to
verify proofs, with selected steps machine-checked in the Lean~4 proof
assistant. Claude was also used to help code, test, and debug the R
implementation of the method. The authors formulated the method, derived
the theoretical results and their proofs, designed the numerical
experiments, and wrote the text of the article.
\end{acks}

\bibliographystyle{imsart-number}
\bibliography{reference}

\end{document}


\begin{frontmatter}
\title{Supplement to ``DReg: Distributional Registration for Dynamic Risk
Prediction with an Unknown Time Origin''}
\runtitle{Supplement to Distributional Registration}
\begin{aug}
\author[A]{\fnms{Mehrdad}~\snm{Mohammadi}\ead[label=e1]{mehrdad3@illinois.edu}\orcid{0000-0001-7057-8850}}
\and
\author[B]{\fnms{Douglas G.}~\snm{Simpson}\ead[label=e2]{dgs@illinois.edu}\orcid{0000-0002-0500-9675}}

\address[A]{Beckman Institute,
University of Illinois Urbana-Champaign\\
\printead[presep={}]{e1}}
\address[B]{Department of Statistics,
University of Illinois Urbana-Champaign\\
\printead[presep={}]{e2}}
\runauthor{M. Mohammadi and D. G. Simpson}
\end{aug}

\end{frontmatter}

\emergencystretch=3em

This supplement accompanies the main paper. Section~\ref{app:design-variables}
gives the design variables, weights, and anchor. Section~\ref{app:beran}
describes Beran's conditional Kaplan--Meier estimator and its cross-fitted
prediction algorithm. Section~\ref{app:computational-details} gives the
computational details of the registration fit, including the kernel
expansion of the registration profile and an optimization certificate.
Sections~\ref{app:simulation-details} and~\ref{app:real-data-details} give
the full simulation and MACS protocols with additional results. References
to sections, equations, theorems, algorithms, and appendices without the
prefix S point to the main paper.

\section{Design Variables, Weights, and Anchor}
\label{app:design-variables}
The invariant design vector
$Z_{ij}=(X_i,\ \{A_{ik}-\mathfrak{t}_j\}_{k\in\bfK_{ij}},\ V_{ij})$ may include
visit-level information such as the measurement device, assay batch,
clinic, or operator, or landmark-level summaries such as the planned visit
schedule. It must not contain the biomarker measurements themselves,
post-landmark information, or any variable whose meaning changes when the
time origin is translated. The weights of~(7) govern the
contribution of each pre-landmark observation to registration. They are a
function of the recorded lag $A_{ik}-\mathfrak{t}_j$, which is unaffected by
the origin offset. The constant choice $w_j\equiv1$ weights every
pre-landmark observation equally and is the natural default when visits are
measured with comparable precision. A $w_j$ that increases in the lag gives
more weight to recent visits, which may help when measurements near the
landmark are more reliable. Setting $w_j$ to zero beyond a chosen lag
truncates the history to a common time window rather than to a common visit
count. Eligibility then additionally requires $W_{ij}>0$, which removes
subjects with no visit in the weighted window from the risk set. Sensitivity to materially different weights is a useful diagnostic.

The candidate set $\calE$ should be the a priori plausible range of
offsets, chosen before outcome evaluation. Too narrow an interval biases
calibration toward boundary solutions, while too wide an interval admits
weakly identified profiles. Applied analyses should report the
distribution of fitted shifts, the frequency of boundary estimates, and
the width of the near-minimizer set in~(18). The
intercept-only anchor $r(X_i)=1$ is appropriate when offsets are mean-zero
within the risk set. A richer basis is suitable when centering is more
credible within baseline strata (for example study site or enrollment
cohort). The anchor basis should contain only pre-landmark baseline
variables.

\section{Beran's Conditional Kaplan--Meier Estimator}
\label{app:beran}

Beran's conditional Kaplan--Meier estimator \citep{Beran1981} is a
nonparametric alternative to the Cox working model of
Section~3.5. It smooths across subjects with similar
features and suits low-dimensional summaries. Choose a
nonredundant finite-dimensional summary $v=g(\psi)$ and a nonnegative
smoothing kernel $\mathsf W^{\mathrm B}_j$ on that summary. For a query state $\psi$,
the training weights are
\[
w^{\mathrm B}_{ij}(\psi)
 =\mathsf W^{\mathrm B}_j\bigl\{g(\widehat\Psi^{\,\mathrm{cf}}_{ij}),\,g(\psi)\bigr\},
 \qquad i\in\calI_j
\]
Let $s_1<\dots<s_M$ be the distinct observed residual event times. The
local product-limit estimator is
\begin{equation}
\widehat\calS_j(u\mid\psi)
 = \prod_{s_m\le u}
   \left[
     1 - \frac{
       \sum_{i\in\calI_j} w^{\mathrm B}_{ij}(\psi)\,
         \one\{U_{ij}=s_m\}\,\Delta_{ij}
     }{
       \sum_{i\in\calI_j} w^{\mathrm B}_{ij}(\psi)\,
         \one\{U_{ij}\ge s_m\}
     }
   \right]
\label{eq:product-limit}
\end{equation}
and the prediction for a new subject takes
$\psi=\widehat\Psi_{\mathrm{new},j}$. The smoothing acts on the chosen
summary, not on a redundant concatenation of the calibrated age and the
full history. Consistency for survival given the summary requires the
usual censoring and regularity conditions. Recovering survival given the
full history requires, in addition, that the summary be sufficient or
approximate it well.

The estimator is defined only where the weighted risk set is nonempty.
For a query $\psi$ with positive total weight, define the empirical
terminal support
\[
\widehat\tau_j(\psi)
=\max\{U_{ij}:i\in\calI_j,\ w^{\mathrm B}_{ij}(\psi)>0\}
\]
The local curve is reported only for $0\le u\le\widehat\tau_j(\psi)$. If
the total weight of the query is zero, no local estimate is reported. For
a supported horizon $\tau\le\widehat\tau_j(\widehat\Psi_{\mathrm{new},j})$,
the restricted mean survival time (RMST) of the residual time is
\begin{equation}
\widehat{\RMST}_j(\tau\mid\widehat\Psi_{\mathrm{new},j})
 = \int_0^\tau \widehat\calS_j(u\mid\widehat\Psi_{\mathrm{new},j})\,du
\label{eq:rmst-estimator}
\end{equation}
and the residual-time quantile at level $\alpha$ is
\begin{equation}
\widehat u_{j\alpha}(\widehat\Psi_{\mathrm{new},j})
 = \inf\bigl\{0\le u\le\widehat\tau_j(\widehat\Psi_{\mathrm{new},j}):\
 1-\widehat\calS_j(u\mid\widehat\Psi_{\mathrm{new},j})\ge\alpha\bigr\}
\label{eq:quantile-estimator}
\end{equation}
If this set is empty, the quantile is set to $+\infty$ and reported as
``not reached within supported follow-up''. The empirical studies do not
compute the RMST or the quantiles.

The software implementation departs from these definitions in two ways,
for numerical stability. It returns the marginal Kaplan--Meier curve,
instead of no estimate, when the total query weight is at most $10^{-10}$
or when no event falls within the requested horizons. It also skips event
updates whose denominators are at most $10^{-10}$ and holds the curve
constant beyond the observed support.

Algorithm~\ref{alg:beran-prediction} gives the cross-fitted prediction
steps with this estimator. Its registration and cross-fitting steps are
those of Algorithm~2, and only the survival step
differs.

\begin{algorithm}[tb]
\footnotesize
\caption{DReg: cross-fitted residual-risk prediction with the Beran estimator}
\label{alg:beran-prediction}
\begin{algorithmic}[1]
\Require Eligible training set $\calI_j$; new-subject history
  $\widebar H_{\mathrm{new},j}$; horizons $\calU$; RMST horizon $\tau$;
  quantile level $\alpha$; finite set $\calT_j$ of candidate tuning values;
  number of folds $F$
\Ensure Residual survival, risks, $\widehat{\RMST}_j$, quantiles,
  alignment diagnostic
\State Select tuning values in $\calT_j$ by training-only validation
\State Partition $\calI_j$ into folds $\calI_j^{(1)},\dots,\calI_j^{(F)}$
\For{$f=1$ to $F$}
  \State Fit $\widehat\mu_j^{(-f)}$ on $\calI_j\setminus\calI_j^{(f)}$
    (Algorithm~1)
  \For{$i\in\calI_j^{(f)}$}
    \State Compute the shift $\widehat\eta_j(\widebar H_{ij};\widehat\mu_j^{(-f)})$
      by~(15)
    \State Set $\widehat\Psi^{\,\mathrm{cf}}_{ij}
      =(\widehat{\widetilde A}{}^{\,\mathrm{cf}}_{ij},\widebar H_{ij})$, where
      $\widehat{\widetilde A}{}^{\,\mathrm{cf}}_{ij}=\mathfrak t_j-\widehat\eta_j(\widebar H_{ij};\widehat\mu_j^{(-f)})$
  \EndFor
\EndFor
\State Fit $\widehat\mu_j$ on all of $\calI_j$
  (Algorithm~1)
\State Compute the shift
  $\widehat\eta_{\mathrm{new},j}=\widehat\eta_j(\widebar H_{\mathrm{new},j};\widehat\mu_j)$
  by~(15)
\State Set $\widehat\Psi_{\mathrm{new},j}
  =(\mathfrak{t}_j-\widehat\eta_{\mathrm{new},j},\widebar H_{\mathrm{new},j})$
\State Weights
  $w^{\mathrm B}_{ij}(\widehat\Psi_{\mathrm{new},j})=\mathsf W^{\mathrm B}_j\{g(\widehat\Psi^{\,\mathrm{cf}}_{ij}),g(\widehat\Psi_{\mathrm{new},j})\}$,
  $i\in\calI_j$
\If{$\sum_{i\in\calI_j}w^{\mathrm B}_{ij}(\widehat\Psi_{\mathrm{new},j})=0$}
  \State \Return no local survival estimate; retain the alignment diagnostic
\EndIf
\State Set $\calU_{\rm sup}=\calU\cap[0,\widehat\tau_j(\widehat\Psi_{\mathrm{new},j})]$
\For{$u\in\calU_{\rm sup}$}
  \State Compute $\widehat\calS_j(u\mid\widehat\Psi_{\mathrm{new},j})$
    by~\eqref{eq:product-limit} and $\widehat\Theta_j=1-\widehat\calS_j$
\EndFor
\State Compute $\widehat{\RMST}_j$ only for supported $\tau$ and report
  $\widehat u_{j\alpha}$ only if its level is attained within support,
  using~\eqref{eq:rmst-estimator}--\eqref{eq:quantile-estimator}; retain
  $e\mapsto\widehat L_{\mathrm{new},j}(e;\widehat\mu_j)$ as the alignment diagnostic
\State \Return $\widehat\calS_j$, $\widehat\Theta_j$, $\widehat{\RMST}_j$,
  $\widehat u_{j\alpha}$, alignment diagnostic
\end{algorithmic}
\end{algorithm}

\section{Computational Details}
\label{app:computational-details}

Because the registration objective is nonconvex, the numerical fit should
be reported with diagnostics: the number of starts, the grid resolution,
iteration counts and caps, stopping tolerances, the spread of attained
objectives across starts, the frequency of boundary shifts, and the anchor
residual after the final update. A small spread across starts does not prove
global optimality, and the near-minimizer width and alignment gap describe
the fitted criterion rather than accuracy for the latent age. Our
implementation enforces the anchor and the candidate interval by projection
and clipping within the alternating updates, followed by a local
refinement, and it does not provide a bound on the optimization error. The
one-dimensional bound in Section~\ref{app:clock-optimization} applies when
its Lipschitz and grid conditions are checked. The simulation
study uses a single start from zero shifts and exact kernel matrices,
and takes the held-out shift as the grid minimizer without refinement
(Section~\ref{app:registration-tuning}), so the diagnostics that
compare starts do not apply to it. For the simulation we
recorded the selected kernel candidate, its split-half reliability, and
the correlation and root mean squared error of the calibrated age
against the latent age.
For MACS we recorded cross-fitted and held-out shifts, fold assignments,
boundary indicators, and alignment gaps.

\subsection{Kernel expansion of the registration profile~(14)}
\label{app:kernel-expansion}
This subsection first derives the template
update~(12)--(13)
from the penalized criterion~(10). It then
expands the held-out profile~(14) in observed kernel
values and differentiates the expansion in the candidate shift.

Fix the training shifts $\mathbf e_j$. Index the training subject-visit
pairs in $\mathcal J_j$ by $\ell=(r,m)$, write $N_j=|\mathcal J_j|$, and put
\[
x_\ell=x_{rm}(e_r)=(A_{rm}-e_r,Z_{rj}),\qquad
\phi_\ell=\phi(B_{rm}),\qquad
D_\ell=q_{rjm},\qquad
\lambda_j=n_j\gamma_j
\]
Let $\mathbf K=\mathbf K_\calX(\mathbf e_j)$, with entries
$K_{\ell\ell'}=k_\calX(x_\ell,x_{\ell'})$, and let $\mathbf D=\mathbf D_j$.
For a real $N_j\times N_j$ matrix $\mathbf M$ and a vector
$\mathbf c=(c_\ell)_{\ell\in\mathcal J_j}$ with entries $c_\ell\in\calH_\calB$,
write $(\mathbf M\mathbf c)_\ell=\sum_{\ell'}M_{\ell\ell'}c_{\ell'}$, and let
$\boldsymbol\Phi=(\phi_\ell)_{\ell\in\mathcal J_j}$.

With the shifts held fixed, the criterion~(10)
becomes
\[
J(\mu)=\frac1{n_j}\sum_{\ell\in\mathcal J_j}D_\ell\,
\|\phi_\ell-\mu(x_\ell)\|^2+\gamma_j\|\mu\|_\calG^2,
\qquad \mu\in\calG
\]
Because $\gamma_j>0$, the function $J$ is continuous, strictly convex, and
coercive on the Hilbert space $\calG$, so it has a unique minimizer. The
reproducing property of the operator-valued kernel
$\mathsf K(x,x')=k_\calX(x,x')I_{\calH_\calB}$ states that
$\mathsf K(\cdot,x)c=k_\calX(\cdot,x)c$ belongs to $\calG$ and that
\begin{equation}
\langle\mu(x),c\rangle=\langle\mu,\,k_\calX(\cdot,x)c\rangle_\calG,
\qquad \mu\in\calG,\ c\in\calH_\calB
\label{eq:app-reproducing}
\end{equation}
Let $\calG_0=\{\sum_{\ell}k_\calX(\cdot,x_\ell)c_\ell:\ c_\ell\in\calH_\calB\}$.
This subspace equals $V\otimes\calH_\calB$, where $V$ is the
finite-dimensional span of the functions $k_\calX(\cdot,x_\ell)$, and it is
therefore closed. Write $\mu=\mu_0+\mu_\perp$ with $\mu_0\in\calG_0$ and
$\mu_\perp$ orthogonal to $\calG_0$. By~\eqref{eq:app-reproducing},
$\langle\mu_\perp(x_\ell),c\rangle
=\langle\mu_\perp,k_\calX(\cdot,x_\ell)c\rangle_\calG=0$ for every
$c\in\calH_\calB$, so $\mu_\perp(x_\ell)=0$ and $\mu(x_\ell)=\mu_0(x_\ell)$
for every $\ell$. The data term of $J$ therefore depends on $\mu$ only
through $\mu_0$, whereas
$\|\mu\|_\calG^2=\|\mu_0\|_\calG^2+\|\mu_\perp\|_\calG^2$. The minimizer
thus has $\mu_\perp=0$, which is the vector-valued representer theorem
\citep{Micchelli2005}.

For $\mu=\sum_{\ell'}k_\calX(\cdot,x_{\ell'})c_{\ell'}\in\calG_0$, evaluation at
a training input and~\eqref{eq:app-reproducing} give
\[
\begin{gathered}
\mu(x_\ell)=\sum_{\ell'}K_{\ell\ell'}c_{\ell'}=(\mathbf K\mathbf c)_\ell\\
\|\mu\|_\calG^2
=\sum_{\ell,\ell'}\bigl\langle k_\calX(\cdot,x_\ell)c_\ell,\,
k_\calX(\cdot,x_{\ell'})c_{\ell'}\bigr\rangle_\calG
=\sum_{\ell,\ell'}K_{\ell\ell'}\langle c_\ell,c_{\ell'}\rangle
\end{gathered}
\]
Hence $J(\mu)=\widetilde J(\mathbf c)$ with
\[
\widetilde J(\mathbf c)
=\frac1{n_j}\sum_{\ell}D_\ell\,\|\phi_\ell-(\mathbf K\mathbf c)_\ell\|^2
+\gamma_j\sum_{\ell,\ell'}K_{\ell\ell'}\langle c_\ell,c_{\ell'}\rangle
\]
The function $\widetilde J$ is a convex quadratic in $\mathbf c$, so every
stationary point minimizes it. For a direction $\mathbf h=(h_\ell)$, the
product rule gives
\[
\frac{\dd}{\dd t}\widetilde J(\mathbf c+t\mathbf h)\Big|_{t=0}
=-\frac2{n_j}\sum_\ell D_\ell
\bigl\langle\phi_\ell-(\mathbf K\mathbf c)_\ell,\,(\mathbf K\mathbf h)_\ell\bigr\rangle
+2\gamma_j\sum_{\ell,\ell'}K_{\ell\ell'}\langle c_\ell,h_{\ell'}\rangle
\]
Because $\mathbf K$ is symmetric,
$\sum_\ell D_\ell\langle g_\ell,(\mathbf K\mathbf h)_\ell\rangle
=\sum_{\ell'}\langle(\mathbf K\mathbf D\mathbf g)_{\ell'},h_{\ell'}\rangle$ for
every vector $\mathbf g$, and
$\sum_{\ell,\ell'}K_{\ell\ell'}\langle c_\ell,h_{\ell'}\rangle
=\sum_{\ell'}\langle(\mathbf K\mathbf c)_{\ell'},h_{\ell'}\rangle$. Taking
$\mathbf g=\boldsymbol\Phi-\mathbf K\mathbf c$, the directional derivative
equals
\[
\frac2{n_j}\sum_{\ell'}\Bigl\langle
\bigl[\mathbf K\{\lambda_j\mathbf c
-\mathbf D(\boldsymbol\Phi-\mathbf K\mathbf c)\}\bigr]_{\ell'},\,
h_{\ell'}\Bigr\rangle
\]
It vanishes for every $\mathbf h$ when
$\mathbf D(\boldsymbol\Phi-\mathbf K\mathbf c)=\lambda_j\mathbf c$, that is,
when $(\mathbf D\mathbf K+\lambda_j\mathbf I)\mathbf c=\mathbf D\boldsymbol\Phi$.

The matrix $\mathbf D\mathbf K+\lambda_j\mathbf I$ is invertible. Indeed,
the nonzero eigenvalues of
$\mathbf D\mathbf K=\mathbf D^{1/2}(\mathbf D^{1/2}\mathbf K)$ coincide with
those of $\mathbf D^{1/2}\mathbf K\mathbf D^{1/2}$, which is symmetric and
positive semidefinite because $k_\calX$ is a positive-definite kernel. All
eigenvalues of $\mathbf D\mathbf K$ are therefore real and nonnegative,
and $\lambda_j>0$. The transpose $\mathbf K\mathbf D+\lambda_j\mathbf I$ is
invertible for the same reason. A minimizing coefficient vector is
$\mathbf c=(\mathbf D\mathbf K+\lambda_j\mathbf I)^{-1}\mathbf D\boldsymbol\Phi$.
Other coefficient vectors can also minimize $\widetilde J$ when $\mathbf K$ is
singular, but they all give the unique minimizer of $J$, and for every
input $x$,
\[
\widehat\mu_j(x)=\sum_\ell k_\calX(x,x_\ell)c_\ell
=\sum_{\ell}\theta_\ell(x)\phi_\ell,
\qquad
\boldsymbol\theta(x)
=\mathbf D(\mathbf K\mathbf D+\lambda_j\mathbf I)^{-1}
\mathbf k_\calX(x,\mathbf e_j)
\]
The expression for $\boldsymbol\theta(x)$ is the transpose of
$\boldsymbol\theta(x)^\top=\mathbf k_\calX(x,\mathbf e_j)^\top
(\mathbf D\mathbf K+\lambda_j\mathbf I)^{-1}\mathbf D$. To reach the
symmetric form~(13), note that
$\mathbf D^{1/2}(\mathbf K\mathbf D+\lambda_j\mathbf I)
=(\mathbf D^{1/2}\mathbf K\mathbf D^{1/2}+\lambda_j\mathbf I)\mathbf D^{1/2}$.
Therefore
\[
\begin{aligned}
&\mathbf D^{1/2}\bigl(\mathbf D^{1/2}\mathbf K\mathbf D^{1/2}
+\lambda_j\mathbf I\bigr)^{-1}\mathbf D^{1/2}
(\mathbf K\mathbf D+\lambda_j\mathbf I)\\
&\qquad=\mathbf D^{1/2}\bigl(\mathbf D^{1/2}\mathbf K\mathbf D^{1/2}
+\lambda_j\mathbf I\bigr)^{-1}
\bigl(\mathbf D^{1/2}\mathbf K\mathbf D^{1/2}+\lambda_j\mathbf I\bigr)
\mathbf D^{1/2}
=\mathbf D
\end{aligned}
\]
Multiplying on the right by $(\mathbf K\mathbf D+\lambda_j\mathbf I)^{-1}$
shows that
\begin{equation}
\mathbf D(\mathbf K\mathbf D+\lambda_j\mathbf I)^{-1}=\mathbf M_j,
\qquad
\mathbf M_j=\mathbf D^{1/2}\bigl(\mathbf D^{1/2}\mathbf K\mathbf D^{1/2}
+\lambda_j\mathbf I\bigr)^{-1}\mathbf D^{1/2}
\label{eq:app-Mj}
\end{equation}
so that $\boldsymbol\theta_j(x,\mathbf e_j)=\mathbf M_j\mathbf k_\calX(x,\mathbf e_j)$,
which is~(13). The matrix $\mathbf M_j$ is
symmetric and does not depend on $x$. It has a zero row and a zero column
for every visit with zero weight, so such a visit receives a zero
coefficient.

Now let $\widehat{\mathbf e}_j$ denote the training shifts used in the last
template update, so that $\mathbf K$ and $\mathbf M_j$ are computed at
$\widehat{\mathbf e}_j$. For an exact joint minimizer these are the fitted
training shifts. Consider visit $k$ of a held-out subject $i$ at candidate
shift $e$. Write
$x_{ik}(e)=(A_{ik}-e,Z_{ij})$ and abbreviate the coefficient of training
visit $(r,m)$ at this input by
$\theta_{rjm}(e)=\theta_{rjm}\{x_{ik}(e),\widehat{\mathbf e}_j\}$. Then
$\widehat\mu_j\{x_{ik}(e)\}=\sum_{(r,m)\in\mathcal J_j}\theta_{rjm}(e)\phi(B_{rm})$.
Apply the first identity in~(A.1.1) with
$u=\phi(B_{ik})$ and $v=\widehat\mu_j\{x_{ik}(e)\}$. Because the coefficients
are real numbers, bilinearity of the inner product and the reproducing
property $\langle\phi(b),\phi(b')\rangle=k_\calB(b,b')$ give
\[
\begin{aligned}
\|\phi(B_{ik})\|^2&=k_\calB(B_{ik},B_{ik})\\
\bigl\langle\phi(B_{ik}),\widehat\mu_j\{x_{ik}(e)\}\bigr\rangle
&=\sum_{(r,m)\in\mathcal J_j}\theta_{rjm}(e)\,
\langle\phi(B_{ik}),\phi(B_{rm})\rangle\\
&=\sum_{(r,m)\in\mathcal J_j}\theta_{rjm}(e)\,k_\calB(B_{ik},B_{rm})\\
\bigl\|\widehat\mu_j\{x_{ik}(e)\}\bigr\|^2
&=\sum_{(r,m)\in\mathcal J_j}\sum_{(s,h)\in\mathcal J_j}
\theta_{rjm}(e)\theta_{sjh}(e)\,\langle\phi(B_{rm}),\phi(B_{sh})\rangle\\
&=\sum_{(r,m)\in\mathcal J_j}\sum_{(s,h)\in\mathcal J_j}
\theta_{rjm}(e)\theta_{sjh}(e)\,k_\calB(B_{rm},B_{sh})
\end{aligned}
\]
Combining the three terms, each squared norm in the profile expands over
all training subject-visit pairs as
\begin{equation}
\begin{aligned}
\norm{\phi(B_{ik})-\widehat\mu_j\{x_{ik}(e)\}}_{\calH_\calB}^2
&=k_\calB(B_{ik},B_{ik})
-2\sum_{(r,m)\in\mathcal J_j}\theta_{rjm}(e)\,k_\calB(B_{ik},B_{rm})\\
&\quad+\sum_{(r,m)\in\mathcal J_j}\sum_{(s,h)\in\mathcal J_j}
\theta_{rjm}(e)\theta_{sjh}(e)\,k_\calB(B_{rm},B_{sh})
\end{aligned}
\label{eq:app-kernel-expansion}
\end{equation}

In matrix form, let
$\mathbf K_\calB=[k_\calB(B_{rm},B_{sh})]_{(r,m),(s,h)\in\mathcal J_j}$ be the
biomarker Gram matrix of the training visits, let
$\mathbf k_\calB(b)=[k_\calB(b,B_{rm})]_{(r,m)\in\mathcal J_j}$, and let
$\mathbf k_{ik}(e)=\mathbf k_\calX\{x_{ik}(e),\widehat{\mathbf e}_j\}$. Since
$\boldsymbol\theta_j\{x_{ik}(e),\widehat{\mathbf e}_j\}=\mathbf M_j\mathbf k_{ik}(e)$
and $\mathbf M_j$ is symmetric, the right side
of~\eqref{eq:app-kernel-expansion} equals
$k_\calB(B_{ik},B_{ik})-2\mathbf k_{ik}(e)^\top\mathbf M_j\mathbf k_\calB(B_{ik})
+\mathbf k_{ik}(e)^\top\mathbf M_j\mathbf K_\calB\mathbf M_j\mathbf k_{ik}(e)$.
Weighting by $q_{ijk}$ and summing over $k\in\bfK_{ij}$ gives the profile
\begin{equation}
\begin{aligned}
\widehat L_{ij}(e;\widehat\mu_j)
=\sum_{k\in\bfK_{ij}}q_{ijk}\Bigl\{&
k_\calB(B_{ik},B_{ik})
-2\,\mathbf k_{ik}(e)^\top\mathbf M_j\mathbf k_\calB(B_{ik})\\
&+\mathbf k_{ik}(e)^\top\mathbf M_j\mathbf K_\calB\mathbf M_j\,\mathbf k_{ik}(e)
\Bigr\}
\end{aligned}
\label{eq:app-profile-matrix}
\end{equation}
The first term in braces does not depend on $e$ and equals one for a
normalized kernel, so it does not affect the minimizer. The candidate
shift enters only through the vector $\mathbf k_{ik}(e)$, whereas
$\mathbf M_j\mathbf k_\calB(B_{ik})$ and
$\mathbf M_j\mathbf K_\calB\mathbf M_j$ are computed once.

If $k_\calX$ is differentiable in the age component of its second
argument, write $\partial_a k_\calX(x',x)$ for that derivative and
\[
\dot{\mathbf k}_{ik}(e)=\frac{\dd}{\dd e}\mathbf k_{ik}(e)
=-\bigl[\partial_a k_\calX\{x_{rm}(\widehat e_r),x_{ik}(e)\}\bigr]_{(r,m)\in\mathcal J_j}
\]
where the minus sign arises because the age component of $x_{ik}(e)$ is
$A_{ik}-e$. Differentiating~\eqref{eq:app-profile-matrix} and using the
symmetry of $\mathbf M_j\mathbf K_\calB\mathbf M_j$ gives
\begin{equation}
\widehat L_{ij}'(e;\widehat\mu_j)
=2\sum_{k\in\bfK_{ij}}q_{ijk}\,
\dot{\mathbf k}_{ik}(e)^\top\mathbf M_j
\bigl\{\mathbf K_\calB\mathbf M_j\mathbf k_{ik}(e)-\mathbf k_\calB(B_{ik})\bigr\}
\label{eq:app-profile-derivative}
\end{equation}
This observable derivative is the quantity checked by the
gradient-residual condition of Theorem~4.8(i), and it
can be used in the one-dimensional refinement of
Section~3.4. It equals
$2\sum_kq_{ijk}\langle\phi(B_{ik})-\widehat\mu_j\{x_{ik}(e)\},
\partial_a\widehat\mu_j\{x_{ik}(e)\}\rangle$, the form used in
Appendix~A.1.8.

For a fold template $\widehat\mu_j^{(-f)}$, every quantity above is
computed from the fit on $\calI_j\setminus\calI_j^{(f)}$. The sums and the
matrices $\mathbf D_j$, $\mathbf K_\calX$, $\mathbf K_\calB$, and $\mathbf M_j$
run over the visit pairs of $\calI_j\setminus\calI_j^{(f)}$, $n_j$ is
replaced by $|\calI_j\setminus\calI_j^{(f)}|$, and the training shifts are
those of that fit. For a new subject, the template is $\widehat\mu_j$,
fitted on all of $\calI_j$.

\subsection{Optimization certificate and a loss-only alternative to Theorem~4.8}
\label{app:clock-optimization}
A multistart numerical fit does not itself certify \(\nu_{\rm opt}\). Let
$\mathcal N\subset\calE$ be a finite grid such that every point of $\calE$
is within $h_{\rm opt}$ of a grid point, and let $\widehat K\ge0$ satisfy
$|\widehat L_{ij}(e)-\widehat L_{ij}(e')|\le\widehat K|e-e'|$ for
$e,e'\in\calE$. For every $e\in\calE$ choose $g\in\mathcal N$ with
$|g-e|\le h_{\rm opt}$. Then
\[
\min_{g'\in\mathcal N}\widehat L_{ij}(g')\le\widehat L_{ij}(g)
\le\widehat L_{ij}(e)+\widehat Kh_{\rm opt}
\]
and taking the infimum over $e\in\calE$ gives
\begin{equation}
\min_{g\in\mathcal N}\widehat L_{ij}(g)-\inf_{e\in\calE}\widehat L_{ij}(e)
\le\widehat Kh_{\rm opt}
\label{eq:app-grid-certificate}
\end{equation}
A refinement that returns a point of $\calE$ and only lowers the attained
objective keeps $\widehat L_{ij}(\widehat\eta)\le\min_{\mathcal N}\widehat L_{ij}$,
so~\eqref{eq:app-grid-certificate} certifies
$\nu_{\rm opt}\le\widehat Kh_{\rm opt}$. On~(31),
an admissible constant follows from~(A.1.7) and the
mean value theorem. The triangle inequality gives
$\|\phi(B_{ik})-\widehat\mu_{k,e}\|\le\|\phi(B_{ik})\|+\|\mu_{k,e}\|
+\|\widehat\mu_{k,e}-\mu_{k,e}\|\le2M_0+a_{0,j}$, and
$\|\widehat\mu_{k,e}'\|\le M_1+a_{1,j}$. Hence
\[
|\widehat L_{ij}'(e)|\le2\sum_kq_{ijk}(2M_0+a_{0,j})(M_1+a_{1,j})
=2(2M_0+a_{0,j})(M_1+a_{1,j})
\]
and this value can be taken as $\widehat K$ on that event. A gradient-residual
certificate requires a separate check, for example by evaluating the
observable derivative~\eqref{eq:app-profile-derivative} at the returned
shift. A candidate interval chosen using the same biomarker noise requires
an additional selection argument, or a separate history split, even when
the numerical grid search is exhaustive.

The certificate can also account for numerical approximation. Suppose a
computable profile $\widetilde L$ satisfies
$\sup_{e\in\calE}|\widetilde L(e)-\widehat L_{ij}(e)|\le d_{\rm num}$, and the
returned candidate $\widehat\eta\in\calE$ satisfies
$\widetilde L(\widehat\eta)\le\min_{g\in\mathcal N}\widetilde L(g)$. Let $g^*$
minimize $\widehat L_{ij}$ over the grid. Applying in turn the
approximation bound, the selection rule, the definition of the minimum,
the approximation bound again, and~\eqref{eq:app-grid-certificate} gives
\[
\begin{aligned}
\widehat L_{ij}(\widehat\eta)
&\le\widetilde L(\widehat\eta)+d_{\rm num}
\le\min_{g\in\mathcal N}\widetilde L(g)+d_{\rm num}
\le\widetilde L(g^*)+d_{\rm num}\\
&\le\widehat L_{ij}(g^*)+2d_{\rm num}
\le\inf_{e\in\calE}\widehat L_{ij}(e)+\widehat Kh_{\rm opt}+2d_{\rm num}
\end{aligned}
\]
A local grid certifies only its local domain. If selection uses
$\widehat L_{ij}+P$ for a bounded function $P$ and attains
$(\widehat L_{ij}+P)(\widehat\eta)\le\inf_{e\in\calE}(\widehat L_{ij}+P)(e)+\nu'$,
then the inequalities
$\inf_{e\in\calE}(\widehat L_{ij}+P)(e)\le\inf_{e\in\calE}\widehat L_{ij}(e)
+\sup_{e\in\calE}P(e)$ and $-P(\widehat\eta)\le-\inf_{e\in\calE}P(e)$ give
\[
\widehat L_{ij}(\widehat\eta)\le\inf_{e\in\calE}\widehat L_{ij}(e)
+\nu'+\sup_{e\in\calE}P(e)-\inf_{e\in\calE}P(e)
\]
These deterministic inequalities require the indicated bounds, which were
not computed for the fits reported in this paper.

A loss-only alternative is useful when derivative accuracy is
unavailable. Suppose visits are conditionally independent given
$\mathcal F_i$, the true template is $M_1$-Lipschitz in age, and
$\sup_{k,e}\|\widehat\mu_{k,e}-\mu_{k,e}\|\le a_{0,j}$ on a template event of
conditional probability at least $1-\delta_T$. Put
\[
U_N=4M_0a_{0,j}+a_{0,j}^2,\qquad
T_m=M_0^2\sqrt{\frac{8\log(2K_h/\delta_S)}{K_{ij}^{\rm eff}}}+4M_0M_1h,
\qquad
K_{ij}^{\rm eff}=\Bigl(\sum_kq_{ijk}^2\Bigr)^{-1}
\]
The argument compares $\widehat L_{ij}$ with $C_i$ in two parts.
The squared-norm bound used in Section~4.3, applied to the latent
reference with uniform error $a_{0,j}$, gives
$\sup_{e\in\calE}|\widehat L_{ij}(e)-L_{ij}(e,\mu_j)|\le U_N$ on the template
event.

For the noise part, expand each visit term with~(A.1.1)
and take conditional expectations, using
$\E\{\phi(B_{ik})\mid\mathcal F_i\}=\mu_k$,
\[
\begin{aligned}
\|\phi(B_{ik})-\mu_{k,e}\|^2
&=\|\phi(B_{ik})\|^2-2\langle\phi(B_{ik}),\mu_{k,e}\rangle+\|\mu_{k,e}\|^2\\
\E\{\|\phi(B_{ik})-\mu_{k,e}\|^2\mid\mathcal F_i\}
&=\E\{\|\phi(B_{ik})\|^2\mid\mathcal F_i\}-2\langle\mu_k,\mu_{k,e}\rangle
+\|\mu_{k,e}\|^2
\end{aligned}
\]
Subtracting, weighting, and summing gives
\[
L_{ij}(e,\mu_j)-C_i(e)=N_i-2\sum_kq_{ijk}\langle\xi_k,\mu_{k,e}\rangle
\]
where $N_i=\sum_kq_{ijk}[\|\phi(B_{ik})\|^2
-\E\{\|\phi(B_{ik})\|^2\mid\mathcal F_i\}]$.
Only the cross term depends on $e$. Since $\|\xi_k\|\le2M_0$ and
$\|\mu_{k,e}-\mu_{k,e'}\|\le M_1|e-e'|$,
\[
\bigl|\{L_{ij}(e,\mu_j)-C_i(e)\}-\{L_{ij}(e',\mu_j)-C_i(e')\}\bigr|
=2\Bigl|\sum_kq_{ijk}\langle\xi_k,\mu_{k,e}-\mu_{k,e'}\rangle\Bigr|
\le4M_0M_1|e-e'|
\]
At a fixed net point $e$, write
$L_{ij}(e,\mu_j)-C_i(e)=\sum_kq_{ijk}\{Y_k-\E(Y_k\mid\mathcal F_i)\}$ with
$Y_k=\|\phi(B_{ik})-\mu_{k,e}\|^2\in[0,4M_0^2]$. The summands $q_{ijk}Y_k$
are conditionally independent and lie in intervals of width
$4M_0^2q_{ijk}$, so Hoeffding's inequality gives
\[
\Pp\bigl\{|L_{ij}(e,\mu_j)-C_i(e)|>t\bigm|\mathcal F_i\bigr\}
\le2\exp\Bigl\{-\frac{2t^2}{16M_0^4\sum_kq_{ijk}^2}\Bigr\}
=2\exp\Bigl\{-\frac{K_{ij}^{\rm eff}t^2}{8M_0^4}\Bigr\}
\]
A union bound over the $K_h$ net points, with the right side set equal to
$\delta_S/K_h$, shows that outside an event of conditional probability at
most $\delta_S$ the maximum over the net is at most
$M_0^2\{8\log(2K_h/\delta_S)/K_{ij}^{\rm eff}\}^{1/2}$. The Lipschitz bound
extends this from the net to $\calE$ at the cost $4M_0M_1h$. Hence, with
conditional probability at least $1-\delta_T-\delta_S$ given $\mathcal F_i$,
\[
\sup_{e\in\calE}|\widehat L_{ij}(e)-C_i(e)|
\le\sup_{e\in\calE}|\widehat L_{ij}(e)-L_{ij}(e,\mu_j)|
+\sup_{e\in\calE}|L_{ij}(e,\mu_j)-C_i(e)|\le U_N+T_m
\]
On this event, the uniform loss bound and the definition of
$\nu_{\rm opt}$ give
\begin{equation}
C_i(\widehat\eta)
\le\widehat L_{ij}(\widehat\eta)+U_N+T_m
\le\widehat L_{ij}(\eps_i)+\nu_{\rm opt}+U_N+T_m
\le C_i(\eps_i)+2(U_N+T_m)+\nu_{\rm opt}
\label{eq:loss-only-clock-bound}
\end{equation}
If $|\widehat\eta-\eps_i|\ge d$, then $C_i(\widehat\eta)-C_i(\eps_i)\ge\Lambda_i(d)$.
For precision $d$ it therefore suffices that
\(\Lambda_i(d)>2(U_N+T_m)+\nu_{\rm opt}\). This version uses a global MMD
gap directly and does not require local curvature or derivative
estimation. Under a quadratic gap $\Lambda_i(d)\ge c\,d^2$, the sufficient
condition reads $d^2>\{2(U_N+T_m)+\nu_{\rm opt}\}/c$.
For fixed confidence levels and a fixed interval, put $K=K_{ij}^{\rm eff}$
and take $h=K^{-1/2}$. Then $K_h=O(\sqrt K)$ and
$T_m=O(\sqrt{\log K/K})$ for fixed kernel and derivative bounds.
If $c$ is bounded away from zero and the template and optimization
errors are negligible at this scale, the resulting shift bound is of
order $(\log K/K)^{1/4}$. The concentration step requires a separate
justification for dependent histories.

\section{Simulation Details}
\label{app:simulation-details}

This section specifies the data-generating mechanism, the registration
settings, the comparison procedures and the evaluation protocol of
Section~5, and reports additional results. Code is available at
\url{https://github.com/mehrdadmhmdi/DReg}; the scenarios are defined
in the folder \texttt{examples/paper simulations} and the registration is computed
by \texttt{dreg\_pooled\_register()}.

\subsection{Data-generating mechanism}
\label{app:dgm}

\paragraph{Subjects and event times.}
The latent age at the landmark is $A_i^*\sim\mathrm{Uniform}(24,32)$.
Baseline covariates are
$X_{1i},X_{3i},X_{4i}\stackrel{\mathrm{iid}}{\sim}\mathcal N(0,1)$ and
$X_{2i}\sim\mathrm{Bernoulli}(0.45)$. The recorded landmark age is
$A_i=A_i^*+\eps_i$, where the offset $\eps_i$ is drawn once per subject
and shifts every recorded age of that subject. Event times follow a
proportional hazards model in attained latent age with Gompertz
baseline cumulative hazard
\[
H_0(a)=\frac{0.00648}{0.650}\exp\{0.650(a-28)\}
\]
and linear predictor
$\ell_i=0.08X_{1i}+0.08X_{2i}+0.45X_{3i}+0.40X_{4i}+0.35(X_{3i}^2-1)$,
so the residual event time $D_i^*$ satisfies
\[
\Pp(D_i^*>u\mid A_i^*,X_i)=
\exp\left[-\{H_0(A_i^*+u)-H_0(A_i^*)\}\exp(\ell_i)\right].
\]
Censoring times are $G_i^*\sim\mathrm{Exponential}(0.045)$,
independent of all other variables, and
$U_i=\min(D_i^*,G_i^*)$, $\Delta_i=\one\{D_i^*\le G_i^*\}$. We refer to
$(X_{1i},X_{2i},X_{3i},X_{4i},X_{3i}^2-1)$ as the five baseline terms.

\paragraph{Visits.}
With $m$ visits, the visit lags before the landmark are
$6(m-j)/(m-1)$ years, $j=1,\ldots,m$, so the last visit is at the
landmark. The number of visits is $m=k$ except in the sparse scenario,
where $m=k/2$. In the irregular-and-missing scenario the lags of the
$m-1$ earlier visits are independent $\mathrm{Uniform}(0,6)$ draws,
and each of these visits is missing independently with probability
$0.4$, subject to at least two visits per subject.

\paragraph{Biomarkers.}
At latent visit age $a$ the $r$th biomarker, $r=1,\ldots,4$, is
\begin{align*}
B_{ir}(a)={}&\alpha\,g_r(a)+0.10X_{1i}+0.10X_{2i}+0.70X_{3i}+0.60X_{4i}\\
&+\one\{r=1\}\,0.80(X_{3i}^2-1)+\sigma\,s_r(a)\,\xi_{ir}(a),
\end{align*}
with innovations independent across visits given the latent ages. The
monotone mean curves are
\begin{align*}
g_1(a)&=2.2\tanh\{(a-28)/2.5\}, & g_2(a)&=-1.8\tanh\{(a-29)/2\},\\
g_3(a)&=1.5\tanh\{(a-26)/3\}, & g_4(a)&=-1.2\tanh\{(a-27)/3\},
\end{align*}
and the peaked mean curves are
$g_r(a)=c_r[2\exp\{-(a-28)^2/(2w_r^2)\}-1]$ with
$c=(2.2,-1.8,1.5,1.2)$ and $w=(1,1.25,0.75,1.5)$. The scale function is
$s_r(a)=\exp[\kappa_s\tanh\{(a-28)/w_s\}]$ for the markers whose scale
changes and $s_r(a)=1$ otherwise. The standardized innovations
$\xi_{ir}$ have mean zero and variance one. They are standard normal
unless stated. A skewed innovation with skewness index
$u(a)=\kappa_u\tanh\{(a-c_u)/w_u\}$ is
$0.35Z+(1-0.35^2)^{1/2}SH$, where $Z\sim\mathcal N(0,1)$, $H$ equals
$0.5$ with probability $0.8$ and $-2$ otherwise, and $S=\pm1$ with
$\Pp(S=1)=\{1+u(a)\}/2$, all independent. Its mean is zero, its
variance is one and its third moment is $-1.5(1-0.35^2)^{3/2}u(a)$.
When the correlation of the third and fourth markers changes with age,
$\xi_{i4}=\varrho(a)\xi_{i3}+\{1-\varrho(a)^2\}^{1/2}\xi_{i4}'$ with
$\xi_{i4}'$ an independent standard normal variable and
$\varrho(a)=\kappa_\varrho\tanh\{(a-28)/w_\varrho\}$.

\paragraph{Scenarios.}
Table~\ref{tab:dgm-parameters} gives the settings. In the last four
scenarios of the first group the conditional mean of every marker given
latent age and covariates either does not depend on age or, in the
mean-and-shape scenario, depends on it only through a trend of
amplitude $0.1$. The origin error is
$\mathcal N(0,3^2)$ unless stated. The asymmetric error is
$3(G-2)/\sqrt2$ with $G\sim\mathrm{Gamma}(2,1)$, which has mean zero,
standard deviation three and skewness $\sqrt2$. The heavy-tailed error
is $3T/\{q_{t_3}(0.75)/q_{\mathcal N}(0.75)\}$ with $T\sim t_3$, which
has the interquartile range of the $\mathcal N(0,3^2)$ distribution.
In the heavy-tailed-marker scenario the standard normal variables in
the innovations are replaced by $t_{2.5}$ variables scaled to unit
variance. The misspecified comparators of Section~\ref{app:comparator-methods}
use the fourth marker. Its mean curve has the smallest amplitude, and
its marginal distribution changes with age only when its mean does or,
in the skewness scenario, through the skewness that all four markers
share.

\begin{table}[!htbp]
\centering
\footnotesize
\caption{Scenario settings. A feature that is not listed is absent
($\alpha=0$, $\kappa_s=0$, $\kappa_\varrho=0$ or $\kappa_u=0$).
The scenarios of the second and third groups use the marker
distribution of the mean-and-shape scenario and change the feature
stated.}
\label{tab:dgm-parameters}
\begin{tabular}{@{}lp{0.70\linewidth}@{}}
\toprule
Scenario & Settings \\
\midrule
\multicolumn{2}{@{}l@{}}{\textit{Feature of the biomarker distribution that carries the timing signal}} \\
\addlinespace[2pt]
Monotone mean & Monotone means, $\alpha=1$; $\sigma=1$. \\
Peaked mean & Peaked means, $\alpha=1$; $\sigma=1.5$. \\
Scale and correlation & Scale of markers 1 and 2: $\kappa_s=0.8$, $w_s=2$. Correlation of markers 3 and 4: $\kappa_\varrho=0.95$, $w_\varrho=2$. $\sigma=1$. \\
Skewness & Skewness of all four markers: $\kappa_u=1$, $c_u=26$, $w_u=2$. $\sigma=1$. \\
Mean and shape & Monotone means, $\alpha=0.1$. Scale of marker 1: $\kappa_s=1.2$, $w_s=4$. Skewness of marker 2: $\kappa_u=0.9$, $c_u=28$, $w_u=3$. Correlation of markers 3 and 4: $\kappa_\varrho=0.95$, $w_\varrho=3$. $\sigma=1$. \\
No signal & $\sigma=1$. \\
\addlinespace[5pt]
\multicolumn{2}{@{}l@{}}{\textit{Origin error}} \\
\addlinespace[2pt]
No error & $\eps_i=0$. \\
Moderate error & $\eps_i\sim\mathcal N(0,2^2)$. \\
Asymmetric error & Centred gamma error with standard deviation three. \\
Heavy-tailed error & Scaled $t_3$ error. \\
Biased shift & $\eps_i\sim\mathcal N(4,3^2)$. \\
\addlinespace[5pt]
\multicolumn{2}{@{}l@{}}{\textit{Visit process and marker tails}} \\
\addlinespace[2pt]
Sparse & $m=k/2$ visits. \\
Irregular and missing & Irregular lags; each earlier visit missing with probability $0.4$. \\
Heavy-tailed markers & $t_{2.5}$ variables, scaled to unit variance, in place of the normal variables in the innovations. \\
\bottomrule
\end{tabular}
\end{table}

\subsection{Registration settings}
\label{app:registration-tuning}

Within each training fold the markers are residualized on an intercept
and the five baseline terms and standardized. The template is pooled
over visits and depends on shifted visit age through a piecewise-linear
basis with constant continuation. The knots are two years apart and
span the first to the ninety-ninth percentile of the recorded visit
ages, rounded outwards. The ridge penalty is $10^{-4}$ per observation.
In the notation of Section~3.3, the design kernel is
$k_\calX(a,a')=h(a)^\top h(a')$ for the vector $h$ of basis functions,
every visit has unit weight in the template update, and
$n_j\gamma_j=10^{-4}N_j$ with $N_j$ the number of training visits.
The template does not take covariates or visit lag as inputs. The
alternating fit starts from zero shifts and runs until the shifts stop
changing or for at most $25$ updates. Each update projects the shifts
onto $[-8,8]$ and the moment restrictions for $(1,X_{1i})$, and the fit
with the smallest attained objective is kept. Kernel matrices are
computed exactly, without random features. Held-out shifts minimize
the registration profile over the grid on $[-8,8]$ with step $0.25$. No
preliminary regression is used. Training subjects receive five-fold
cross-fitted shifts and test subjects use all training histories. The
calibrated landmark age is the recorded landmark age minus the fitted
shift.

DReg.Gaussian, DReg.Laplace and DReg.Mat\'ern use the Gaussian kernel,
the Laplace kernel $\exp(-\lVert u-v\rVert/s)$ and the Mat\'ern-$3/2$
kernel $(1+\sqrt3\lVert u-v\rVert/s)\exp(-\sqrt3\lVert u-v\rVert/s)$
with the Euclidean norm. The candidate set and the selection rule are
those of Section~3.7. For each kernel type the six candidates are
the kernel on the four residualized markers and the average of the
eleven such kernels on the four single markers, the six pairs and the
full vector. Each component uses $s$ equal to $b$ times the median
pairwise distance of its own coordinates, $b\in\{1,1/2,1/4\}$. The
three kernel types share the folds, the candidate grid, the anchor and
the selection rule. For each candidate and each cross-fitted training
subject we compute the profile minimizer from the odd visits and from
the even visits. The split-half reliability is the Spearman
correlation of the two minimizers across training subjects, and we
select the candidate with the largest reliability. The rule uses
neither event outcomes nor latent ages.

The calibrated and the recorded landmark age enter a Cox model on time
since the landmark with the five baseline terms and Breslow baseline
hazard. The calibrated age is the profile minimizer and is not shrunk
towards the recorded age, so its error can exceed that of the recorded
age even when it carries additional information about the latent age.
In the mean-and-shape scenario its mean correlation with the latent age in
the test sample was $0.67$ and its mean root mean squared error was
$3.51$ years, against $3.00$ years for the recorded age. The Cox model
weights the two ages.

\subsection{Comparison procedures}
\label{app:comparator-methods}

All Cox models are on time since the landmark with Breslow baseline
hazard and standardized covariates. A covariate whose coefficient is
not estimable is dropped and the model is refitted. Recorded Cox and Oracle Cox use the
recorded or the latent landmark age and the five baseline terms.
Rec.\ Beran and Orc.\ Beran are the estimator of Section~\ref{app:beran}
with the recorded or the latent landmark age as the only covariate.

\paragraph{Mixed-model landmarking.}
For each marker we fit a linear mixed model in recorded visit age with
the five baseline terms as fixed effects and a random intercept and
slope, by restricted maximum likelihood (\texttt{nlme}). The landmark
prediction and the subject-specific slope of each marker, computed from
the subject's own history, enter a Cox model with the recorded landmark
age and the five baseline terms. Full MMLM uses the four markers and
MMLM.mis uses the fourth marker only.

\paragraph{Joint models.}
The joint models are fitted with \texttt{JMbayes2}. Each marker has a
linear mixed submodel in time with the centred recorded landmark age
and the five baseline terms as fixed effects and a random intercept and
slope. The survival submodel contains the centred recorded landmark
age, the five baseline terms and the current value of each marker.
Time is measured on a clock on which every landmark is at ten years.
If a longitudinal submodel cannot be fitted with correlated random
effects, it is fitted with uncorrelated random intercept and slope and,
if that also fails, with a random intercept alone.
We use one chain of $1{,}000$ iterations with $500$ discarded, and
predict the risk of each test subject from $200$ posterior draws given
the subject's history. Full JM uses the four markers and JM.mis uses
the fourth marker only.

\paragraph{Learners.}
Forest is a random survival forest (\texttt{ranger}) with $300$ trees
and minimum node size $15$. DeepSurv (\texttt{survivalmodels}) has two
hidden layers of $32$ and $16$ units, dropout $0.10$, a $20\%$
validation split of the training sample, early stopping with patience
$10$, at most $80$ epochs and batch size $128$. Both use the recorded
landmark age, the five baseline terms and, for each marker, the latest
value, the within-subject mean and the least-squares slope.
A slope computed from two nearly simultaneous visits can lie far
outside the training range and make the predicted survival of
DeepSurv undefined for that subject. When this happens, the test
features are clipped to the training range before prediction.

\subsection{Evaluation protocol}
\label{app:evaluation-protocol}

Each replication draws a training sample of size $n$ and an independent
test sample of size $1{,}000$ from the scenario, and every procedure is
fitted to the same training sample. The predicted risks of an event
within $h=1,2,3,4$ years of the landmark are compared with the
indicators $\one\{D_i^*\le h\}$ in the test sample, which are available
without censoring in the simulation. The mean AUC is the average over
the four horizons of the area under the ROC curve. The integrated Brier
score is the trapezoidal integral over the four horizons of the mean
squared difference between predicted risk and indicator, divided by
the length of the horizon range. Each table reports means over $50$
replications, and Monte Carlo standard errors are the standard
deviation over replications divided by $\sqrt{50}$.

\subsection{Additional results}
\label{sec:supp-additional-simulation}

Tables~\ref{tab:sim-k4} to~\ref{tab:sim-n1000} repeat Table~2 of the
main article with four and twelve visits at $n=400$ and with training
samples of $100$ and $1{,}000$ at $k=8$. The scenario settings are those
of Table~\ref{tab:dgm-parameters}. All tables use the same random seeds, so the
subjects, their recorded ages and their event times are common to the
tables with $n=400$, and only the visits differ.

\begin{table}[p]
\centering
\scriptsize
\setlength{\tabcolsep}{2.2pt}
\renewcommand{\arraystretch}{0.94}
\caption{Simulation performance by scenario with $n=400$ and $k=4$, $n_{\mathrm{test}}=1{,}000$, over 50 replications. Panels and entries are as in Table~2 of the main article. The largest Monte Carlo standard errors across the displayed entries are
approximately $0.0010$ for IBS and $0.005$ for mean AUC.
}
\label{tab:sim-k4}
\begin{tabular}{@{}lrrrrrrrrrr@{}}
\toprule\toprule
\multicolumn{11}{@{}l@{}}{\textit{A. DReg by registration kernel, and Cox regression with recorded or latent age}} \\
\addlinespace[1pt]
Scenario & \multicolumn{2}{c}{DReg.Gaussian} & \multicolumn{2}{c}{DReg.Laplace} & \multicolumn{2}{c}{DReg.Mat\'ern} & \multicolumn{2}{c}{Recorded Cox} & \multicolumn{2}{c}{Oracle Cox} \\
\cmidrule(lr){2-3} \cmidrule(lr){4-5} \cmidrule(lr){6-7} \cmidrule(lr){8-9} \cmidrule(lr){10-11}
 & IBS & AUC & IBS & AUC & IBS & AUC & IBS & AUC & IBS & AUC \\
\midrule
Monotone mean & 0.0771 & 0.849 & 0.0769 & 0.849 & 0.0773 & 0.847 & 0.0882 & 0.774 & 0.0714 & 0.872 \\
Peaked mean & 0.0823 & 0.813 & 0.0809 & 0.817 & 0.0821 & 0.810 & 0.0860 & 0.773 & 0.0700 & 0.873 \\
Scale and correlation & 0.0845 & 0.801 & 0.0842 & 0.802 & 0.0845 & 0.800 & 0.0872 & 0.781 & 0.0707 & 0.873 \\
Skewness & 0.0803 & 0.832 & 0.0800 & 0.832 & 0.0802 & 0.832 & 0.0867 & 0.778 & 0.0705 & 0.874 \\
Mean and shape & 0.0855 & 0.791 & 0.0853 & 0.794 & 0.0853 & 0.792 & 0.0876 & 0.774 & 0.0709 & 0.873 \\
No signal & 0.0883 & 0.773 & 0.0882 & 0.774 & 0.0883 & 0.773 & 0.0882 & 0.775 & 0.0718 & 0.869 \\
\addlinespace[3pt]
No error & 0.0724 & 0.872 & 0.0724 & 0.872 & 0.0724 & 0.872 & 0.0724 & 0.872 & 0.0724 & 0.872 \\
Moderate error & 0.0830 & 0.818 & 0.0829 & 0.819 & 0.0829 & 0.819 & 0.0842 & 0.811 & 0.0716 & 0.874 \\
Asymmetric error & 0.0873 & 0.798 & 0.0873 & 0.797 & 0.0874 & 0.796 & 0.0892 & 0.784 & 0.0704 & 0.877 \\
Heavy-tailed error & 0.0902 & 0.767 & 0.0902 & 0.768 & 0.0903 & 0.766 & 0.0912 & 0.754 & 0.0704 & 0.876 \\
Biased shift & 0.0865 & 0.791 & 0.0861 & 0.793 & 0.0863 & 0.791 & 0.0886 & 0.773 & 0.0712 & 0.877 \\
\addlinespace[3pt]
Sparse & 0.0875 & 0.783 & 0.0875 & 0.783 & 0.0876 & 0.783 & 0.0881 & 0.779 & 0.0706 & 0.877 \\
Irregular and missing & 0.0858 & 0.792 & 0.0854 & 0.793 & 0.0857 & 0.792 & 0.0877 & 0.776 & 0.0712 & 0.873 \\
Heavy-tailed markers & 0.0855 & 0.796 & 0.0851 & 0.798 & 0.0851 & 0.800 & 0.0878 & 0.779 & 0.0711 & 0.872 \\
\midrule
\addlinespace[6pt]
\multicolumn{11}{@{}l@{}}{\textit{B. Mixed-model landmarking and joint models}} \\
\addlinespace[1pt]
Scenario & \multicolumn{2}{c}{MMLM full} & \multicolumn{2}{c}{MMLM.mis} & \multicolumn{2}{c}{JM full} & \multicolumn{2}{c}{JM.mis} & \multicolumn{2}{c}{} \\
\cmidrule(lr){2-3} \cmidrule(lr){4-5} \cmidrule(lr){6-7} \cmidrule(lr){8-9}
 & IBS & AUC & IBS & AUC & IBS & AUC & IBS & AUC & & \\
\midrule
Monotone mean & 0.0761 & 0.854 & 0.0826 & 0.818 & 0.0790 & 0.843 & 0.0833 & 0.815 &  & \\
Peaked mean & 0.0858 & 0.777 & 0.0857 & 0.776 & 0.0866 & 0.773 & 0.0866 & 0.773 &  & \\
Scale and correlation & 0.0878 & 0.774 & 0.0873 & 0.780 & 0.0879 & 0.779 & 0.0881 & 0.780 &  & \\
Skewness & 0.0873 & 0.774 & 0.0868 & 0.777 & 0.0872 & 0.777 & 0.0874 & 0.778 &  & \\
Mean and shape & 0.0878 & 0.772 & 0.0878 & 0.773 & 0.0881 & 0.775 & 0.0883 & 0.773 &  & \\
No signal & 0.0888 & 0.770 & 0.0883 & 0.774 & 0.0890 & 0.773 & 0.0893 & 0.774 &  & \\
\addlinespace[3pt]
No error & 0.0732 & 0.870 & 0.0724 & 0.872 & 0.0728 & 0.872 & 0.0729 & 0.872 &  & \\
Moderate error & 0.0847 & 0.808 & 0.0843 & 0.810 & 0.0847 & 0.811 & 0.0850 & 0.811 &  & \\
Asymmetric error & 0.0893 & 0.778 & 0.0893 & 0.782 & 0.0899 & 0.784 & 0.0901 & 0.783 &  & \\
Heavy-tailed error & 0.0908 & 0.751 & 0.0910 & 0.756 & 0.0918 & 0.754 & 0.0922 & 0.753 &  & \\
Biased shift & 0.0886 & 0.771 & 0.0887 & 0.773 & 0.0894 & 0.773 & 0.0896 & 0.773 &  & \\
\addlinespace[3pt]
Sparse & 0.0886 & 0.773 & 0.0884 & 0.777 & 0.0887 & 0.777 & 0.0890 & 0.778 &  & \\
Irregular and missing & 0.0879 & 0.773 & 0.0878 & 0.775 & 0.0881 & 0.776 & 0.0884 & 0.776 &  & \\
Heavy-tailed markers & 0.0879 & 0.779 & 0.0880 & 0.778 & 0.0882 & 0.780 & 0.0885 & 0.778 &  & \\
\midrule
\addlinespace[6pt]
\multicolumn{11}{@{}l@{}}{\textit{C. Learners, and the age-only Beran benchmarks}} \\
\addlinespace[1pt]
Scenario & \multicolumn{2}{c}{Forest} & \multicolumn{2}{c}{DeepSurv} & \multicolumn{2}{c}{Rec.\ Beran} & \multicolumn{2}{c}{Orc.\ Beran} & \multicolumn{2}{c}{} \\
\cmidrule(lr){2-3} \cmidrule(lr){4-5} \cmidrule(lr){6-7} \cmidrule(lr){8-9}
 & IBS & AUC & IBS & AUC & IBS & AUC & IBS & AUC & & \\
\midrule
Monotone mean & 0.0797 & 0.835 & 0.0789 & 0.844 & 0.0980 & 0.671 & 0.0848 & 0.814 &  & \\
Peaked mean & 0.0851 & 0.788 & 0.0829 & 0.808 & 0.0957 & 0.671 & 0.0831 & 0.811 &  & \\
Scale and correlation & 0.0887 & 0.776 & 0.0891 & 0.780 & 0.0971 & 0.673 & 0.0842 & 0.811 &  & \\
Skewness & 0.0912 & 0.735 & 0.0912 & 0.739 & 0.0965 & 0.669 & 0.0841 & 0.808 &  & \\
Mean and shape & 0.0898 & 0.762 & 0.0900 & 0.766 & 0.0976 & 0.666 & 0.0844 & 0.814 &  & \\
No signal & 0.0932 & 0.729 & 0.0934 & 0.734 & 0.0982 & 0.671 & 0.0856 & 0.811 &  & \\
\addlinespace[3pt]
No error & 0.0797 & 0.840 & 0.0787 & 0.851 & 0.0860 & 0.812 & 0.0860 & 0.812 &  & \\
Moderate error & 0.0869 & 0.790 & 0.0873 & 0.797 & 0.0949 & 0.728 & 0.0854 & 0.817 &  & \\
Asymmetric error & 0.0889 & 0.775 & 0.0902 & 0.774 & 0.0978 & 0.689 & 0.0844 & 0.813 &  & \\
Heavy-tailed error & 0.0896 & 0.762 & 0.0914 & 0.750 & 0.0994 & 0.655 & 0.0844 & 0.811 &  & \\
Biased shift & 0.0899 & 0.768 & 0.0911 & 0.765 & 0.0986 & 0.670 & 0.0851 & 0.815 &  & \\
\addlinespace[3pt]
Sparse & 0.0900 & 0.761 & 0.0906 & 0.765 & 0.0976 & 0.678 & 0.0843 & 0.819 &  & \\
Irregular and missing & 0.0905 & 0.758 & 0.0915 & 0.758 & 0.0977 & 0.670 & 0.0845 & 0.812 &  & \\
Heavy-tailed markers & 0.0904 & 0.759 & 0.0915 & 0.760 & 0.0977 & 0.665 & 0.0850 & 0.806 &  & \\
\bottomrule\bottomrule
\end{tabular}
\end{table}

\begin{table}[p]
\centering
\scriptsize
\setlength{\tabcolsep}{2.2pt}
\renewcommand{\arraystretch}{0.94}
\caption{Simulation performance by scenario with $n=400$ and $k=12$, $n_{\mathrm{test}}=1{,}000$, over 50 replications. Panels and entries are as in Table~2 of the main article. The largest Monte Carlo standard errors across the displayed entries are
approximately $0.0010$ for IBS and $0.007$ for mean AUC.
}
\label{tab:sim-k12}
\begin{tabular}{@{}lrrrrrrrrrr@{}}
\toprule\toprule
\multicolumn{11}{@{}l@{}}{\textit{A. DReg by registration kernel, and Cox regression with recorded or latent age}} \\
\addlinespace[1pt]
Scenario & \multicolumn{2}{c}{DReg.Gaussian} & \multicolumn{2}{c}{DReg.Laplace} & \multicolumn{2}{c}{DReg.Mat\'ern} & \multicolumn{2}{c}{Recorded Cox} & \multicolumn{2}{c}{Oracle Cox} \\
\cmidrule(lr){2-3} \cmidrule(lr){4-5} \cmidrule(lr){6-7} \cmidrule(lr){8-9} \cmidrule(lr){10-11}
 & IBS & AUC & IBS & AUC & IBS & AUC & IBS & AUC & IBS & AUC \\
\midrule
Monotone mean & 0.0754 & 0.859 & 0.0752 & 0.858 & 0.0753 & 0.858 & 0.0882 & 0.774 & 0.0714 & 0.872 \\
Peaked mean & 0.0764 & 0.849 & 0.0758 & 0.855 & 0.0760 & 0.851 & 0.0860 & 0.773 & 0.0700 & 0.873 \\
Scale and correlation & 0.0804 & 0.830 & 0.0797 & 0.833 & 0.0802 & 0.831 & 0.0872 & 0.781 & 0.0707 & 0.873 \\
Skewness & 0.0761 & 0.854 & 0.0758 & 0.854 & 0.0760 & 0.855 & 0.0867 & 0.778 & 0.0705 & 0.874 \\
Mean and shape & 0.0814 & 0.822 & 0.0808 & 0.825 & 0.0811 & 0.823 & 0.0876 & 0.774 & 0.0709 & 0.873 \\
No signal & 0.0883 & 0.774 & 0.0882 & 0.774 & 0.0882 & 0.774 & 0.0882 & 0.775 & 0.0718 & 0.869 \\
\addlinespace[3pt]
No error & 0.0724 & 0.872 & 0.0724 & 0.872 & 0.0724 & 0.872 & 0.0724 & 0.872 & 0.0724 & 0.872 \\
Moderate error & 0.0801 & 0.835 & 0.0800 & 0.836 & 0.0801 & 0.835 & 0.0842 & 0.811 & 0.0716 & 0.874 \\
Asymmetric error & 0.0832 & 0.824 & 0.0835 & 0.824 & 0.0832 & 0.825 & 0.0892 & 0.784 & 0.0704 & 0.877 \\
Heavy-tailed error & 0.0878 & 0.796 & 0.0879 & 0.797 & 0.0880 & 0.797 & 0.0912 & 0.754 & 0.0704 & 0.876 \\
Biased shift & 0.0821 & 0.822 & 0.0820 & 0.823 & 0.0818 & 0.823 & 0.0886 & 0.773 & 0.0712 & 0.877 \\
\addlinespace[3pt]
Sparse & 0.0844 & 0.807 & 0.0844 & 0.806 & 0.0845 & 0.806 & 0.0881 & 0.779 & 0.0706 & 0.877 \\
Irregular and missing & 0.0824 & 0.814 & 0.0822 & 0.816 & 0.0826 & 0.813 & 0.0877 & 0.776 & 0.0712 & 0.873 \\
Heavy-tailed markers & 0.0804 & 0.831 & 0.0803 & 0.831 & 0.0805 & 0.831 & 0.0878 & 0.779 & 0.0711 & 0.872 \\
\midrule
\addlinespace[6pt]
\multicolumn{11}{@{}l@{}}{\textit{B. Mixed-model landmarking and joint models}} \\
\addlinespace[1pt]
Scenario & \multicolumn{2}{c}{MMLM full} & \multicolumn{2}{c}{MMLM.mis} & \multicolumn{2}{c}{JM full} & \multicolumn{2}{c}{JM.mis} & \multicolumn{2}{c}{} \\
\cmidrule(lr){2-3} \cmidrule(lr){4-5} \cmidrule(lr){6-7} \cmidrule(lr){8-9}
 & IBS & AUC & IBS & AUC & IBS & AUC & IBS & AUC & & \\
\midrule
Monotone mean & 0.0739 & 0.863 & 0.0781 & 0.845 & 0.0744 & 0.863 & 0.0783 & 0.844 &  & \\
Peaked mean & 0.0775 & 0.842 & 0.0814 & 0.816 & 0.0863 & 0.783 & 0.0863 & 0.780 &  & \\
Scale and correlation & 0.0882 & 0.770 & 0.0874 & 0.780 & 0.0879 & 0.779 & 0.0882 & 0.780 &  & \\
Skewness & 0.0873 & 0.774 & 0.0867 & 0.778 & 0.0871 & 0.778 & 0.0874 & 0.778 &  & \\
Mean and shape & 0.0868 & 0.776 & 0.0876 & 0.775 & 0.0876 & 0.778 & 0.0882 & 0.774 &  & \\
No signal & 0.0888 & 0.769 & 0.0884 & 0.774 & 0.0890 & 0.774 & 0.0893 & 0.774 &  & \\
\addlinespace[3pt]
No error & 0.0729 & 0.871 & 0.0724 & 0.872 & 0.0729 & 0.872 & 0.0729 & 0.872 &  & \\
Moderate error & 0.0838 & 0.812 & 0.0842 & 0.811 & 0.0845 & 0.812 & 0.0849 & 0.811 &  & \\
Asymmetric error & 0.0877 & 0.782 & 0.0890 & 0.784 & 0.0891 & 0.785 & 0.0901 & 0.783 &  & \\
Heavy-tailed error & 0.0893 & 0.760 & 0.0908 & 0.758 & 0.0909 & 0.762 & 0.0922 & 0.754 &  & \\
Biased shift & 0.0877 & 0.778 & 0.0887 & 0.773 & 0.0887 & 0.778 & 0.0896 & 0.773 &  & \\
\addlinespace[3pt]
Sparse & 0.0879 & 0.776 & 0.0882 & 0.779 & 0.0887 & 0.779 & 0.0890 & 0.779 &  & \\
Irregular and missing & 0.0873 & 0.777 & 0.0877 & 0.776 & 0.0880 & 0.777 & 0.0884 & 0.775 &  & \\
Heavy-tailed markers & 0.0868 & 0.786 & 0.0879 & 0.779 & 0.0874 & 0.786 & 0.0885 & 0.779 &  & \\
\midrule
\addlinespace[6pt]
\multicolumn{11}{@{}l@{}}{\textit{C. Learners, and the age-only Beran benchmarks}} \\
\addlinespace[1pt]
Scenario & \multicolumn{2}{c}{Forest} & \multicolumn{2}{c}{DeepSurv} & \multicolumn{2}{c}{Rec.\ Beran} & \multicolumn{2}{c}{Orc.\ Beran} & \multicolumn{2}{c}{} \\
\cmidrule(lr){2-3} \cmidrule(lr){4-5} \cmidrule(lr){6-7} \cmidrule(lr){8-9}
 & IBS & AUC & IBS & AUC & IBS & AUC & IBS & AUC & & \\
\midrule
Monotone mean & 0.0776 & 0.847 & 0.0769 & 0.854 & 0.0980 & 0.671 & 0.0848 & 0.814 &  & \\
Peaked mean & 0.0802 & 0.822 & 0.0782 & 0.841 & 0.0957 & 0.671 & 0.0831 & 0.811 &  & \\
Scale and correlation & 0.0878 & 0.785 & 0.0889 & 0.781 & 0.0971 & 0.673 & 0.0842 & 0.811 &  & \\
Skewness & 0.0909 & 0.738 & 0.0910 & 0.742 & 0.0965 & 0.669 & 0.0841 & 0.808 &  & \\
Mean and shape & 0.0891 & 0.768 & 0.0898 & 0.768 & 0.0976 & 0.666 & 0.0844 & 0.814 &  & \\
No signal & 0.0927 & 0.731 & 0.0928 & 0.739 & 0.0982 & 0.671 & 0.0856 & 0.811 &  & \\
\addlinespace[3pt]
No error & 0.0794 & 0.839 & 0.0787 & 0.851 & 0.0860 & 0.812 & 0.0860 & 0.812 &  & \\
Moderate error & 0.0864 & 0.794 & 0.0876 & 0.795 & 0.0949 & 0.728 & 0.0854 & 0.817 &  & \\
Asymmetric error & 0.0880 & 0.781 & 0.0900 & 0.774 & 0.0978 & 0.689 & 0.0844 & 0.813 &  & \\
Heavy-tailed error & 0.0890 & 0.768 & 0.0911 & 0.752 & 0.0994 & 0.655 & 0.0844 & 0.811 &  & \\
Biased shift & 0.0891 & 0.774 & 0.0906 & 0.769 & 0.0986 & 0.670 & 0.0851 & 0.815 &  & \\
\addlinespace[3pt]
Sparse & 0.0895 & 0.767 & 0.0905 & 0.765 & 0.0976 & 0.678 & 0.0843 & 0.819 &  & \\
Irregular and missing & 0.0893 & 0.769 & 0.0900 & 0.766 & 0.0977 & 0.670 & 0.0845 & 0.812 &  & \\
Heavy-tailed markers & 0.0893 & 0.768 & 0.0910 & 0.758 & 0.0977 & 0.665 & 0.0850 & 0.806 &  & \\
\bottomrule\bottomrule
\end{tabular}
\end{table}

\begin{table}[p]
\centering
\scriptsize
\setlength{\tabcolsep}{2.2pt}
\renewcommand{\arraystretch}{0.94}
\caption{Simulation performance by scenario with $n=100$ and $k=8$, $n_{\mathrm{test}}=1{,}000$, over 50 replications. Panels and entries are as in Table~2 of the main article. The largest Monte Carlo standard errors across the displayed entries are
approximately $0.0013$ for IBS and $0.013$ for mean AUC.
}
\label{tab:sim-n100}
\begin{tabular}{@{}lrrrrrrrrrr@{}}
\toprule\toprule
\multicolumn{11}{@{}l@{}}{\textit{A. DReg by registration kernel, and Cox regression with recorded or latent age}} \\
\addlinespace[1pt]
Scenario & \multicolumn{2}{c}{DReg.Gaussian} & \multicolumn{2}{c}{DReg.Laplace} & \multicolumn{2}{c}{DReg.Mat\'ern} & \multicolumn{2}{c}{Recorded Cox} & \multicolumn{2}{c}{Oracle Cox} \\
\cmidrule(lr){2-3} \cmidrule(lr){4-5} \cmidrule(lr){6-7} \cmidrule(lr){8-9} \cmidrule(lr){10-11}
 & IBS & AUC & IBS & AUC & IBS & AUC & IBS & AUC & IBS & AUC \\
\midrule
Monotone mean & 0.0791 & 0.844 & 0.0783 & 0.847 & 0.0793 & 0.843 & 0.0904 & 0.764 & 0.0738 & 0.868 \\
Peaked mean & 0.0813 & 0.836 & 0.0809 & 0.838 & 0.0811 & 0.835 & 0.0902 & 0.763 & 0.0738 & 0.866 \\
Scale and correlation & 0.0884 & 0.787 & 0.0880 & 0.790 & 0.0880 & 0.788 & 0.0920 & 0.754 & 0.0755 & 0.860 \\
Skewness & 0.0826 & 0.835 & 0.0819 & 0.838 & 0.0828 & 0.833 & 0.0913 & 0.764 & 0.0749 & 0.870 \\
Mean and shape & 0.0880 & 0.789 & 0.0877 & 0.788 & 0.0881 & 0.786 & 0.0906 & 0.760 & 0.0738 & 0.863 \\
No signal & 0.0912 & 0.754 & 0.0912 & 0.753 & 0.0913 & 0.752 & 0.0907 & 0.757 & 0.0741 & 0.861 \\
\addlinespace[3pt]
No error & 0.0754 & 0.861 & 0.0752 & 0.862 & 0.0754 & 0.861 & 0.0750 & 0.863 & 0.0750 & 0.863 \\
Moderate error & 0.0844 & 0.814 & 0.0844 & 0.816 & 0.0844 & 0.815 & 0.0865 & 0.799 & 0.0734 & 0.863 \\
Asymmetric error & 0.0897 & 0.779 & 0.0900 & 0.779 & 0.0894 & 0.783 & 0.0918 & 0.758 & 0.0738 & 0.861 \\
Heavy-tailed error & 0.0921 & 0.754 & 0.0925 & 0.753 & 0.0924 & 0.755 & 0.0934 & 0.733 & 0.0733 & 0.866 \\
Biased shift & 0.0888 & 0.786 & 0.0883 & 0.787 & 0.0887 & 0.784 & 0.0916 & 0.757 & 0.0751 & 0.863 \\
\addlinespace[3pt]
Sparse & 0.0902 & 0.765 & 0.0903 & 0.765 & 0.0903 & 0.763 & 0.0911 & 0.754 & 0.0747 & 0.861 \\
Irregular and missing & 0.0886 & 0.778 & 0.0884 & 0.779 & 0.0889 & 0.777 & 0.0909 & 0.758 & 0.0744 & 0.860 \\
Heavy-tailed markers & 0.0873 & 0.790 & 0.0873 & 0.792 & 0.0872 & 0.792 & 0.0907 & 0.759 & 0.0743 & 0.862 \\
\midrule
\addlinespace[6pt]
\multicolumn{11}{@{}l@{}}{\textit{B. Mixed-model landmarking and joint models}} \\
\addlinespace[1pt]
Scenario & \multicolumn{2}{c}{MMLM full} & \multicolumn{2}{c}{MMLM.mis} & \multicolumn{2}{c}{JM full} & \multicolumn{2}{c}{JM.mis} & \multicolumn{2}{c}{} \\
\cmidrule(lr){2-3} \cmidrule(lr){4-5} \cmidrule(lr){6-7} \cmidrule(lr){8-9}
 & IBS & AUC & IBS & AUC & IBS & AUC & IBS & AUC & & \\
\midrule
Monotone mean & 0.0798 & 0.849 & 0.0828 & 0.824 & 0.0769 & 0.850 & 0.0818 & 0.823 &  & \\
Peaked mean & 0.0870 & 0.810 & 0.0880 & 0.788 & 0.0887 & 0.785 & 0.0887 & 0.776 &  & \\
Scale and correlation & 0.0960 & 0.733 & 0.0927 & 0.750 & 0.0916 & 0.753 & 0.0912 & 0.756 &  & \\
Skewness & 0.0950 & 0.744 & 0.0922 & 0.760 & 0.0916 & 0.760 & 0.0916 & 0.761 &  & \\
Mean and shape & 0.0945 & 0.744 & 0.0912 & 0.758 & 0.0899 & 0.763 & 0.0897 & 0.762 &  & \\
No signal & 0.0945 & 0.736 & 0.0914 & 0.753 & 0.0909 & 0.754 & 0.0906 & 0.755 &  & \\
\addlinespace[3pt]
No error & 0.0795 & 0.853 & 0.0756 & 0.861 & 0.0742 & 0.871 & 0.0738 & 0.872 &  & \\
Moderate error & 0.0903 & 0.784 & 0.0873 & 0.796 & 0.0862 & 0.802 & 0.0859 & 0.803 &  & \\
Asymmetric error & 0.0953 & 0.742 & 0.0932 & 0.752 & 0.0917 & 0.762 & 0.0913 & 0.762 &  & \\
Heavy-tailed error & 0.0970 & 0.716 & 0.0943 & 0.731 & 0.0928 & 0.733 & 0.0931 & 0.731 &  & \\
Biased shift & 0.0942 & 0.740 & 0.0920 & 0.754 & 0.0917 & 0.758 & 0.0913 & 0.757 &  & \\
\addlinespace[3pt]
Sparse & 0.0941 & 0.738 & 0.0918 & 0.750 & 0.0904 & 0.752 & 0.0903 & 0.753 &  & \\
Irregular and missing & 0.0939 & 0.741 & 0.0914 & 0.755 & 0.0906 & 0.762 & 0.0907 & 0.761 &  & \\
Heavy-tailed markers & 0.0943 & 0.747 & 0.0919 & 0.755 & 0.0902 & 0.766 & 0.0906 & 0.760 &  & \\
\midrule
\addlinespace[6pt]
\multicolumn{11}{@{}l@{}}{\textit{C. Learners, and the age-only Beran benchmarks}} \\
\addlinespace[1pt]
Scenario & \multicolumn{2}{c}{Forest} & \multicolumn{2}{c}{DeepSurv} & \multicolumn{2}{c}{Rec.\ Beran} & \multicolumn{2}{c}{Orc.\ Beran} & \multicolumn{2}{c}{} \\
\cmidrule(lr){2-3} \cmidrule(lr){4-5} \cmidrule(lr){6-7} \cmidrule(lr){8-9}
 & IBS & AUC & IBS & AUC & IBS & AUC & IBS & AUC & & \\
\midrule
Monotone mean & 0.0830 & 0.822 & 0.0848 & 0.822 & 0.0992 & 0.643 & 0.0867 & 0.798 &  & \\
Peaked mean & 0.0885 & 0.777 & 0.0897 & 0.784 & 0.1006 & 0.634 & 0.0877 & 0.779 &  & \\
Scale and correlation & 0.0938 & 0.735 & 0.0988 & 0.700 & 0.1010 & 0.628 & 0.0878 & 0.786 &  & \\
Skewness & 0.0978 & 0.695 & 0.1001 & 0.677 & 0.1010 & 0.648 & 0.0876 & 0.800 &  & \\
Mean and shape & 0.0946 & 0.721 & 0.0972 & 0.700 & 0.1000 & 0.629 & 0.0866 & 0.796 &  & \\
No signal & 0.0965 & 0.694 & 0.0990 & 0.655 & 0.0993 & 0.641 & 0.0863 & 0.790 &  & \\
\addlinespace[3pt]
No error & 0.0868 & 0.808 & 0.0905 & 0.799 & 0.0883 & 0.792 & 0.0883 & 0.792 &  & \\
Moderate error & 0.0921 & 0.752 & 0.0959 & 0.721 & 0.0968 & 0.682 & 0.0872 & 0.785 &  & \\
Asymmetric error & 0.0939 & 0.727 & 0.0974 & 0.682 & 0.1000 & 0.657 & 0.0867 & 0.790 &  & \\
Heavy-tailed error & 0.0939 & 0.727 & 0.0980 & 0.699 & 0.1011 & 0.624 & 0.0852 & 0.796 &  & \\
Biased shift & 0.0941 & 0.726 & 0.0996 & 0.709 & 0.1011 & 0.634 & 0.0878 & 0.786 &  & \\
\addlinespace[3pt]
Sparse & 0.0947 & 0.722 & 0.0982 & 0.674 & 0.1002 & 0.627 & 0.0870 & 0.786 &  & \\
Irregular and missing & 0.0953 & 0.717 & 0.0997 & 0.686 & 0.1006 & 0.633 & 0.0877 & 0.782 &  & \\
Heavy-tailed markers & 0.0946 & 0.723 & 0.0986 & 0.689 & 0.1004 & 0.645 & 0.0875 & 0.792 &  & \\
\bottomrule\bottomrule
\end{tabular}
\end{table}

\begin{table}[p]
\centering
\scriptsize
\setlength{\tabcolsep}{2.2pt}
\renewcommand{\arraystretch}{0.94}
\caption{Simulation performance by scenario with $n=1{,}000$ and $k=8$, $n_{\mathrm{test}}=1{,}000$, over 50 replications. Panels and entries are as in Table~2 of the main article. The largest Monte Carlo standard errors across the displayed entries are
approximately $0.0009$ for IBS and $0.004$ for mean AUC.
}
\label{tab:sim-n1000}
\begin{tabular}{@{}lrrrrrrrrrr@{}}
\toprule\toprule
\multicolumn{11}{@{}l@{}}{\textit{A. DReg by registration kernel, and Cox regression with recorded or latent age}} \\
\addlinespace[1pt]
Scenario & \multicolumn{2}{c}{DReg.Gaussian} & \multicolumn{2}{c}{DReg.Laplace} & \multicolumn{2}{c}{DReg.Mat\'ern} & \multicolumn{2}{c}{Recorded Cox} & \multicolumn{2}{c}{Oracle Cox} \\
\cmidrule(lr){2-3} \cmidrule(lr){4-5} \cmidrule(lr){6-7} \cmidrule(lr){8-9} \cmidrule(lr){10-11}
 & IBS & AUC & IBS & AUC & IBS & AUC & IBS & AUC & IBS & AUC \\
\midrule
Monotone mean & 0.0749 & 0.857 & 0.0747 & 0.857 & 0.0749 & 0.857 & 0.0872 & 0.777 & 0.0705 & 0.873 \\
Peaked mean & 0.0791 & 0.845 & 0.0782 & 0.848 & 0.0786 & 0.847 & 0.0878 & 0.779 & 0.0709 & 0.872 \\
Scale and correlation & 0.0817 & 0.821 & 0.0817 & 0.821 & 0.0818 & 0.820 & 0.0876 & 0.776 & 0.0714 & 0.871 \\
Skewness & 0.0770 & 0.846 & 0.0769 & 0.845 & 0.0769 & 0.846 & 0.0861 & 0.779 & 0.0702 & 0.869 \\
Mean and shape & 0.0834 & 0.808 & 0.0833 & 0.807 & 0.0834 & 0.807 & 0.0883 & 0.770 & 0.0717 & 0.868 \\
No signal & 0.0866 & 0.779 & 0.0866 & 0.779 & 0.0867 & 0.779 & 0.0866 & 0.780 & 0.0704 & 0.872 \\
\addlinespace[3pt]
No error & 0.0704 & 0.877 & 0.0704 & 0.877 & 0.0704 & 0.877 & 0.0704 & 0.877 & 0.0704 & 0.877 \\
Moderate error & 0.0794 & 0.829 & 0.0792 & 0.831 & 0.0793 & 0.831 & 0.0824 & 0.812 & 0.0703 & 0.873 \\
Asymmetric error & 0.0838 & 0.813 & 0.0838 & 0.812 & 0.0838 & 0.812 & 0.0886 & 0.779 & 0.0705 & 0.873 \\
Heavy-tailed error & 0.0891 & 0.778 & 0.0892 & 0.777 & 0.0890 & 0.779 & 0.0908 & 0.752 & 0.0701 & 0.875 \\
Biased shift & 0.0824 & 0.817 & 0.0822 & 0.820 & 0.0823 & 0.818 & 0.0876 & 0.781 & 0.0707 & 0.876 \\
\addlinespace[3pt]
Sparse & 0.0841 & 0.792 & 0.0839 & 0.793 & 0.0839 & 0.792 & 0.0861 & 0.774 & 0.0701 & 0.872 \\
Irregular and missing & 0.0835 & 0.813 & 0.0834 & 0.813 & 0.0833 & 0.815 & 0.0875 & 0.783 & 0.0705 & 0.878 \\
Heavy-tailed markers & 0.0816 & 0.822 & 0.0814 & 0.824 & 0.0815 & 0.823 & 0.0873 & 0.781 & 0.0705 & 0.875 \\
\midrule
\addlinespace[6pt]
\multicolumn{11}{@{}l@{}}{\textit{B. Mixed-model landmarking and joint models}} \\
\addlinespace[1pt]
Scenario & \multicolumn{2}{c}{MMLM full} & \multicolumn{2}{c}{MMLM.mis} & \multicolumn{2}{c}{JM full} & \multicolumn{2}{c}{JM.mis} & \multicolumn{2}{c}{} \\
\cmidrule(lr){2-3} \cmidrule(lr){4-5} \cmidrule(lr){6-7} \cmidrule(lr){8-9}
 & IBS & AUC & IBS & AUC & IBS & AUC & IBS & AUC & & \\
\midrule
Monotone mean & 0.0731 & 0.862 & 0.0786 & 0.837 & 0.0733 & 0.862 & 0.0787 & 0.836 &  & \\
Peaked mean & 0.0798 & 0.835 & 0.0842 & 0.808 & 0.0875 & 0.788 & 0.0878 & 0.783 &  & \\
Scale and correlation & 0.0880 & 0.772 & 0.0877 & 0.775 & 0.0883 & 0.775 & 0.0883 & 0.776 &  & \\
Skewness & 0.0863 & 0.778 & 0.0862 & 0.779 & 0.0867 & 0.779 & 0.0866 & 0.779 &  & \\
Mean and shape & 0.0873 & 0.773 & 0.0882 & 0.770 & 0.0885 & 0.772 & 0.0888 & 0.770 &  & \\
No signal & 0.0868 & 0.778 & 0.0867 & 0.779 & 0.0872 & 0.779 & 0.0873 & 0.780 &  & \\
\addlinespace[3pt]
No error & 0.0707 & 0.876 & 0.0705 & 0.877 & 0.0709 & 0.877 & 0.0709 & 0.877 &  & \\
Moderate error & 0.0821 & 0.813 & 0.0824 & 0.812 & 0.0830 & 0.812 & 0.0831 & 0.812 &  & \\
Asymmetric error & 0.0874 & 0.780 & 0.0885 & 0.779 & 0.0889 & 0.779 & 0.0891 & 0.779 &  & \\
Heavy-tailed error & 0.0887 & 0.762 & 0.0902 & 0.758 & 0.0908 & 0.756 & 0.0913 & 0.753 &  & \\
Biased shift & 0.0865 & 0.782 & 0.0875 & 0.781 & 0.0879 & 0.782 & 0.0883 & 0.781 &  & \\
\addlinespace[3pt]
Sparse & 0.0857 & 0.777 & 0.0861 & 0.774 & 0.0865 & 0.775 & 0.0867 & 0.774 &  & \\
Irregular and missing & 0.0867 & 0.786 & 0.0875 & 0.783 & 0.0881 & 0.784 & 0.0883 & 0.783 &  & \\
Heavy-tailed markers & 0.0861 & 0.786 & 0.0872 & 0.782 & 0.0871 & 0.785 & 0.0879 & 0.781 &  & \\
\midrule
\addlinespace[6pt]
\multicolumn{11}{@{}l@{}}{\textit{C. Learners, and the age-only Beran benchmarks}} \\
\addlinespace[1pt]
Scenario & \multicolumn{2}{c}{Forest} & \multicolumn{2}{c}{DeepSurv} & \multicolumn{2}{c}{Rec.\ Beran} & \multicolumn{2}{c}{Orc.\ Beran} & \multicolumn{2}{c}{} \\
\cmidrule(lr){2-3} \cmidrule(lr){4-5} \cmidrule(lr){6-7} \cmidrule(lr){8-9}
 & IBS & AUC & IBS & AUC & IBS & AUC & IBS & AUC & & \\
\midrule
Monotone mean & 0.0761 & 0.848 & 0.0740 & 0.859 & 0.0968 & 0.681 & 0.0843 & 0.814 &  & \\
Peaked mean & 0.0806 & 0.828 & 0.0781 & 0.845 & 0.0981 & 0.681 & 0.0852 & 0.811 &  & \\
Scale and correlation & 0.0857 & 0.793 & 0.0866 & 0.796 & 0.0971 & 0.682 & 0.0845 & 0.812 &  & \\
Skewness & 0.0893 & 0.753 & 0.0884 & 0.761 & 0.0957 & 0.682 & 0.0835 & 0.812 &  & \\
Mean and shape & 0.0876 & 0.777 & 0.0878 & 0.780 & 0.0974 & 0.680 & 0.0846 & 0.811 &  & \\
No signal & 0.0903 & 0.746 & 0.0892 & 0.757 & 0.0964 & 0.683 & 0.0840 & 0.814 &  & \\
\addlinespace[3pt]
No error & 0.0758 & 0.857 & 0.0732 & 0.869 & 0.0849 & 0.817 & 0.0849 & 0.817 &  & \\
Moderate error & 0.0837 & 0.805 & 0.0833 & 0.814 & 0.0933 & 0.732 & 0.0841 & 0.813 &  & \\
Asymmetric error & 0.0860 & 0.791 & 0.0868 & 0.792 & 0.0958 & 0.698 & 0.0837 & 0.815 &  & \\
Heavy-tailed error & 0.0870 & 0.778 & 0.0875 & 0.780 & 0.0978 & 0.668 & 0.0836 & 0.818 &  & \\
Biased shift & 0.0871 & 0.785 & 0.0867 & 0.793 & 0.0972 & 0.691 & 0.0839 & 0.820 &  & \\
\addlinespace[3pt]
Sparse & 0.0863 & 0.774 & 0.0854 & 0.789 & 0.0956 & 0.685 & 0.0829 & 0.815 &  & \\
Irregular and missing & 0.0880 & 0.783 & 0.0885 & 0.786 & 0.0978 & 0.690 & 0.0845 & 0.821 &  & \\
Heavy-tailed markers & 0.0877 & 0.778 & 0.0880 & 0.781 & 0.0968 & 0.684 & 0.0842 & 0.814 &  & \\
\bottomrule\bottomrule
\end{tabular}
\end{table}

\paragraph{Kernel selection.}
Table~\ref{tab:sim-candidates} examines the kernel selection of
Section~3.7. It uses the data of Table~2 of the main article and
reports DReg.Gaussian with each of the six candidate kernels held
fixed, next to the selected kernel. In every scenario the mean AUC of
the selected kernel is within $0.006$ of the best fixed candidate. Each
full-vector kernel, and the averaged kernel with $b=1$, falls below the
selected kernel by more than $0.025$ in at least one scenario, and the
full-vector kernel with the median bandwidth loses most of the gain of
DReg under skewness. The averaged kernel with $b=1/2$ or $b=1/4$, held
fixed, is within $0.006$ of the selected kernel in every scenario, so
the conclusions of Section~5 do not depend on the selection step. The
integrated Brier scores lead to the same comparisons. Panel B shows
that the rule selects narrow averaged kernels under skewness and wide
kernels in the two mean scenarios. In the other scenarios its choices
are spread over candidates with similar accuracy.

\begin{table}[!htbp]
\centering
\footnotesize
\setlength{\tabcolsep}{5pt}
\caption{DReg.Gaussian with the selected kernel and with each candidate
kernel held fixed, for $n=400$, $n_{\mathrm{test}}=1{,}000$ and $k=8$ over
the 50 replications of Table~2 of the main article. The bandwidth is $b$
times the median pairwise distance. The largest Monte Carlo standard
error of the entries of panel A is approximately $0.004$.}
\label{tab:sim-candidates}
\begin{tabular}{@{}lrrrrrrr@{}}
\toprule\toprule
\multicolumn{8}{@{}l@{}}{\textit{A. Mean AUC with the selected kernel and with each candidate held fixed}} \\
\addlinespace[1pt]
 & & \multicolumn{3}{c}{Full vector} & \multicolumn{3}{c}{Averaged} \\
\cmidrule(lr){3-5}\cmidrule(lr){6-8}
Scenario & Selected & $b=1$ & $b=1/2$ & $b=1/4$ & $b=1$ & $b=1/2$ & $b=1/4$ \\
\midrule
Monotone mean & 0.855 & 0.855 & 0.854 & 0.849 & 0.855 & 0.854 & 0.853 \\
Peaked mean & 0.847 & 0.843 & 0.843 & 0.819 & 0.845 & 0.846 & 0.844 \\
Scale and correlation & 0.819 & 0.816 & 0.824 & 0.815 & 0.819 & 0.818 & 0.813 \\
Skewness & 0.846 & 0.783 & 0.815 & 0.826 & 0.819 & 0.842 & 0.846 \\
Mean and shape & 0.809 & 0.797 & 0.806 & 0.803 & 0.805 & 0.812 & 0.810 \\
No signal & 0.774 & 0.774 & 0.774 & 0.775 & 0.774 & 0.774 & 0.774 \\
\addlinespace[3pt]
No error & 0.872 & 0.872 & 0.872 & 0.872 & 0.872 & 0.872 & 0.872 \\
Moderate error & 0.830 & 0.823 & 0.828 & 0.827 & 0.828 & 0.832 & 0.831 \\
Asymmetric error & 0.812 & 0.805 & 0.810 & 0.806 & 0.809 & 0.815 & 0.814 \\
Heavy-tailed error & 0.784 & 0.773 & 0.781 & 0.779 & 0.781 & 0.786 & 0.786 \\
Biased shift & 0.809 & 0.797 & 0.807 & 0.805 & 0.807 & 0.814 & 0.813 \\
\addlinespace[3pt]
Sparse & 0.796 & 0.789 & 0.794 & 0.793 & 0.793 & 0.798 & 0.798 \\
Irregular and missing & 0.804 & 0.796 & 0.803 & 0.802 & 0.799 & 0.806 & 0.804 \\
Heavy-tailed markers & 0.816 & 0.795 & 0.804 & 0.805 & 0.808 & 0.816 & 0.818 \\
\midrule
\addlinespace[6pt]
\multicolumn{8}{@{}l@{}}{\textit{B. Number of the 50 replications in which each candidate was selected}} \\
\addlinespace[1pt]
 & & \multicolumn{3}{c}{Full vector} & \multicolumn{3}{c}{Averaged} \\
\cmidrule(lr){3-5}\cmidrule(lr){6-8}
Scenario & & $b=1$ & $b=1/2$ & $b=1/4$ & $b=1$ & $b=1/2$ & $b=1/4$ \\
\midrule
Monotone mean & & 16 & 5 & 0 & 20 & 8 & 1 \\
Peaked mean & & 21 & 4 & 0 & 19 & 6 & 0 \\
Scale and correlation & & 8 & 18 & 10 & 7 & 5 & 2 \\
Skewness & & 0 & 0 & 0 & 0 & 2 & 48 \\
Mean and shape & & 0 & 4 & 14 & 3 & 13 & 16 \\
No signal & & 0 & 3 & 28 & 1 & 3 & 15 \\
\addlinespace[3pt]
No error & & 14 & 7 & 5 & 4 & 13 & 7 \\
Moderate error & & 3 & 2 & 10 & 10 & 16 & 9 \\
Asymmetric error & & 2 & 3 & 8 & 6 & 11 & 20 \\
Heavy-tailed error & & 0 & 2 & 11 & 2 & 9 & 26 \\
Biased shift & & 1 & 3 & 16 & 5 & 8 & 17 \\
\addlinespace[3pt]
Sparse & & 2 & 4 & 15 & 8 & 11 & 10 \\
Irregular and missing & & 0 & 5 & 17 & 2 & 10 & 16 \\
Heavy-tailed markers & & 0 & 2 & 4 & 2 & 12 & 30 \\
\bottomrule\bottomrule
\end{tabular}
\end{table}

\clearpage
\section{Real-Data Analysis Details}
\label{app:real-data-details}

This section gives the cohort construction, prediction procedures, evaluation
rules, and diagnostics supporting Section~6.

\subsection{Cohort, preprocessing, and fixed landmarks}
The analysis uses $573$ human immunodeficiency virus (HIV) seroconverters from Release P27 of the MACS Public
Data Set, with $10{,}602$ visits and $228$ AIDS events ($39.8\%$). Subjects were
required to have at least two post-seroconversion visits with CD4 measurements
over their complete observed records, rather than by each prediction landmark.
This retrospectively selected cohort is the population evaluated below.
Disease duration is measured from the midpoint of the last HIV-negative and
first HIV-positive visits. Relative to an unobserved infection date, all
recorded disease times of a subject therefore share one additive offset, but the offset
itself is not observed and the registration assumptions cannot be verified
directly.

The biomarker vector contains CD4 count, CD4 percentage, and CD8 count. The
$\log_{10}$ viral-load series was missing at $1{,}386$ visits and was excluded
from the primary analysis, so that no landmark feature depends on an imputation
model. The three retained immunologic markers are complete on the landmark risk
sets. Baseline covariates are age at estimated seroconversion ($X_1$) and an
indicator for non-White race or ethnicity ($X_2$). Because $X_1$ is computed from the estimated seroconversion midpoint, it is itself subject to the origin error. Biomarker scaling parameters
used by registration are estimated from the corresponding training sample and
then applied to held-out subjects.

Fixed landmarks are placed at $\mathfrak{t}_j=1,2,3,5$ years after the estimated
seroconversion midpoint. Subjects must be AIDS-free and uncensored at
$\mathfrak{t}_j$ with at least one visit by $\mathfrak{t}_j$, and only visits
at or before $\mathfrak{t}_j$ are retained. Event and censoring times are then
expressed as residual times from $\mathfrak{t}_j$. The four risk sets contain $524$, $516$,
$500$, and $434$ subjects, respectively. Five outer folds, generated with seed
$2024$, are shared by all methods and all landmarks.
At the four landmarks, $32$, $23$, $19$, and $9$ risk-set members, respectively, have only one
pre-landmark visit and satisfy the cohort's two-visit rule through a later
visit. Cohort membership therefore depends on future visit availability,
although no future marker value enters any predictor.

Disease durations and follow-up times in the analysis file are multiples of
half a year. For subjects who developed AIDS, follow-up ends at the AIDS
diagnosis. For censored subjects, follow-up ends at the outcome report date
when one is available and is otherwise set to half a year after the last
visit. Of the $345$ censored subjects, $134$ have no report date, and $277$
in total have follow-up ending half a year after their last visit. Censoring
is therefore concentrated shortly after the last visit, and the evaluation
below treats these censoring times as independent of the event time and of
the predictors.

\subsection{Prediction procedures}
All procedures use the residual-time Cox model of
Section~3.5, common risk sets and five outer
folds, and standardization computed on the outer training fold. Writing
$B_1,B_2,B_3$ for the most recent marker values at or before the landmark,
their feature maps are

\begin{center}\small
\begin{tabular}{@{}ll@{}}
\toprule\toprule
Procedure & Cox feature map \\
\midrule
Recorded-clock Cox & $(\mathfrak{t}_j,X_1,X_2)$ \\
Recorded + latest markers & $(\mathfrak{t}_j,X_1,X_2,B_1,B_2,B_3)$ \\
DReg & $(\text{calibrated age},X_1,X_2,B_1,B_2,B_3)$ \\
MMLM & $(\mathfrak{t}_j,X_1,X_2,\widehat B_1,\widehat B_2,\widehat B_3)$ \\
\bottomrule\bottomrule
\end{tabular}
\end{center}

\noindent where $\widehat B_r$ denotes the mixed-model predictor of marker $r$. At a fixed disease-duration
landmark, $\mathfrak{t}_j$ is the same for every subject in the risk set.
It is therefore constant within a risk set and is dropped by the
zero-variance screen of the Cox model, so the recorded clock contributes
nothing to within-landmark discrimination.

\emph{DReg} uses the cross-fitted calibrated age, a Gaussian biomarker
kernel chosen by the split-half rule of Section~3.7, a $[-4,4]$ candidate grid in steps
of $0.2$, template ridge $10^{-3}$, three starts, at most seven alternating
updates, and objective tolerance $10^{-3}$, with five inner folds within
each outer training set, full-grid selection for held-out subjects, and
shift ridge $10^{-3}$. The shift ridge adds $10^{-3}e^2$, with $e$ in
years, to each subject's loss in the training shift update and in
held-out selection. This small departure
from~(10) and~(15) favors
smaller shifts where a profile is nearly flat. Alignment gaps are computed
from the loss without this term. Within each outer split, the training covariates use
inner-fold calibration, and the test subjects use the reference
fitted on the entire outer training set. The anchor is $r(X_i)=(1,X_{1i})$, with training-standardized
$X_{1i}$.

The candidate kernels are the kernel on the full marker vector and the
average of the seven kernels on the three single markers, the three
pairs and the full vector, each with a bandwidth of $1$, $1/2$ or $1/4$
times the median distance of its coordinates. The choice is made
separately in each of the $20$ outer training sets (four landmarks and
five folds), before the survival model is fitted, and uses neither
residual outcomes nor held-out subjects. The odd-visit and even-visit
minimizers include the shift ridge. Training subjects with a single usable
pre-landmark visit do not enter the reliability, but they are
registered like all others. Section~\ref{app:macs-kernel} reports the choices.

\emph{Recorded-clock Cox} uses only the two baseline covariates after
the constant duration drops out. The additional recorded-clock model
with the latest markers uses the same five direct predictors as DReg.
It provides the matched comparison in Section~3.5.

\emph{MMLM} keeps the recorded landmark and replaces each raw marker value by
the empirical best linear unbiased predictor at the landmark from a linear
mixed model with fixed effects for recorded disease duration, $X_1$, and $X_2$
and subject-specific random intercept and disease-duration slope, fitted
separately to each of the three markers. The mixed-model predictors used for
the training subjects are fitted on those same subjects and are not inner-fold
cross-fitted, whereas the calibrated ages for training subjects are.

\subsection{Evaluation and full predictive results}
\begin{figure}[!tb]
\centering
\includegraphics[width=0.95\linewidth]{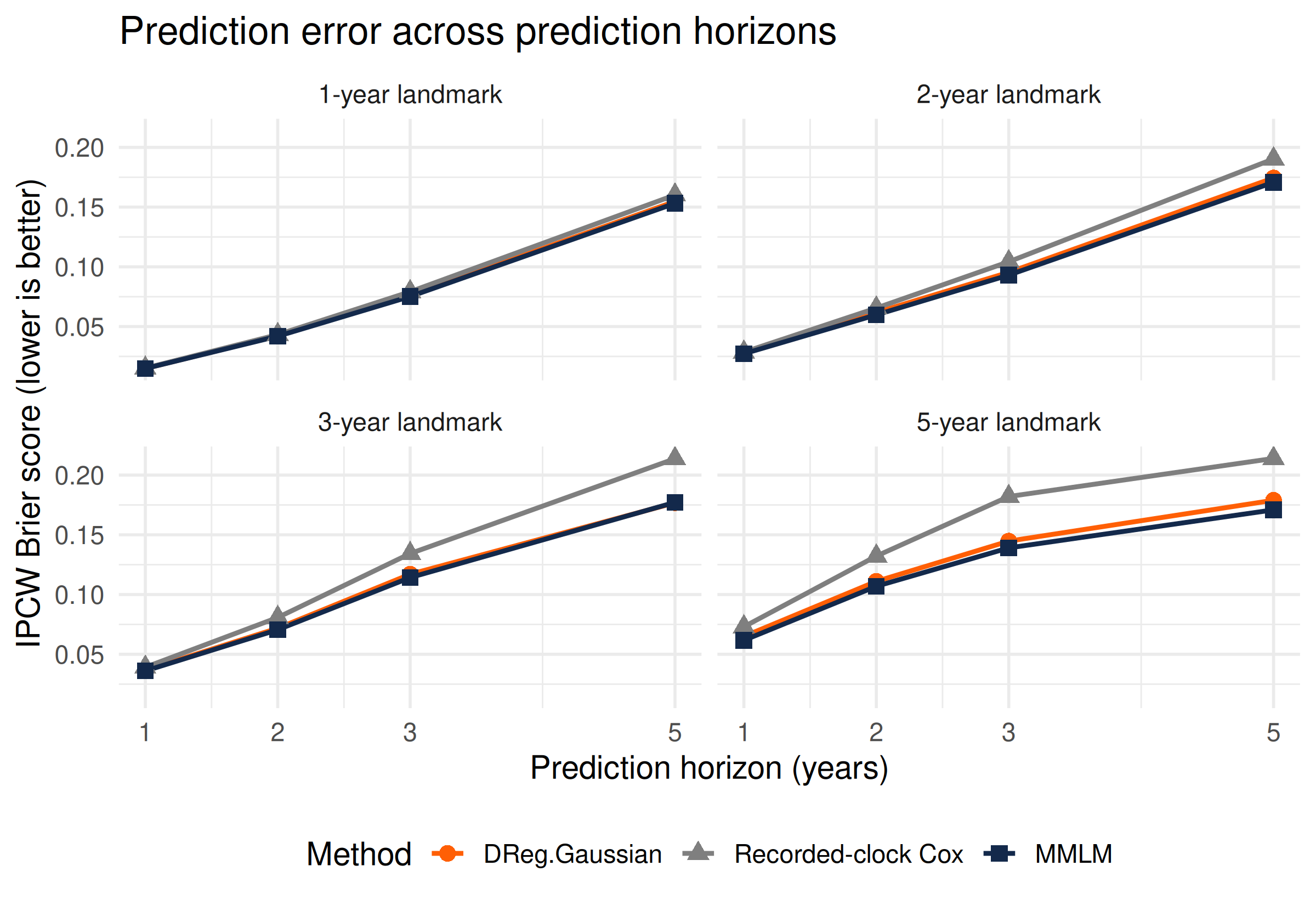}
\caption{IPCW Brier scores by prediction horizon within each
fixed disease-duration landmark (MACS, five-fold cross-validation).
Lower is better. Points and connecting lines show pooled held-out
self-normalized scores for DReg.Gaussian, recorded-clock Cox, and MMLM.
No uncertainty bars are shown.}
\label{fig:macs-brier}
\end{figure}

At horizons $h\in\{1,2,3,5\}$, we report IPCW AUC,
self-normalized IPCW Brier score, and weighted calibration intercept and
slope. One marginal censoring Kaplan--Meier estimate
$\widehat G_{Cj}$ is fitted on the full risk set at each landmark, rather
than separately inside each fold. Define
\[
\upsilon_{ij}(h)=
\frac{\Delta_{ij}\one\{U_{ij}\le h\}}{\widehat G_{Cj}(U_{ij}-)}
+\frac{\one\{U_{ij}>h\}}{\widehat G_{Cj}(h)}
\]
Subjects censored by the horizon without an event receive zero weight.
For the held-out subjects $I$ in an eligible fold, set
\[
\widehat{\mathrm{BS}}_{j,I}(h)=
\frac{\sum_{i\in I}\upsilon_{ij}(h)
\{\hat p_{ij}(h)-\one(U_{ij}\le h,\Delta_{ij}=1)\}^2}
{\sum_{i\in I}\upsilon_{ij}(h)} .
\]
The tables average this quantity over eligible folds. For the pooled
display in Figure~\ref{fig:macs-brier}, $I$ comprises the whole risk set
and the weights are normalized once. The marginal estimate assumes
that censoring is
independent of the event time and of the predictors.

Usable observations range from $352$ to $510$ per cell,
with $8$ to $141$ events. AUC is an IPCW-weighted concordance probability
between cases and controls. The calibration slope comes from a weighted
logistic regression of the horizon outcome on the logit of predicted risk.
AUC and Brier score are computed within each fold and averaged over the
eligible folds, so that each prediction is compared only with predictions
from the same fitted model. A fold is eligible for the AUC when it contains
both cases and controls, and for the Brier score when it contains any
usable observation. The calibration slope is estimated from the predictions
pooled across folds. For a metric with $m$ eligible folds, the fold variability shown is its
standard deviation across folds divided by $\sqrt m$, when at least
two folds are eligible. In the one-year-landmark,
one-year-horizon cell, fold event counts are $2,0,4,2,0$, so only
three fold AUCs enter this summary. These summaries describe variability
across folds and are not confidence intervals.

\begin{table}[!tb]
\caption{MACS performance averaged over four
landmarks and four horizons (five-fold cross-validation, IPCW).
AUC and Brier score are fold averages within each landmark-horizon cell,
and values in parentheses average the fold variability summaries
defined in the text. The calibration slope uses predictions pooled across
folds. Higher AUC and lower Brier score are preferable, and the
calibration-slope target is one.}
\label{tab:macs-summary}
\centering\small
\begin{tabular}{@{}lccr@{}}
\toprule\toprule
Method & Mean AUC & Mean Brier & Cal.\ slope\\
\midrule
DReg.Gaussian         & 0.746 (0.029) & 0.0968 (0.006) & \phantom{-}1.372\\
Recorded-clock Cox    & 0.519 (0.041) & 0.1097 (0.007) & $-0.128$\\
Recorded + latest markers & 0.746 (0.030) & 0.0965 (0.006) & \phantom{-}1.388\\
MMLM (recorded clock) & 0.769 (0.026) & 0.0946 (0.006) & \phantom{-}1.365\\
\bottomrule\bottomrule
\end{tabular}
\end{table}

Table~\ref{tab:macs-summary} adds a predictor-matched comparison to
the three procedures in Figures~2 and~\ref{fig:macs-brier}. Relative
to recorded-clock Cox with only baseline covariates, DReg had higher
AUC and lower Brier score in all sixteen cells. With the latest markers
in both models, the mean differences (DReg minus recorded) were
$-0.00053$ for AUC and $+0.00029$ for Brier score. DReg had higher AUC
in five cells and lower Brier score in five. Against MMLM the mean
differences were $-0.023$ and $+0.00224$, respectively.

\subsection{Registration diagnostics and interpretation limits}
Figure~4 summarizes $1{,}974$ held-out subject-landmark evaluations.
Subjects can contribute at multiple landmarks. The final shifts had
standard deviation $2.04$ years and median $0.00$ years, and $67.5\%$
exceeded one year in absolute value. The penalized grid search selected
an endpoint in $92$ evaluations ($4.7\%$) before refinement. Only one
final shift was within $10^{-7}$ years of an endpoint. Across the
$7{,}896$ cross-fitted training evaluations, the shift standard deviation
was $2.11$ years and the grid endpoint frequency was $5.9\%$.

For the grid diagnostic, let $g_i$ minimize the penalized loss on the grid
$\mathcal G_e$. We report
\[
\min_{g\in\mathcal G_e,\ |g-g_i|\ge 1}
  \{\widehat L_i(g)-\widehat L_i(g_i)\},
\]
where $\widehat L_i$ is the unpenalized profile. The median was $0.11$,
and $17.3\%$ of gaps were below $0.05$. Eleven were negative because
the selection and comparison criteria differ. This diagnostic describes
the grid before refinement and cannot validate latent infection dates.

\clearpage
\subsection{Matched comparisons with reduced covariate sets}
\label{app:macs-reduced}

We examined whether calibrated age retained predictive information when
the survival model omitted prognostic covariates. In this exploratory
analysis, both Cox fits used the same subjects, folds and direct predictors.
The recorded model used $\mathfrak t_j$, which is constant at each
landmark. The calibrated model used the previously fitted age.
Only the survival regressions were refitted. Registration still used
the original baseline information and pre-landmark biomarker histories.
Thus omission means exclusion from the Cox linear predictor, with the
history still available for estimating age.

Within each of the $20$ outer training sets (four landmarks and five
folds), we fitted a univariate Cox model for each of the five non-clock
predictors. We ranked predictors by the absolute estimated log hazard
ratio per training standard deviation. We used the same training-set
ranking for both clocks. Weakness here refers to marginal association
in the training set. A weak marginal association need not imply a small
conditional effect.

\begin{table}[!htb]
\centering\footnotesize
\setlength{\tabcolsep}{3pt}
\renewcommand{\arraystretch}{1.18}
\caption{Training-selected covariates in MACS. Each row
averages the eligible-fold means across the same 16 landmark and horizon
combinations. The first two rows select one of the two baseline
covariates. The remaining rows rank all five non-clock predictors.}
\label{tab:macs-selection}
\begin{tabular*}{\linewidth}{@{\extracolsep{\fill}}lrrrr@{}}
\toprule
 & \multicolumn{2}{c}{AUC} & \multicolumn{2}{c}{Brier score}\\
\cmidrule(lr){2-3}\cmidrule(lr){4-5}
Direct predictors & Recorded & Calibrated & Recorded & Calibrated\\
\midrule
Weaker baseline only & 0.5305 & 0.5279 & 0.10909 & 0.10943 \\
Weaker baseline + markers & 0.7672 & 0.7660 & 0.09569 & 0.09610 \\
Weakest two & 0.5217 & 0.5183 & 0.10913 & 0.10945 \\
Strongest two & 0.7699 & 0.7619 & 0.09682 & 0.09729 \\
Weakest three & 0.5329 & 0.5337 & 0.10945 & 0.10972 \\
Strongest three & 0.7498 & 0.7466 & 0.09763 & 0.09800 \\
\bottomrule
\end{tabular*}
\end{table}

We first removed one of the two baseline terms and retained the
weaker one, with and without the three latest markers.
Next we retained three of the six nominal inputs, counting the clock
and the two weakest of the five other predictors. This rule retained
CD8 count in all $20$ training sets, together with age at estimated
seroconversion in ten and the race or ethnicity indicator in ten.
Mean AUC fell from $0.746$ to $0.522$ for the recorded clock and from
$0.746$ to $0.518$ for the calibrated clock. In contrast, the two
strongest predictors were CD4 count and CD4 percentage in $18$ training
sets and CD4 count and the race or ethnicity indicator in two.
Table~\ref{tab:macs-selection} also shows the results with three
non-clock predictors retained.

Across all fixed subsets (Table~\ref{tab:macs-subsets}) and the six
training-selected rules, the calibrated model had higher mean Brier score
than its matched recorded-clock model. Its mean AUC was lower except in four of the $32$
fixed subsets and one rule, where it was higher by at most $0.003$. These
correlated summaries describe this cohort and the chosen survival
learner. They do not establish general inferiority or equivalence.

\begin{table}[p]
\centering\footnotesize
\setlength{\tabcolsep}{3pt}
\renewcommand{\arraystretch}{1.07}
\caption{All 32 fixed subsets of direct predictors in MACS, with recorded
duration and calibrated age compared within each row. $X_1$ is age at estimated
seroconversion and $X_2$ is the indicator for non-White race or
ethnicity. $B_1,B_2,B_3$ denote the latest CD4 count, CD4 percentage
and CD8 count, respectively. The recorded clock alone yields a marginal
Kaplan--Meier prediction. The last row is the full matched comparison.}
\label{tab:macs-subsets}
\begin{tabular*}{\linewidth}{@{\extracolsep{\fill}}lrrrr@{}}
\toprule
 & \multicolumn{2}{c}{AUC} & \multicolumn{2}{c}{Brier score}\\
\cmidrule(lr){2-3}\cmidrule(lr){4-5}
Direct predictors & Recorded & Calibrated & Recorded & Calibrated\\
\midrule
Clock only & 0.5000 & 0.4820 & 0.10989 & 0.11029 \\
\addlinespace[3pt]
$X_1$ & 0.4880 & 0.4879 & 0.11017 & 0.11040 \\
$X_2$ & 0.5328 & 0.5159 & 0.10954 & 0.11000 \\
$B_1$ & 0.7771 & 0.7627 & 0.09874 & 0.09928 \\
$B_2$ & 0.7548 & 0.7524 & 0.09921 & 0.09959 \\
$B_3$ & 0.4917 & 0.4667 & 0.10991 & 0.11030 \\
\addlinespace[3pt]
$X_1,X_2$ & 0.5191 & 0.5163 & 0.10971 & 0.10999 \\
$X_1,B_1$ & 0.7458 & 0.7403 & 0.09893 & 0.09929 \\
$X_1,B_2$ & 0.7325 & 0.7294 & 0.09947 & 0.09971 \\
$X_1,B_3$ & 0.4815 & 0.4829 & 0.11018 & 0.11041 \\
$X_2,B_1$ & 0.7673 & 0.7594 & 0.09824 & 0.09881 \\
$X_2,B_2$ & 0.7533 & 0.7531 & 0.09816 & 0.09861 \\
$X_2,B_3$ & 0.5259 & 0.5063 & 0.10958 & 0.11004 \\
$B_1,B_2$ & 0.7766 & 0.7691 & 0.09677 & 0.09723 \\
$B_1,B_3$ & 0.7686 & 0.7536 & 0.09808 & 0.09855 \\
$B_2,B_3$ & 0.7615 & 0.7575 & 0.09878 & 0.09917 \\
\addlinespace[3pt]
$X_1,X_2,B_1$ & 0.7384 & 0.7368 & 0.09829 & 0.09866 \\
$X_1,X_2,B_2$ & 0.7325 & 0.7323 & 0.09838 & 0.09866 \\
$X_1,X_2,B_3$ & 0.5136 & 0.5110 & 0.10975 & 0.11003 \\
$X_1,B_1,B_2$ & 0.7500 & 0.7468 & 0.09712 & 0.09741 \\
$X_1,B_1,B_3$ & 0.7396 & 0.7353 & 0.09836 & 0.09864 \\
$X_1,B_2,B_3$ & 0.7389 & 0.7374 & 0.09895 & 0.09920 \\
$X_2,B_1,B_2$ & 0.7713 & 0.7702 & 0.09600 & 0.09649 \\
$X_2,B_1,B_3$ & 0.7635 & 0.7559 & 0.09763 & 0.09814 \\
$X_2,B_2,B_3$ & 0.7617 & 0.7615 & 0.09758 & 0.09803 \\
$B_1,B_2,B_3$ & 0.7670 & 0.7632 & 0.09701 & 0.09745 \\
\addlinespace[3pt]
$X_1,X_2,B_1,B_2$ & 0.7481 & 0.7471 & 0.09627 & 0.09658 \\
$X_1,X_2,B_1,B_3$ & 0.7352 & 0.7371 & 0.09779 & 0.09809 \\
$X_1,X_2,B_2,B_3$ & 0.7417 & 0.7442 & 0.09766 & 0.09796 \\
$X_1,B_1,B_2,B_3$ & 0.7460 & 0.7424 & 0.09737 & 0.09763 \\
$X_2,B_1,B_2,B_3$ & 0.7646 & 0.7653 & 0.09625 & 0.09673 \\
\addlinespace[3pt]
$X_1,X_2,B_1,B_2,B_3$ & 0.7464 & 0.7459 & 0.09652 & 0.09681 \\
\bottomrule
\end{tabular*}
\end{table}

\subsection{Choice of the biomarker kernel}
\label{app:macs-kernel}

Table~\ref{tab:macs-kernel} reports the kernel choice of Section~3.7 in
MACS. The rule selected the averaged kernel in twelve of the twenty outer
training sets and the full-vector kernel in the other eight, each time with the
full median distance as bandwidth. Reliability fell as the bandwidth
decreased at every landmark. With the full median bandwidth, the averaged and
the full-vector kernel had similar reliabilities.

Predictive performance depended little on the kernel. With a single
candidate held fixed throughout, mean AUC ranged from $0.741$ to $0.745$ and
mean Brier score from $0.0966$ to $0.0969$, compared with $0.746$ and $0.0968$ for the
selected kernel. The gain of the selected kernel over the full-vector
kernel with the median bandwidth was $0.005$ in mean AUC, which is small relative
to the variability across folds in Table~\ref{tab:macs-summary}.

\begin{table}[!htb]
\centering
\footnotesize
\setlength{\tabcolsep}{5pt}
\caption{Choice of the Gaussian biomarker kernel in MACS. The bandwidth is $b$
times the median pairwise distance. Panel~A averages the split-half
reliability over the five outer training sets at each landmark. Panel~B
counts the outer training sets in which each candidate was selected.
Panel~C gives the cross-validated performance with the selected kernel and with
each candidate held fixed. AUC and Brier score are fold averages, averaged
over the prediction horizons, and over landmarks in the rows for the mean.}
\label{tab:macs-kernel}
\begin{tabular}{@{}lrrrrrrr@{}}
\toprule\toprule
\multicolumn{8}{@{}l@{}}{\textit{A. Mean split-half reliability}} \\
\addlinespace[1pt]
 & & \multicolumn{3}{c}{Full vector} & \multicolumn{3}{c}{Averaged} \\
\cmidrule(lr){3-5}\cmidrule(lr){6-8}
Landmark &  & $b=1$ & $b=1/2$ & $b=1/4$ & $b=1$ & $b=1/2$ & $b=1/4$ \\
\midrule
1 year & & 0.555 & 0.483 & 0.338 & 0.582 & 0.484 & 0.432 \\
2 years & & 0.572 & 0.464 & 0.412 & 0.588 & 0.529 & 0.498 \\
3 years & & 0.587 & 0.483 & 0.421 & 0.566 & 0.522 & 0.497 \\
5 years & & 0.589 & 0.513 & 0.485 & 0.631 & 0.545 & 0.504 \\
Mean & & 0.576 & 0.486 & 0.414 & 0.592 & 0.520 & 0.483 \\
\midrule
\addlinespace[6pt]
\multicolumn{8}{@{}l@{}}{\textit{B. Number of outer training sets in which each candidate was selected}} \\
\addlinespace[1pt]
 & & \multicolumn{3}{c}{Full vector} & \multicolumn{3}{c}{Averaged} \\
\cmidrule(lr){3-5}\cmidrule(lr){6-8}
Landmark &  & $b=1$ & $b=1/2$ & $b=1/4$ & $b=1$ & $b=1/2$ & $b=1/4$ \\
\midrule
1 year & & 1 & 0 & 0 & 4 & 0 & 0 \\
2 years & & 2 & 0 & 0 & 3 & 0 & 0 \\
3 years & & 3 & 0 & 0 & 2 & 0 & 0 \\
5 years & & 2 & 0 & 0 & 3 & 0 & 0 \\
Total & & 8 & 0 & 0 & 12 & 0 & 0 \\
\midrule
\addlinespace[6pt]
\multicolumn{8}{@{}l@{}}{\textit{C. Performance with the selected kernel and with each candidate held fixed}} \\
\addlinespace[1pt]
 & & \multicolumn{3}{c}{Full vector} & \multicolumn{3}{c}{Averaged} \\
\cmidrule(lr){3-5}\cmidrule(lr){6-8}
AUC by landmark & Selected & $b=1$ & $b=1/2$ & $b=1/4$ & $b=1$ & $b=1/2$ & $b=1/4$ \\
\midrule
1 year & 0.673 & 0.657 & 0.661 & 0.651 & 0.671 & 0.653 & 0.651 \\
2 years & 0.760 & 0.758 & 0.771 & 0.768 & 0.761 & 0.769 & 0.774 \\
3 years & 0.788 & 0.786 & 0.785 & 0.789 & 0.785 & 0.788 & 0.784 \\
5 years & 0.763 & 0.760 & 0.763 & 0.762 & 0.762 & 0.767 & 0.763 \\
Mean AUC & 0.746 & 0.741 & 0.745 & 0.743 & 0.745 & 0.744 & 0.743 \\
Mean Brier score & 0.0968 & 0.0969 & 0.0966 & 0.0967 & 0.0968 & 0.0967 & 0.0967 \\
\bottomrule\bottomrule
\end{tabular}
\end{table}

\clearpage
\bibliographystyle{imsart-nameyear}
\bibliography{reference}